\documentclass{article}
\pdftrailerid{}
\usepackage{microtype}
\usepackage{graphicx}
\usepackage{booktabs}
\usepackage{xcolor}
\usepackage{hyperref}

\usepackage[preprint]{icml2027}
\usepackage{amsmath,amssymb,mathtools,amsthm,bm}

\theoremstyle{plain}
\newtheorem{theorem}{Theorem}
\newtheorem{proposition}[theorem]{Proposition}
\newtheorem{corollary}[theorem]{Corollary}
\newtheorem{lemma}[theorem]{Lemma}
\theoremstyle{definition}
\newtheorem{definition}{Definition}
\newtheorem{assumption}{Assumption}
\theoremstyle{remark}
\newtheorem{remark}{Remark}

\newcommand{\E}{\mathbb{E}}
\newcommand{\TV}{\operatorname{TV}}
\newcommand{\KL}{\operatorname{KL}}
\newcommand{\Adet}{A_{\mathrm{det}}}
\newcommand{\Alist}{A_{\mathrm{list}}}
\newcommand{\CT}{C_T(q)}
\newcommand{\Tq}{\mathcal{T}_B(q)}
\newcommand{\bP}{\mathbf{P}}

\icmltitlerunning{The Budget Decides the Drafter}

\hypersetup{pdfauthor={Taiheng Pan},pdfsubject={}}
\begin{document}

\twocolumn[
\icmltitle{The Budget Decides the Drafter:\\ Cross-Entropy Rates for Speculative Decoding}

\begin{icmlauthorlist}
\icmlauthor{Taiheng Pan}{unimelb}
\end{icmlauthorlist}

\icmlaffiliation{unimelb}{The University of Melbourne, Australia}
\icmlcorrespondingauthor{Taiheng Pan}{taiheng.pan@student.unimelb.edu.au}

\icmlkeywords{speculative decoding, drafting, cross-entropy, large language models}

\vskip 0.3in
]

\printAffiliationsAndNotice{}

\begin{abstract}
Speculative decoding lets a small drafter propose tokens that a large target model verifies without changing its output distribution. Serving systems run one drafter at budgets from three-token chains to trees of hundreds of nodes, yet drafters are trained and compared with a single number. We show that the right number depends on the budget. A single draft token is accepted with a probability set by total variation, whereas a tree of $B$ draft nodes holding the drafter's most likely prefixes accepts about $\log B/C_T(q)$ tokens, with $C_T(q)$ the drafter's cross-entropy on the target's text. We prove this rate for dependent text. The budget also picks the protocol, with sampled chains at small budgets and trees at large ones, and the protocol sets how sharp the drafter should be. We set a drafter's sharpness by raising its probabilities to a power. Across thirteen drafters in three families, the best sharpness is higher for eight-token chains than for $256$-node trees. With every choice fixed before testing, a sharpness calibrated for a $256$-node tree costs under $1\%$ more target calls on an eight-node tree than recalibrating, but $3\%$ to $7\%$ more on an eight-token sampled chain. On three larger Qwen3 and Gemma drafters, sharpness chosen from ten calibration responses cuts the tree's target calls on held-out responses by $10\%$ to $14\%$ over the untempered drafter. In vLLM with a Llama-3.2-1B draft model at temperature $1.5$, sampled drafting runs $1.94$ times faster than autoregressive decoding and default greedy drafting runs slower. Drafters should therefore be evaluated at their serving budget and tuned for its protocol.
\end{abstract}

\section{Introduction}

Speculative decoding \citep{leviathan2023fast,chen2023accelerating} lets a cheap drafter guess the next tokens of a large target model. The target checks all guesses in one forward pass and keeps the longest prefix it agrees with, and a rejection step makes the output distribution exactly the target's. Each target call can then emit several tokens, although wall-clock gains also depend on drafting and verification costs. In vLLM \citep{kwon2023vllm} with a Llama-3.2-1B draft model at decoding temperature $1.5$, however, the default greedy drafting runs slower than decoding without a drafter, while sampled drafting from the same drafter runs $1.94$ times faster. The drafter and its budget of three tokens are the same in both runs, and only the way the draft tokens are chosen differs. Greedy drafting is the limit of the tempered drafters below as $\beta$ grows without bound, so this gap is already a question of how sharp the drafter should be.

Drafters are used in two regimes. Serving engines such as vLLM draft a short chain of three to five tokens. Methods such as EAGLE-2 \citep{li2024eagle2} and Sequoia \citep{chen2024sequoia} grow a tree of dozens to hundreds of nodes and let the target pick a path through it. Yet a drafter is usually trained with one loss, judged by one number and run as trained. The loss is typically cross-entropy against the target, and the number is typically the acceptance rate of a single token. We show that the right number depends on the budget. In practice the budget also picks the protocol, with short sampled chains at small budgets and trees at large ones, and the protocol in turn sets how sharp the drafter should be.

We temper a drafter by raising its next-token probabilities to a power $\beta$ and renormalizing, so a larger $\beta$ gives a sharper drafter. For each drafter we count the target calls needed to regenerate the same complete responses with a sampled chain of eight tokens and with a $256$-node tree. In all thirteen drafters of three model families the chain's best $\beta$ on our grid is higher than the tree's. A chain and a large tree differ in both protocol and budget, so we also compare them at the same eight nodes, with every choice and criterion fixed before testing. Reusing the large tree's $\beta$ on an eight-node tree then costs under $1\%$ more target calls than choosing $\beta$ for the small tree, while reusing it on a sampled chain of eight costs $3.4\%$ to $6.5\%$ more than the chain's own choice at $T=1$ and $7.9\%$ to $16.4\%$ more at $T=0.6$. Ten calibration responses suffice to choose $\beta$ for both protocols without building a tree, and on the larger Qwen3 and Gemma drafters the chosen $\beta$ cuts the target calls of $256$-node trees by $10\%$ to $14\%$.

Matching the drafter to its protocol also changes how distillation objectives compare. Without tempering, the forward-KL drafter needs $11\%$ fewer target calls than the total-variation drafter on Qwen3 trees and $3\%$ more on sampled chains. Once each drafter is tempered for its protocol, the tree gap falls to $3\%$ and the chain gap reverses to under $1\%$. On Llama both tempered differences are under $1\%$.

Two results explain these findings. The first is an identity for trees that holds at every budget: the target accepts tokens until the draft cost $-\log q$ of its own text first reaches the largest draft cost in the tree (Figure~\ref{fig:first-passage}). For a tree of the $B$ prefixes that the drafter finds most likely, this threshold grows like $\log B$. The tree then accepts about $\log B/\CT$ tokens, with $\CT$ the average of $-\log q$ over text sampled from the target at temperature $T$. Forward-KL distillation minimizes this quantity. For memoryless text the rate follows from results on Tunstall codes applied to a mismatched source \citep{fabris1996tunstall}, and we prove it when each token depends on earlier ones. Lists of independently sampled drafts reach the same rate under a tail condition (Theorem~\ref{thm:rate}). In a model with a fresh target row at every prefix, recursive rejection sampling already reaches the best rate among token-by-token verifiers (Theorem~\ref{thm:converse} in Appendix~\ref{app:beyond}).

\begin{figure*}[t]
\centering
\includegraphics[width=\textwidth]{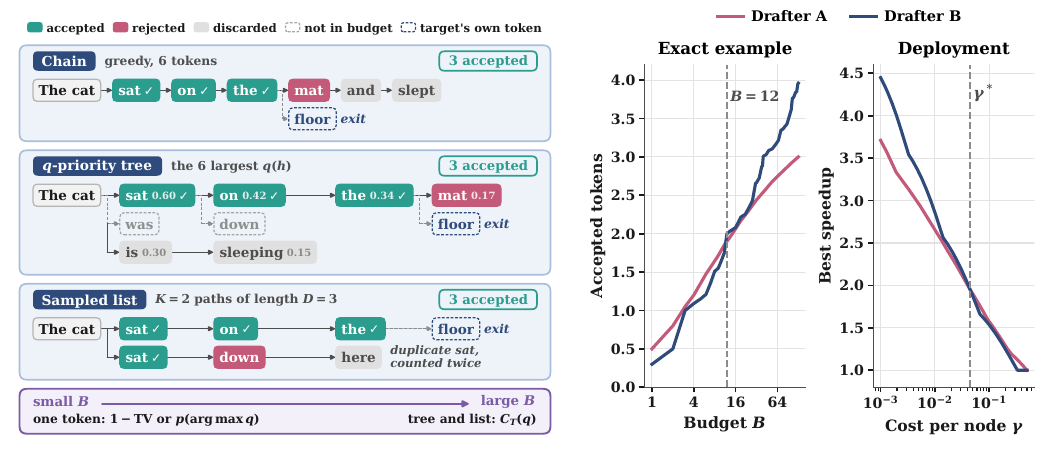}
\caption{\textbf{The budget decides the drafter.} Left: three ways to spend $B=6$ draft nodes after ``The cat''. The $q$-priority tree keeps the six prefixes with the largest draft probability $q(h)$, written inside each kept box, and the sampled list of $K=2$ paths of length $D=3$ pays twice for its repeated first token. On the target's continuation ``sat on the floor'' each protocol accepts three tokens, and in the tree ``floor'' falls below the budget cut. Middle: accepted tokens of $q$-priority trees for the two drafters of Proposition~\ref{prop:reversal}. Drafter A wins at small budgets. Drafter B has the lower cross-entropy and first wins at $B=12$ and is better for all sufficiently large budgets. Right: the best speedup over all budgets when each node costs $\gamma$ target calls. The preferred drafter switches at $\gamma^\ast=29/652$.}
\label{fig:overview}
\end{figure*}

The second result concerns tempering. A single sampled draft token is accepted with probability $1-\E\,\TV(p_T,q)$, and total variation can rank drafters opposite to cross-entropy. In the exact example of Figure~\ref{fig:overview} only the budget changes, and the better tree drafter switches at $B=12$. A solvable model shows how the two protocols pull the sharpness apart. A sampled chain of any length is best when the drafter matches the median of the target's next-token probability, and a tree of any budget is best at its mean. Either protocol can prefer the sharper drafter in this model, and all thirteen real drafters show the chain preferring it.

\paragraph{Contributions.}
(i) A first-passage identity for trees at every budget, the cross-entropy rate for dependent text, sampled lists and consecutive rounds, and a median and mean model for tempering (Sections~\ref{sec:theory} and~\ref{sec:reversal}). (ii) The different sharpness that one drafter needs on a sampled chain and on a $q$-priority tree in three model families, a test with every choice fixed in advance that attributes it to the protocol at a matched number of nodes, and a choice of the sharpness of new drafters from ten responses made before testing (Sections~\ref{sec:exp-tempered} to~\ref{sec:exp-reuse}). (iii) A remeasurement of distillation objectives after tempering, a check of the consecutive-rounds identity on complete responses, and serving speed in vLLM and SGLang (Sections~\ref{sec:exp-distill} to~\ref{sec:exp-serving}).

\section{Setup}
\label{sec:setup}

Let the target row $p(\cdot\mid h)$ and the draft row $q(\cdot\mid h)$ be the target's and the drafter's next-token distributions after a prefix $h$, both at decoding temperature $T$, over a vocabulary $\mathcal V$ of size $V$. For a draft prefix $h=x_{1:d}$ write $p(h)=\prod_{t\le d}p(x_t\mid x_{<t})$ and $q(h)=\prod_{t\le d}q(x_t\mid x_{<t})$. A round of speculative decoding drafts a set of prefixes, calls the target once on all of them, and emits the accepted draft tokens followed by one token from the target.

\begin{definition}[Lossless rounds and accepted length]
A round is lossless if, averaged over the drafting and verification randomness, the emitted text is distributed as the target's own continuation. Its accepted length $X$ is the number of accepted draft tokens, excluding the final target token, and $A(B)=\E X$ for a budget of $B$ draft nodes.
\end{definition}

\paragraph{Protocols.}
We study three protocols (Figure~\ref{fig:overview}, left).
A \emph{chain} drafts $k$ tokens one after another, either by sampling from $q$ or by taking $\arg\max q$.
A \emph{$q$-priority tree} $\Tq$ keeps the $B$ non-root prefixes with the largest draft probability $q(h)$. It is the global form of the dynamic trees of EAGLE-2. The target samples a continuation and accepts its longest prefix inside the tree, so a tree $\mathcal T$ accepts on average its coverage
\begin{equation}
A(\mathcal T)=\sum_{h\in\mathcal T}p(h).
\label{eq:coverage}
\end{equation}
A \emph{sampled list} draws $K$ independent paths of length $D$ from $q$ and verifies them token by token with recursive rejection sampling \citep{miao2024specinfer,sun2023spectr}. This verifier tries the candidates in turn against the remaining target mass and keeps the paths that agree with the accepted token. Its budget counts unmerged nodes, $KD\le B$.

\paragraph{Sharpness and what we count.}
A tempered drafter $q_\beta(\cdot\mid h)\propto q(\cdot\mid h)^\beta$ is sharper than $q$ when $\beta>1$ and flatter when $\beta<1$. The exponent $\beta$ is an inverse temperature, and we call it the drafter's sharpness. The word temperature always means the decoding temperature $T$. At a fixed root we measure the coverage \eqref{eq:coverage}. Over complete responses we count the target calls needed to generate the same text (Section~\ref{sec:exp}).

\paragraph{The two kinds of criteria.}
The large-budget quantity is the drafter's cross-entropy rate along the target's own text,
\begin{equation}
\frac1n\sum_{t=1}^{n}-\log q(Y_t\mid Y_{<t})\ \xrightarrow{\ \Pr\ }\ \CT,\qquad Y\sim p_T.
\label{eq:ce}
\end{equation}
Its finite-depth averages equal the target's entropy plus the KL divergence from target to drafter. The first term does not depend on the drafter, so $\CT$ ranks drafters as the forward-KL distillation loss on target samples does. The single-token quantities are
\begin{align}
\alpha_{\mathrm{rand}}(q)&=\E\sum_{x}\min\{p(x),q(x)\}=1-\E\,\TV(p,q),\notag\\
\alpha_{\mathrm{det}}(q)&=\E\,p\big(\arg\max_x q(x)\big),
\label{eq:single}
\end{align}
for one sampled and one greedy draft token \citep{leviathan2023fast}. A sampled token succeeds when the two distributions overlap, and a greedy token succeeds when the target likes the drafter's favorite.

\section{First passage and the cross-entropy rate}
\label{sec:theory}

A $q$-priority tree keeps the $B$ prefixes that the drafter finds most likely. Write $S_n=-\log q(Y_{1:n})$ for the draft cost of the first $n$ target tokens and $\theta_B$ for the largest draft cost of a prefix in the tree, its threshold. The tree contains every prefix of draft cost below $\theta_B$, none above it, and some of those at equality, with ancestors chosen before descendants. Let $T_{\ge}(t)$ and $T_{>}(t)$ be the first $n\ge1$ with $S_n\ge t$ and with $S_n>t$, and let $b_B$ be the target probability of the tree's prefixes of draft cost exactly $\theta_B$.

\begin{theorem}[First passage at every budget]\label{thm:fp}
(i) For every target, every drafter and every $B\ge1$, a $q$-priority tree with $B$ prefixes of positive draft probability satisfies $\Adet(B;q)=\E T_{\ge}(\theta_B)-1+b_B$ and
\begin{equation}
\E T_{\ge}(\theta_B)-1\ \le\ \Adet(B;q)\ \le\ \E T_{>}(\theta_B)-1.
\label{eq:fp}
\end{equation}
The two sides are equal if and only if the target almost surely visits no prefix of draft cost exactly $\theta_B$.
(ii) Suppose the target row $p$ and the drafter row $r$ do not change with the prefix, on a finite vocabulary of $V\ge2$ tokens with $r>0$. Let $\ell=-\log r(Y)$ with $Y\sim p$, $C=\E\ell$ and $m_2=\E\ell^2$. Then for every $B\ge1$
\begin{equation}
\frac{\theta_B}{C}\le\Adet(B)+1\le\frac{\theta_B}{C}+\frac{m_2}{C^2},
\label{eq:fpbound}
\end{equation}
and $\log[B(1-r_{\max})]\le\theta_B\le\log[(V-1)B+1]$.
(iii) Suppose in addition that neither the law of $\ell$ nor the law of $-\log r(X)$ with $X\sim r$ is supported in $d\mathbb{Z}$ for some $d>0$. Then as $B\to\infty$
\begin{equation}
\Adet(B)=\frac{\log B+\log H(r)+\rho}{C}-1+o(1),
\label{eq:fpsecond}
\end{equation}
where $\rho=m_2/(2C)$ and $H(r)=-\sum_x r(x)\log r(x)$ is the entropy of the drafter.
\end{theorem}

In part (ii) $C=\CT$, and we write $C$ for $\CT$ from here on. In the setting of (iii) the threshold is $\log(B\,H(r))+o(1)$ and the draft cost at exit exceeds it by $\rho$ on average, more so when a few tokens carry most of the draft cost. The identity in (i) needs no independence and no probability floor. Parts (ii) and (iii) apply Lorden's inequality \citep{lorden1970excess} and renewal theory to it (Appendix~\ref{app:fp-main}).

\begin{assumption}\label{as:main}
(i) The vocabulary is finite and $q(x\mid h)\ge\varepsilon>0$ for every prefix $h$ and token $x$. (ii) The limit \eqref{eq:ce} holds in probability with a constant $C>0$.
\end{assumption}

Condition (i) is a uniform floor over all prefixes, and Appendix~\ref{app:fp-first-order} weakens it for trees. Condition (ii) allows dependence across positions.

\begin{theorem}[Cross-entropy rate]\label{thm:rate}
Under Assumption~\ref{as:main}, the $q$-priority tree satisfies
\begin{equation}
\Adet(B;q)=\frac{\log B}{C}+o(\log B).
\label{eq:ratedet}
\end{equation}
Suppose in addition that the list verifier never reads unread suffixes or future rows, that the surviving candidate heads are conditionally i.i.d.\ given the current row, and that $K$ and $D$ are fixed before sampling and charged for $KD$ unmerged nodes (Appendix~\ref{app:list-interface}). If \textup{(R)} the expected number of further tokens accepted with a single remaining candidate is bounded uniformly over legal reachable histories, the sampled list with the best $K$ and $D$ satisfies
\begin{equation}
\begin{aligned}
\Alist(B;q)&:=\max_{KD\le B}\E\min(L_K,D)\\
&=\frac{\log B}{C}+o(\log B).
\end{aligned}
\label{eq:ratelist}
\end{equation}
\end{theorem}

\emph{In words:} to first order the drafter enters only through its cross-entropy on the target's own text. For fixed memoryless rows the tree part also follows from the analysis of Tunstall codes designed for one source and applied to another \citep{fabris1996tunstall}. In the finite Markov model of Appendix~\ref{app:second-order-list} lists and trees share the first-order term and separate at order $\log\log B/C$.

For trees the threshold is within a constant of $\log B$ under the floor, so by \eqref{eq:fp} and \eqref{eq:ce} the target leaves after about $\log B/C$ tokens (Appendices~\ref{app:tree-rate} and~\ref{app:list-rate}).

Condition \textup{(R)} is needed, since for $q=p$ a single chain accepts all $B$ tokens (Appendices~\ref{app:renewal-counterexample} and~\ref{app:markov-tail}).

\paragraph{Token-by-token verification.} The list rate is also an upper bound in a fresh-row model. When every prefix draws a fresh target row and the drafter differs from it on average, recursive rejection sampling reaches the best rate among verifiers that decide each token without reading ahead and keep only the agreeing drafts (Theorem~\ref{thm:converse} in Appendix~\ref{app:beyond}). Each accepted token cuts the surviving drafts by the drafter's probability of that token. Block verification \citep{sun2024block} reads ahead along a path and lies outside this class.

\begin{figure}[t]
\centering
\includegraphics[width=\columnwidth]{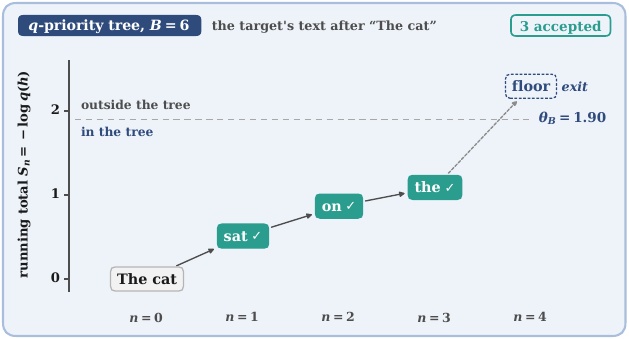}
\caption{\textbf{The tree exits at the first passage over $\theta_B$.} Each token of the target's text after ``The cat'' in Figure~\ref{fig:overview} adds its draft cost $-\log q$, and each box sits at the running total $S_n$. The $q$-priority tree with $B=6$ contains every prefix of cost below $\theta_B=1.90$. Its other three prefixes lie off the target's path and are not drawn. The total stays below $\theta_B$ for sat, on and the, and floor lifts it to $2.29$. The tree accepts $T_{\ge}(\theta_B)-1=3$ tokens, as in Theorem~\ref{thm:fp}(i). As $B$ grows, $\theta_B$ grows like $\log B$ and each target token adds $\CT$ on average, so the tree accepts about $\log B/\CT$ tokens.}
\label{fig:first-passage}
\end{figure}

\begin{corollary}[Consecutive rounds]\label{cor:consecutive}
Decode $M$ nonempty responses with $N$ tokens in total, growing a $q$-priority tree of $B$ nodes from the full prefix at the start of every round. Let $R_B$ be the number of rounds, one target call each, and $S$ the total draft cost $-\log q$ of the responses. (i) For every budget, $N/R_B=(S/R_B)/(S/N)$. (ii) Under Assumption~\ref{as:main}(i), if $B\to\infty$, $M\log B/N\to0$ and $S/N\to C_{\mathrm{pool}}>0$, then $N/(R_B\log B)\to1/C_{\mathrm{pool}}$.
\end{corollary}

Over consecutive rounds the output per target call is the mean draft cost of a round divided by the pooled cross-entropy $C_{\mathrm{pool}}=S/N$, and each full round costs $\log B$ nats up to a bounded error (Appendix~\ref{app:consecutive}). At practical budgets such as $B=256$ the identity (i) is exact, and Section~\ref{sec:exp-rate} uses it on replays.

\section{Budget-dependent rankings}
\label{sec:reversal}

\begin{proposition}[Opposite rankings]\label{prop:reversal}
Let the target emit i.i.d.\ tokens from $p=(0.5,0.3,0.2)$, and let $q_A=(0.6,0.39,0.01)$ and $q_B=(0.29,0.4,0.31)$. Then $\alpha_{\mathrm{rand}}(q_A)=0.81>0.79=\alpha_{\mathrm{rand}}(q_B)$ and $\alpha_{\mathrm{det}}(q_A)=0.50>0.30=\alpha_{\mathrm{det}}(q_B)$, while $C(q_A)=1.459>1.128=C(q_B)$. Hence $q_B$ wins at all large budgets in both protocols of Theorem~\ref{thm:rate}. For $q$-priority trees the first reversal is at $B=12$, with $\Adet=759/400$ against $2$.
\end{proposition}

Drafter A puts almost no mass on the third token. This costs little in total variation and much more in cross-entropy, because a deep tree must eventually follow the target into its less likely tokens. Since $q=p$ is best at every budget, such reversals occur among imperfect drafters, and every practical drafter is imperfect. For a fixed protocol and budget the exact training objective can be written down. For a chain of length $k$ with sampled drafting it is
\begin{equation}
J_k(q)=\sum_{d=1}^{k}\ \E_{Y\sim p}\prod_{t=1}^{d}\min\Big\{1,\frac{q(Y_t\mid Y_{<t})}{p(Y_t\mid Y_{<t})}\Big\},
\label{eq:chainobj}
\end{equation}
the expected number of accepted tokens. It has an unbiased estimator from target paths, and for a smooth finite-dimensional drafter family it is differentiable almost everywhere (Appendix~\ref{app:ranking-objectives}).

\paragraph{Tempering.}
The tempered drafters $q_\beta$ of Section~\ref{sec:setup} are the simplest family that lets the two criteria disagree. The cross-entropy of $q_\beta$ is convex in $\beta$, and its minimizer $\beta_0$ matches one moment of the target. The single-token optimum satisfies a different, quantile-type condition, and either optimum can be the larger one (Appendix~\ref{app:tempering-distinct}). A solvable model shows how a chain and a tree pull the sharpness apart.

\begin{proposition}[Median and mean]\label{prop:median-mean}
Let the alphabet be $\{1,0\}$, let the target row at every prefix be $(U_h,1-U_h)$ with $U_h$ an independent copy of a random variable $U$ on $[0,1]$, and let $m=\E U$. Let the drafter use the row $(x,1-x)$ at every prefix. A sampled chain of any length $k\ge1$ has the largest expected accepted length exactly when $x$ is a median of $U$. A $q$-priority tree of any budget $B\ge1$ with $x=m$ has the largest expected accepted length among all ancestor-closed trees of $B$ nodes.
\end{proposition}

In this model the chain optimum does not depend on the chain length, and the tree optimum is at the mean for every finite budget. At small budgets other values of $x$ can be optimal for the tree as well. With $U\in\{0.6,0.9\}$ and $\Pr(U=0.9)=3/5$ the median $0.9$ is optimal for trees with $B\le6$ and for no $B$ from $7$ to $256$, while the mean is $0.78$. Swapping the two probabilities puts the median $0.6$ below the mean $0.72$, so either protocol can prefer the sharper drafter (Appendix~\ref{app:median-mean}). Section~\ref{sec:exp-tempered} tests the order on real drafters.

\paragraph{From budgets to deployment.}
Measure the time of a round in target calls as $1+\gamma B+\delta D(B)$, where $\gamma$ is the marginal cost of a node, $\delta$ the cost of a serial drafter step and $D(B)$ the number of such steps. The speedup over autoregressive decoding is
\begin{equation}
S(B)=\frac{1+A(B)}{1+\gamma B+\delta D(B)},\qquad S(0)=1.
\label{eq:speedup}
\end{equation}

\begin{corollary}[Deployment]\label{cor:deploy}
Let $\delta=0$ and $A(B)=\log B/C+o(\log B)$. As $\gamma\to0$,
\begin{equation}
\begin{gathered}
\max_{B}S(B)=\frac{(1+o(1))\log(1/\gamma)}{C},\\
\frac{\log B^\ast}{\log(1/\gamma)}\to1 .
\end{gathered}
\label{eq:deploy}
\end{equation}
For a fixed feasible set and gain curve with $B/(1+\delta D(B))$ nondecreasing, the smallest and largest optimal budgets are nonincreasing in $\gamma$.
\end{corollary}

In this latency model cheap verification calls for large trees and a drafter with low cross-entropy, and expensive verification calls for short drafts. For the drafters of Proposition~\ref{prop:reversal} an exact rational computation places a deployment reversal at $\gamma^\ast=29/652$: both reach a speedup of $1.956$, with $7$ and $12$ nodes (Figure~\ref{fig:overview}, right).

\section{Experiments}
\label{sec:exp}

\subsection{Setup and two ways to count}
\label{sec:exp-setup}

We use three target and drafter families: Qwen3-8B with Qwen3-0.6B \citep{yang2025qwen3}, Llama-3.1-8B-Instruct with Llama-3.2-1B-Instruct \citep{grattafiori2024llama3}, and Gemma-3-12B with Gemma-3-1B and Gemma-3-270M \citep{gemma3}. Prompts come from GSM8K \citep{cobbe2021gsm8k} and Alpaca \citep{taori2023alpaca}. The target samples one response per prompt at $T=1$ (and at $T=0.6$ for one test in Section~\ref{sec:exp-reuse}), and every drafter is scored on the same text. Thirteen drafters have tree replays. Eight are development drafters: the original, forward-KL and total-variation drafters of Qwen3 and Llama and the two original Gemma drafters. Five are new drafters with the sharpness chosen before testing (Section~\ref{sec:exp-new}). Three of them are larger Qwen3 and Gemma drafters, Qwen3-1.7B, Qwen3-4B and Gemma-3-4B, and the other two are Llama-3.2-3B and a reverse-KL Llama drafter. A tempered drafter $q_\beta$ scales the drafter's output logits by $\beta$, so verification stays exact. Each round of decoding makes one target call, and we report the target calls needed to generate the same complete responses. This count differs from the mean accepted length at fixed positions, because a round starts wherever the previous round stopped (Table~\ref{tab:chain-replay}).

Chains are scored by their exact expected number of target calls, computed by dynamic programming over round starts. Trees are replayed round by round, each round growing a $256$-node $q_\beta$-priority tree from the current prefix. Development and new drafters are evaluated on two disjoint sets of $100$ held-out responses (Appendix~\ref{app:exp}).

\subsection{Chains prefer a sharper drafter than trees}
\label{sec:exp-tempered}

\begin{figure*}[t]
\centering
\includegraphics[width=\textwidth]{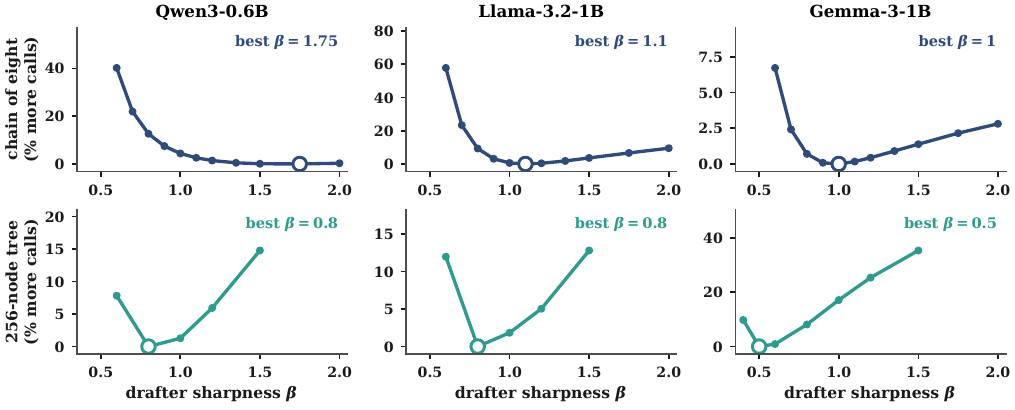}
\caption{\textbf{Chains and trees prefer a different sharpness of the same drafter.} Total target calls over $100$ held-out responses for the original drafter of each family, relative to the best $\beta$ of each protocol, marked by an open circle. Top: sampled chains of eight tokens. Bottom: $256$-node $q$-priority trees, replayed round by round.}
\label{fig:temp-order}
\end{figure*}

Section~\ref{sec:reversal} allows either order of the two best values of $\beta$, and we test the order on real drafters. On all eight development drafters the chain's best $\beta$ is higher than the tree's, and the order holds in all $20000$ resamples of responses (Figure~\ref{fig:temp-order} and Table~\ref{tab:temp-order}). Chains of three, five and eight tokens choose the same $\beta$, as the chain optimum does for every length in the model of Proposition~\ref{prop:median-mean}. The best $\beta$ itself lies on either side of one. The original Qwen3 drafter is best sharpened to $\beta=1.75$ on chains and flattened to $0.8$ on trees, while Gemma-3-1B is best untempered on chains and flattened to $0.5$ on trees.

At its tree optimum the original Qwen3 drafter needs $12.9\%$ fewer target calls on trees than at $\beta=1.5$ near its chain optimum. At its chain optimum it needs $11.2\%$ fewer target calls on chains than at $0.8$. The five new drafters with tree replays follow the same order, so the order holds for all thirteen drafters. It never reverses in the resamples, and for Llama-3.2-3B the two optima coincide at $\beta=1$ in $2\%$ of them.

\subsection{Ten responses choose the sharpness of new drafters}
\label{sec:exp-new}

For eight new drafters we chose $\beta$ for both protocols from ten calibration responses each. For chains we minimized the expected target calls of the calibration text over the grid. For trees we used two rules that build no tree, the cross-entropy minimizer and its refinement from the second-order term of Theorem~\ref{thm:fp}(iii). All choices were fixed before any tempered tree was replayed on these drafters. On all eight drafters the chain choice needs the fewest target calls on $100$ held-out responses, and it saves $0.2\%$ to $2.3\%$ against the fixed setting $\beta=1.2$ (Table~\ref{tab:blind-chain}).

Five of the eight drafters received tempered tree replays (Figure~\ref{fig:blind} and Table~\ref{tab:cross}). On the larger Qwen3 and Gemma drafters both tree rules choose $0.6$, and the tree at $0.6$ needs $10.4\%$ to $13.8\%$ fewer target calls than the untempered drafter. It also needs $4.1\%$ to $10.4\%$ fewer than at the chain's choice, while the chain needs $3.3\%$ to $3.9\%$ fewer at its own choice than at $0.6$. On the two Llama drafters the chain choice is $\beta=1$, and their trees save up to $3.7\%$ against it. Most of the gain comes from tempering the tree at all, and a separate $\beta$ for each protocol adds a further $0.2\%$ to $4.0\%$ of the combined target calls over the best shared $\beta$ in a post hoc comparison of the thirteen drafters (Appendix~\ref{app:shared}). We chose this cross comparison after seeing the chain results (Appendix~\ref{app:blind}).

\begin{figure*}[t]
\centering
\includegraphics[width=\textwidth]{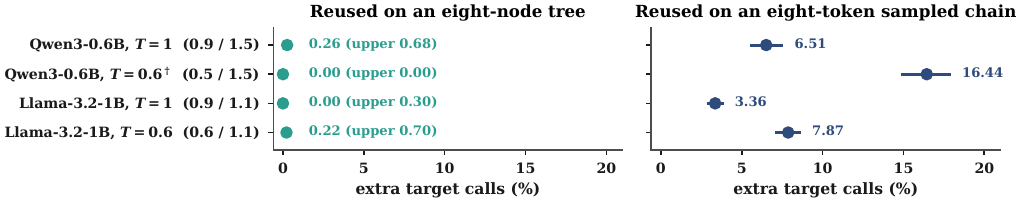}
\caption{\textbf{Reusing a sharpness calibrated for a $256$-node tree.} Extra target calls on $100$ held-out responses when the large tree's $\beta$ is reused with eight draft nodes, for the original Qwen3 and Llama drafters at two decoding temperatures. Left: on an eight-node tree, against the best $\beta$ on the grid, with one-sided $95\%$ upper bounds in parentheses. Right: on an eight-token sampled chain, against the chain's own calibrated $\beta$, with $95\%$ intervals. Labels give $\beta_{256}$ / $\beta_{\mathrm{chain}}$. All choices were fixed before testing. $^\dagger$For Qwen3 at $T=0.6$ both trees choose $0.5$, the lowest value of the grid, so the two choices coincide at its edge.}
\label{fig:reuse}
\end{figure*}

\begin{figure*}[t]
\centering
\includegraphics[width=\textwidth]{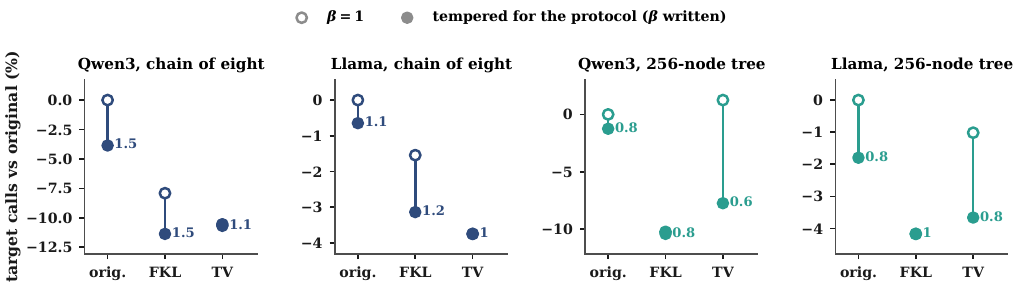}
\caption{\textbf{Tempering removes most of the gap between distillation objectives.} Total target calls relative to the original drafter at $\beta=1$, untempered (open) and at the best $\beta$ for the protocol (filled, $\beta$ written). Chains: $400$ held-out responses. Trees: $100$ held-out responses, with $\beta$ chosen on the same responses. When the untempered and tempered points coincide, only the filled point is shown.}
\label{fig:objectives}
\end{figure*}

\subsection{The protocol sets the sharpness at a matched budget}
\label{sec:exp-reuse}

The comparison of Section~\ref{sec:exp-tempered} changes the protocol and the budget together. In deployment they move together: small budgets go to sampled chains and large ones to trees, and in SGLang the fastest draft shrinks from a tree to a chain as the load grows (Section~\ref{sec:exp-serving}). To separate them we ask whether a sharpness calibrated for a $256$-node tree carries over to eight draft nodes, spent either on a tree or on a sampled chain. For the original Qwen3 and Llama drafters at $T=1$ we chose every $\beta$ on an eleven-point grid from $0.5$ to $1.75$ by full replay on $30$ calibration responses, fixed the choices and the criteria, and then counted target calls on $100$ held-out responses (Appendix~\ref{app:reuse}).

On an eight-node tree the large tree's $\beta$ needs $0.26\%$ more target calls than the best $\beta$ on the grid for Qwen3 and no more for Llama (Figure~\ref{fig:reuse}). The one-sided $95\%$ upper bounds are $0.68\%$ and $0.30\%$, and they account for picking the best grid point. On an eight-token sampled chain the same $\beta$ needs $6.51\%$ and $3.36\%$ more target calls than the chain's own calibrated $\beta$, or $4.94\%$ $[4.30,5.58]$ on average. A separate $\beta$ for each tree budget saves nothing over one shared $\beta$, $-0.07\%$ on average, and neither family shows a crossover. On these drafters the best sharpness follows the protocol and not the size of the tree. The budget changes how much a wrong sharpness costs: on the Qwen3 test responses, $\beta=1.5$ needs $3.5\%$ more target calls than $\beta=1$ on the eight-node tree and $12.3\%$ more on the $256$-node tree (Table~\ref{tab:reuse-t100}).

We repeated the test at the decoding temperature of the SGLang experiments, $T=0.6$, with new target responses and every $\beta$ chosen again on the responses to the same $30$ calibration prompts. The sharpness chosen for a $256$-node tree costs at most $0.7\%$ more target calls on an eight-node tree than the best $\beta$ there (Figure~\ref{fig:reuse}). On an eight-token sampled chain it costs $16.4\%$ more for Qwen3 and $7.9\%$ more for Llama than the chain's own choice, against $6.5\%$ and $3.4\%$ at $T=1$. For Qwen3 both trees choose the lowest value of the grid, so its best tree sharpness may lie below $0.5$. Lowering the temperature leaves the chain's best $\beta$ at $1.5$ and $1.1$, while the best $\beta$ of the $256$-node tree drops from $0.9$ to $0.5$ for Qwen3 and to $0.6$ for Llama. In all four cases the large tree prefers a drafter temperature $T/\beta$ between $1.0$ and $1.2$ (Appendix~\ref{app:reuse-t06}).

\subsection{Tempering removes most of the gap between distillation objectives}
\label{sec:exp-distill}

We distill Qwen3-0.6B and Llama-3.2-1B on responses of their targets with four objectives: forward KL, total variation, reverse KL and the chain objective $J_5$ of \eqref{eq:chainobj}. At $\beta=1$ the objectives rank differently on chains and on trees. On $329$ shared Qwen3 roots with eight draft nodes, the interaction between protocol and objective is $+0.230$ $[+0.156,+0.308]$ accepted tokens, with total variation ahead of forward KL on a sampled chain and behind it on a tree (Appendix~\ref{app:exp}).

Over complete responses at $\beta=1$ the split persists. On chains total variation needs $2.88\%$ $[2.49,3.26]$ fewer target calls than forward KL on Qwen3 and $2.24\%$ $[2.03,2.44]$ fewer on Llama, over $400$ held-out responses. On trees forward KL needs $11.33\%$ $[9.96,12.75]$ fewer target calls than total variation on Qwen3 and $3.18\%$ $[2.36,4.12]$ fewer on Llama, over $100$ held-out responses.

Tempering each drafter for its protocol changes these comparisons (Figure~\ref{fig:objectives}). On chains the selected values of $\beta$ are $1.5$ for forward KL and $1.1$ for total variation on Qwen3, and $1.2$ and $1$ on Llama. Forward KL then needs $0.77\%$ $[0.44,1.10]$ fewer target calls than total variation on Qwen3, while total variation still needs $0.63\%$ $[0.37,0.91]$ fewer on Llama. On trees the best values are $0.8$ for forward KL and $0.6$ for total variation on Qwen3, and $1$ and $0.8$ on Llama. The forward-KL lead then falls to $2.89\%$ $[2.05,3.74]$ on Qwen3 and $0.53\%$ $[-0.15,1.24]$ on Llama. Most of the gap between untempered objectives comes from comparing drafters that sit at different distances from their own best $\beta$.

\subsection{Pooled cross-entropy orders drafters over complete responses}
\label{sec:exp-rate}

Theorem~\ref{thm:rate} describes one tree grown at a fixed root, while decoding grows a new tree after every round, and over complete responses the output per target call factors exactly as $N/R=(S/R)/(S/N)$ (Corollary~\ref{cor:consecutive}). Across the $45$ tree configurations of the three families on the development responses, the order by output per call agrees with the order by pooled cross-entropy in $283$ of $318$ pairs within a family.

At fixed roots the order differs. At $329$ matched Qwen3 roots the original drafter's trees rank last of five, although its pooled cross-entropy ranks second (Table~\ref{tab:fp-estimate}). Over complete responses it moves to second, and the order of the five drafters is consistent with the pooled cross-entropy, with two adjacent pairs not separated (Table~\ref{tab:tree-replay}). Drafting difficulty persists along a response, and at these roots real trees accept about twice the first-order value $\log B/C$ (Proposition~\ref{prop:finite}(iii) in Appendix~\ref{app:beyond}). The identity of Theorem~\ref{thm:fp}(i) accounts for this gap: from the drafter's own threshold and sampled target text it misses the exact coverage at $B=256$ by $0.05$ tokens on average. A rule from the second-order term of Theorem~\ref{thm:fp}(iii) also chooses the tree's sharpness with lower regret than the cross-entropy rule (Appendix~\ref{app:exp}).

\subsection{Serving favors sampled drafting and short drafts under load}
\label{sec:exp-serving}

With separate draft models in vLLM, sampled drafting emits more tokens per round than greedy drafting at every decoding temperature, and at $T=1.5$ the Llama-3.2-1B draft model beats autoregressive decoding only with sampled drafting (Appendix~\ref{app:exp}). With EAGLE-3 heads \citep{li2025eagle3} in SGLang the fastest draft shrinks as the batch grows, as Corollary~\ref{cor:deploy} predicts when each node costs more. At batch $8$ the $8$-node tree is fastest in all twelve combinations of family, head and temperature, and at batch $32$ the three-token chain is fastest in all twelve (Table~\ref{tab:sglang}).

\raggedbottom
\section{Related work}

\paragraph{Verification.}
Speculative sampling \citep{leviathan2023fast,chen2023accelerating} accepts one sampled token with probability $1-\TV$. Multi-draft verification was cast as optimal transport by SpecTr \citep{sun2023spectr,khisti2024multidraft,hu2025optimal}, and block verification \citep{sun2024block} reads ahead along a chain. Tree methods include SpecInfer \citep{miao2024specinfer}, Sequoia \citep{chen2024sequoia} and the EAGLE family \citep{li2024eagle,li2024eagle2,li2025eagle3}. EAGLE-2 builds its tree layer by layer, and our rate carries over when each layer keeps at least $B$ nodes (Appendix~\ref{app:layerwise}). \citet{yan2025scaling} fit how the best number of verified paths falls with the batch size, as Corollary~\ref{cor:deploy} predicts.

\paragraph{Limits.}
Tunstall codes designed for one memoryless source and applied to another lose the KL divergence between the two in rate \citep{fabris1996tunstall}, with bounds on the lengths of individual codewords. For matched sources renewal theory gives the second-order term of Tunstall parsing trees \citep{janson2012renewal,drmota2010tunstall}. We add dependent text, sampled lists and an upper bound for token-by-token verification in a fresh-row model, and in \eqref{eq:fpsecond} we separate the threshold correction set by the drafter from the overshoot set by the target text. \citet{yin2024theoretical} bound the rejections of a chain through total variation. \citet{pankratov2025speed} model the token tree as a branching random walk. For acceptance probabilities i.i.d.\ across prefixes, a drafter that knows the target accepts $\log B$ over the target's entropy to first order, and other drafters at least $\log B$ over a cross-entropy, with dependent text and sampled drafts left open. Theorem~\ref{thm:rate} gives the matching upper bound for the $q$-priority tree, removes the independence assumption and covers sampled lists. The exponential races of \citet{kobus2025races} reach a denominator near a KL divergence. They share randomness, so Theorem~\ref{thm:converse} in Appendix~\ref{app:beyond} does not cover them. \citet{hu2026exit} bound exact path verifiers by the tree's target coverage, and we use such a verifier for deterministic trees.

\paragraph{Training drafters.}
DistillSpec \citep{zhou2024distillspec} distills drafters with several divergences and finds that the best one depends on task and decoding strategy. Our results give one reason: single-token and large-budget acceptance are different measures of a drafter. \citet{hu2026exit} train tree drafters with a cross-entropy weighted by the target mass leaving the tree at each node. \citet{zou2026variational} train drafters to maximize the acceptance of sampled draft paths. \citet{samarin2026lk} train EAGLE-3 heads for single-token acceptance and get longer sampled chains than with forward KL. All three fix one protocol, while we ask how the objective should change with the budget and the protocol it is spent on. HedgeSpec \citep{liu2026notabandit} selects drafters online from verified trajectories, while we choose the sharpness by protocol.

\section{Conclusion}

A single draft token is judged by total variation and a large tree by the drafter's cross-entropy on the target's text, and we proved the cross-entropy rate for dependent text, sampled lists and consecutive rounds. The budget therefore decides how a drafter should be measured, and in practice it also picks the protocol. The protocol then sets the sharpness. A sampled chain and a large tree prefer a different sharpness of the same drafter in all three families, and the difference remains at a matched budget of eight nodes. Tempering for the protocol removes most of the gap between distillation objectives. Each protocol's sharpness can be chosen from ten calibration responses without building a tree: a chain takes the $\beta$ with the fewest expected target calls, and a tree the $\beta$ that minimizes the drafter's cross-entropy or its second-order refinement. A smaller tree can keep this $\beta$, but a chain needs its own.

\section*{AI Use Statement}
We used a large language model assistant for writing and language polishing, and for retrieving and screening candidate related work (subsequently verified against the primary sources). All research decisions, experiments, and reported results are our own, and we take full responsibility for the content of this paper.

\section*{Impact Statement}
This paper presents work whose goal is to advance the field of Machine Learning. There are many potential societal consequences of our work, none which we feel must be specifically highlighted here.

\bibliography{refs}
\bibliographystyle{icml2027}

\newpage
\appendix
\onecolumn

\section{Notation}
\label{app:notation}

\begin{center}
\small
\begin{tabular}{@{}ll@{}}
\toprule
Symbol & Meaning \\
\midrule
$p=p_T(\cdot\mid h)$, $q=q(\cdot\mid h)$ & target and drafter next-token distributions at temperature $T$ \\
$p(h)$, $q(h)$ & probability of a prefix $h$ under the target and the drafter \\
$q_\beta\propto q^\beta$ & tempered drafter \\
$B$ & budget, the number of draft nodes ($KD$ unmerged nodes for lists) \\
$A(B)=\E X$ & expected accepted draft tokens per round, without the final target token \\
$\Tq$ & $q$-priority tree, the $B$ prefixes with the largest $q(h)$, Section~\ref{sec:setup} \\
$\CT$ & cross-entropy rate of the drafter on target samples, equation \eqref{eq:ce} \\
$\alpha_{\mathrm{rand}},\alpha_{\mathrm{det}}$ & single-token acceptance, equation \eqref{eq:single} \\
$S_n=-\log q(Y_{1:n})$, $\theta_B$ & draft cost of the first $n$ target tokens, largest draft cost of a prefix in $\Tq$ \\
$T_{\ge}(t)$, $T_{>}(t)$ & first $n\ge1$ with $S_n\ge t$ and with $S_n>t$ \\
$\ell$, $m_2$, $\rho$, $H(r)$ & token cost $-\log r(Y)$, its second moment, $m_2/(2C)$, entropy of the drafter \\
$F_B=V+(V-1)B$ & frontier size of a tree with $B$ selected non-root prefixes and the root \\
$I$, $\Psi$, $H(m)$ & full-scheme, local and deterministic denominators, equation \eqref{eq:chain} \\
$d_r$ & average KL from target to drafter, $C-\E H(\bP)$ \\
$\gamma,\delta,D(B)$ & cost per node, cost per serial drafter step, number of serial steps \\
\bottomrule
\end{tabular}
\end{center}

\paragraph{Recursive rejection sampling.} With current target row $p_1=p$ and candidates $x_1,\dots,x_k$ drawn from $q$, candidate $j$ is accepted with probability $\min\{1,p_j(x_j)/q(x_j)\}$. After a rejection the row is updated to
\begin{equation}
p_{j+1}=\frac{(p_j-q)_+}{\|(p_j-q)_+\|_1},
\label{eq:rrs}
\end{equation}
and if all candidates fail the verifier samples from $p_{k+1}$. The output token has law $p$. On a candidate acceptance, the paths whose heads agree with the accepted token continue. If all candidates reject, the residual token is emitted and the round ends.

\section{Token-by-token verification and the first-order rate}
\label{app:beyond}\label{sec:converse}

\begin{theorem}[Token-by-token converse]\label{thm:converse}
Consider $K$ independent paths from $q$ in a model where each prefix receives a fresh row type, with $q\ge\varepsilon$ and a positive average mismatch. Let a verifier, at every reached state, (a) choose the output token without reading unread suffixes or future rows, (b) output the current target distribution after averaging over the current candidate heads and its own randomness, and (c) introduce no new candidates, keep only the paths that agree with the output and end the round after a correction. Then
\begin{equation}
\E L_K\le\frac{\log K}{C}+o(\log K),
\label{eq:converse}
\end{equation}
and recursive rejection sampling attains this bound.
\end{theorem}

\emph{In words:} no verifier of this kind can make independently sampled drafts beat the cross-entropy rate, because every accepted token cuts the surviving drafts by the drafter's probability of that token. The theorem leaves out verifiers that read ahead along a path, such as block verification \citep{sun2024block}, and these can be faster. With fresh target rows no lossless verifier exceeds $\log B/d_r$ to first order, where $d_r=C-\E H(\bP)$ is the average KL from target to drafter. A resampling construction \citep{andrieu2018uniform} reaches this rate but may need serial target calls (Appendix~\ref{app:anchor}), and lookahead on the draft rows reaches it in some structured posteriors (Appendix~\ref{app:lookahead}). Its best rate in general is open.

\paragraph{Beyond the first-order rate.}
Three constructions isolate what the rate leaves open: competition from off-path branches, the state in which the target leaves the tree, and the weighting of responses.
\begin{proposition}[Three effects beyond the first-order rate]\label{prop:finite}
(i) For a point-mass target there are two drafters with identical records along the target path, down to every target and draft row on it, whose $q$-priority trees accept $8$ and $1$ tokens at $B=256$.
(ii) Let a target emit tokens that follow the hidden chain $(1-a)I+a\mathbf 1\pi^\top$ with $\pi=(0.9,0.1)$, drafted by $r=(0.9,0.1)$. For $a=1$ and $a=0.1$ the one-step law and the rate $3.076\log B$ coincide, yet at $B=64$ the trees accept $10.78$ and $22.31$ tokens.
(iii) Let each response $\omega$ satisfy $A_\omega(B)/\log B\to1/C(\omega)$. If $\{A_\omega(B)/\log B\}$ is uniformly integrable over responses, then $A(B)/\log B\to\E[1/C(\omega)]\ge1/\E[C(\omega)]$.
\end{proposition}
In part (i) the thresholds of Theorem~\ref{thm:fp}(i) differ, $5.55$ and $0.95$ nats, because off-path branches compete for the budget. The records along the target path leave out only the threshold $\theta_B$, and the drafter computes it from its own tree without calling the target. Theorem~\ref{thm:fp}(i) then turns $\theta_B$ and target text into the accepted length (Section~\ref{sec:exp-rate}). In part (ii) the thresholds coincide and the exit state makes the difference (Appendix~\ref{app:fp-persistence-decomposition}). In part (iii) two drafters can be ranked one way by the pooled cross-entropy and the other way by $\E[1/C(\omega)]$ and by their large trees (Proposition~\ref{lem:fp-mixture-ranking}). The coefficient $\E[1/C(\omega)]$ belongs to trees grown at fixed roots. Over consecutive rounds on a whole batch of text the pooled cross-entropy governs the output per target call (Corollary~\ref{cor:consecutive}).

\section{Proofs}
\label{app:proofs}

\subsection{The frontier and the deterministic-tree rate}
\label{app:tree-rate}

Throughout this appendix the vocabulary has $V\ge2$ symbols. The constant
$\varepsilon$ is independent of the prefix and the budget. Write
\[
 q_{\max}=1-(V-1)\varepsilon,
 \qquad a=-\log q_{\max}>0,
 \qquad b=\log(1/\varepsilon).
\]
Every target-path draft cost therefore belongs to $[a,b]$. A fixed
tie-breaking rule is used when two prefixes have the same draft probability.

\begin{lemma}[Frontier sandwich]\label{lem:frontier}
Let $\mathcal F_B$ contain the first prefix outside $\Tq$ on each infinite
path. Then $\mathcal F_B$ is a complete prefix code with
$F_B=V+(V-1)B$ words, its draft probabilities sum to one, and
\begin{equation}
 \frac{\varepsilon}{F_B}\le q(w)\le\frac{1}{\varepsilon F_B}
 \qquad(w\in\mathcal F_B).
 \label{eq:frontier}
\end{equation}
\end{lemma}

\begin{proof}
Start with the root's $V$ children as the frontier. Selecting a prefix for
the tree replaces that frontier word by its $V$ children. This adds $V-1$
frontier words and preserves the sum of their draft probabilities. The
largest currently available prefix is also the largest remaining prefix
in the entire infinite tree, since each descendant has smaller probability
than its ancestor. This procedure constructs precisely $\Tq$.

Initially the largest frontier probability is at most $1$ and the smallest
is at least $\varepsilon$, so their ratio is at most $1/\varepsilon$.
Suppose the largest probability before an expansion is $\pi$. Every old
frontier probability is at least $\varepsilon\pi$ by induction, and each
new child has probability at least $\varepsilon\pi$. Every probability
after the expansion is at most $\pi$. The ratio bound is thus preserved.
The frontier has total probability one, so its minimum is at least
$\varepsilon/F_B$ and its maximum is at most $1/(\varepsilon F_B)$.
\end{proof}

\paragraph{Proof of the tree part of Theorem~\ref{thm:rate}.}
Let $Y\sim p_T$ be a complete target continuation, and define
\[
 S_n=\sum_{t=1}^n-\log q(Y_t\mid Y_{<t}),
 \qquad
 \tau_B=\min\{n\ge1:Y_{1:n}\notin\Tq\}.
\]
Saturating verification accepts $X_B=\tau_B-1$ draft tokens. The exit
prefix belongs to $\mathcal F_B$, so
\begin{equation}
 |S_{\tau_B}-\log F_B|\le b.
 \label{eq:exit}
\end{equation}
Set $t_B=\log F_B$ and $C=\CT$. For $0<\eta<1$, take
$n_- =\lfloor(1-\eta)t_B/C\rfloor$ and
$n_+ =\lceil(1+\eta)t_B/C\rceil$. Monotonicity of $S_n$ gives
\[
 \{\tau_B\le n_-\}\subseteq\{S_{n_-}\ge t_B-b\},
 \qquad
 \{\tau_B\ge n_+\}\subseteq\{S_{n_+}\le t_B+b\}.
\]
The two probabilities tend to zero by Assumption~\ref{as:main}(ii).
Indeed, their thresholds divided by $n_-$ and $n_+$ tend respectively
to $C/(1-\eta)>C$ and $C/(1+\eta)<C$. Consequently
$\tau_B/t_B\to1/C$ in probability. Since $S_n\ge an$,
\[
 0\le\frac{\tau_B}{t_B}\le\frac{t_B+b}{at_B}.
\]
This deterministic bound gives uniform integrability. Thus
$\E\tau_B/t_B\to1/C$. Finally $t_B/\log B\to1$, which proves
\eqref{eq:ratedet}. The argument does not require independent positions.

\subsection{The list interface and its conditional tail condition}
\label{app:list-interface}

The sampled-list statements use the following operational interpretation.
Conditional on the revealed history and the current row, the $k$ surviving
candidate heads are independent with law $q$. Proposal randomizations in
the unread suffixes remain independent conditional on the common proposal
tree. If future rows are random and shared at common prefixes, integrating
out those rows need not leave entire suffixes independent. The required
operational statement is that the heads are conditionally independent
each time the next common row is revealed, and the unrevealed environment
keeps its specified conditional law. The output decision may
read the current heads and current rows. It may not read suffix tokens,
future row types, or future random seeds. No new candidate is introduced.
After a candidate is accepted, every candidate with the accepted head is
retained, including a previously rejected candidate with that head. Its
unread suffix is still valid because its suffix has not been examined.
If all candidates are rejected, the residual token is emitted and the
round ends. A residual token that happens to agree with a rejected head
does not restart that candidate.

For completeness, the row update \eqref{eq:rrs} is exact. If the current
residual is $r$, one proposal accepts token $x$ with mass
$\min\{r(x),q(x)\}$. The rejection mass is
$z=\sum_x(r(x)-q(x))_+=\TV(r,q)$. Conditional on rejection, the new row
is $(r-q)_+/z$. Therefore the accepted mass plus $z$ times the new row is
$r$. Iterating this identity proves that the output, including the final
correction, has the original target law. If $z=0$, rejection has
probability zero and the undefined residual is never used. This is the
standard recursive rejection construction
\citep{leviathan2023fast,miao2024specinfer,sun2023spectr}.

Condition (R) is imposed on the operational history just described. Let
$L^{(1)}$ be the number of additional successes of the one-candidate
recursive-rejection chain, under the conditional law of its unobserved
future. We assume
\begin{equation}
 \mathcal H=
 \sup_{\text{legal reachable histories with one candidate}}
 \E[L^{(1)}\mid\text{history}]<\infty.
 \label{eq:residual}
\end{equation}
The supremum does not condition on an entire unrevealed future
environment. The distinction matters in persistent environments.

Two uniform estimates will be useful. At a state with $k$ candidates,
write $N_x$ for the number with head $x$. For every $u>0$, the conditional
Hoeffding bound and a union bound give
\begin{equation}
 \Pr\left(\max_x|N_x/k-q(x)|>u\mid\text{history and current row}\right)
 \le 2V e^{-2ku^2}.
 \label{app:counts}
\end{equation}
This bound controls all heads before the verifier chooses its output.
There is no assumption that the chosen count is an unbiased binomial
variable. Also, every residual row $r$ satisfies
$\sum_x\min\{r(x),q(x)\}\ge\varepsilon$. To see this, choose a
coordinate with $r(x)\ge1/V\ge\varepsilon$. Each subsequent proposal
therefore rejects with conditional probability at most $1-\varepsilon$,
and the probability that all $k$ proposals reject is at most
$(1-\varepsilon)^k$.

At $k\ge2$, the first two heads differ with conditional probability at
least $\delta_0=2\varepsilon^2$. On this event the process either dies
or retains at most $k-1$ candidates, regardless of the accepted head.
Candidate counts never increase. Successive conditioning consequently
bounds the mean time to reach one candidate or death from $k\le m$ by
$(m-1)/\delta_0$. Adding \eqref{eq:residual} gives the bound
\begin{equation}
 \E[\text{remaining accepted length}\mid k\le m,\text{history}]
 \le (m-1)/\delta_0+\mathcal H.
 \label{app:small-list}
\end{equation}
No independence between these count-reduction events is needed.

\subsection{Proof of the list part of Theorem~\ref{thm:rate}}
\label{app:list-rate}

First let the $K$ proposal paths have unlimited depth, and write $L_K$
for the number of successes before correction. Put $n=\log K$,
$m=\lceil n^{1/2}\rceil$, and $u=n^{-1/8}$. Stop after the first
attempt that kills the process or leaves fewer than $m$ candidates.
Denote this number of attempts by $T_K$. Set
$\rho=(1+q_{\max})/2<1$. For all sufficiently large $K$, whenever
$k\ge m$ and the count event in \eqref{app:counts} is good, a successful
step with head $Y$ satisfies
\begin{equation}
 \varepsilon/2\le k'/k\le\rho,
 \qquad
 \left|\log(k/k')+\log q(Y)\right|\le2u/\varepsilon.
 \label{app:count-log}
\end{equation}
Let $J_K=\lceil\log(K/m)/|\log\rho|\rceil+1=O(\log K)$.
If no bad count event or complete rejection occurs before stopping,
the process stops within $J_K$ attempts. A union bound over these
attempts, each conditional on its history, bounds the probability of
any exception by
\[
 J_K\left(2Ve^{-2mu^2}+(1-\varepsilon)^m\right)=o(1).
\]
On the complementary event all $T_K$ attempts succeed, and the final
count lies between $\varepsilon m/2$ and $m$. Summing
\eqref{app:count-log} along the accepted path gives
\begin{equation}
 S_{T_K}=\log K-\log k_{T_K}+O(u\log K)
          =\log K+o(\log K).
 \label{app:list-cost}
\end{equation}

Complete the path after a rejection by its correct residual token and
then ordinary target sampling. At each reached history, the row identity
above makes this completed path a target continuation. The non-lookahead
interface ensures that revealing the next environment and candidate
suffixes preserves their specified conditional laws. Hence the
$S_t$ in \eqref{app:list-cost} is evaluated on a path governed by
\eqref{eq:ce}, even though a token conditional on acceptance alone need
not have the target law. Since $S_t$ is increasing, the same two
deterministic-threshold argument used for trees yields
$T_K/\log K\to1/C$ in probability.

We next justify convergence of expectations. Choose a fixed $m_0$ so
large that, for every $k\ge m_0$ and every current row,
\[
 \Pr\{\max_x N_x\le\rho k\mid\text{history}\}\ge1/2.
\]
This follows from \eqref{app:counts} with a fixed positive deviation.
On this event a successful step contracts the count by $\rho$, and
failure ends the process. Thus, for $m\ge m_0$, $T_K$ is stochastically
dominated by the time needed for $J_K$ successes in independent
Bernoulli$(1/2)$ trials. One can construct this domination by using a
fresh uniform random variable at each attempt and the conditional
probability lower bound. In particular,
\[
 \E T_K=O(\log K),\qquad \E T_K^2=O((\log K)^2).
\]
The normalized stopping times are uniformly integrable, so
$\E T_K/\log K\to1/C$. Before this stopping time the number of
successes differs from $T_K$ by at most one. After it, the expected
remaining length is at most $(m-1)/\delta_0+\mathcal H=o(\log K)$
by \eqref{app:small-list}. Markov's inequality controls this remainder
in probability as well. We have proved
\begin{equation}
 \frac{L_K}{\log K}\longrightarrow\frac1C
 \text{ in probability and in }L^1,
 \qquad
 \E L_K=\frac{\log K}{C}+o(\log K).
 \label{app:infinite-list}
\end{equation}

Truncating the same paths at a predetermined depth $D$ gives the exact
coupling $L_{K,D}=\min(L_K,D)$. If $D/\log K\to t\in[0,\infty]$,
uniform integrability in \eqref{app:infinite-list} gives
\[
 \frac{\E L_{K,D}}{\log K}\longrightarrow\min\{t,1/C\}.
\]
For every $\xi>0$, \eqref{app:infinite-list} and the finite expectations
at each fixed $K$ supply a constant $c_\xi$ such that
$\E L_K\le(1/C+\xi)\log K+c_\xi$ for all $K\ge1$.
Since $KD\le B$ implies $K\le B$, this proves the upper bound in
\eqref{eq:ratelist}. For the lower bound, choose any fixed $t>1/C$ and
set $D=\lceil t\log B\rceil$ and $K=\lfloor B/D\rfloor$.
Then $\log K\sim\log B$ and $D/\log K\to t$, giving the lower bound.
Both $K$ and $D$ are selected before the candidates are sampled.

\subsection{A finite-state sufficient condition for (R)}
\label{app:markov-tail}

Let the current state be $s$ in a finite set. The target and proposal
rows are $p_s$ and $q_s$. After emitting $x$, the next state has law
$Q(s'\mid s,x)$. This next state is revealed only after the token
decision and is conditionally independent of the verification
randomness. Define the target transition matrix and single-candidate
success kernel by
\begin{equation}
 M_{ss'}=\sum_xp_s(x)Q(s'\mid s,x),
 \qquad
 R_{ss'}=\sum_x\min\{p_s(x),q_s(x)\}Q(s'\mid s,x).
 \label{eq:kernel}
\end{equation}
Assume $M$ is irreducible, $q_s(x)\ge\varepsilon$, and at least one
state has $p_s\ne q_s$. Since $q_s$ is positive,
$\min\{p_s(x),q_s(x)\}>0$ exactly when $p_s(x)>0$. Thus $R$ and $M$
have the same directed support, and $R$ is irreducible. Its row sum is
$1-\TV(p_s,q_s)$, with a strict deficit in at least one row.

To see directly that $\rho(R)<1$, choose a leaking state $s_0$. From
each state there is an $R$-positive path to $s_0$. There are finitely
many states, so some integer $n_0$ and $\zeta>0$ give a probability
at least $\zeta$ of absorption within $n_0$ attempts from every state.
Consequently $\|R^{jn_0}\|_\infty\le(1-\zeta)^j$. The Neumann
series converges and
\[
 U=\left\|(I-R)^{-1}\mathbf1\right\|_\infty<\infty.
\]
The vector $(I-R)^{-1}\mathbf1$ counts attempts up to and including
the failed attempt. The expected number of accepted tokens is
$(I-R)^{-1}R\mathbf1=(I-R)^{-1}\mathbf1-\mathbf1$. Thus (R) holds
with $\mathcal H\le U-1$. The conditional future law after every
legal history depends only on the current state, so this bound is
uniform over the histories required in \eqref{eq:residual}.

The stationary distribution $\pi$ of $M$ gives
\[
 g(s)=\sum_xp_s(x)(-\log q_s(x)),\qquad C=\sum_s\pi_sg(s).
\]
The finite-state Markov additive law of large numbers gives
\eqref{eq:ce}. Aperiodicity is not needed. This sufficient condition
concerns the stated finite-state model. A generic hidden-state
description of difficulty does not by itself make $-\log q$ a
finite-state additive reward.

\subsection{Proof of the token-by-token converse}
\label{app:token-converse}

For Theorem~\ref{thm:converse}, each new physical prefix receives an
independent type $\Theta$ with rows $(p_\Theta,q_\Theta)$. Duplicate
paths at a shared prefix see the same type. The uniform floor holds
for all types, and
\[
 C=\E\sum_xp_\Theta(x)(-\log q_\Theta(x)),
 \qquad \eta=\E\TV(p_\Theta,q_\Theta)>0.
\]
The interface in Appendix~\ref{app:list-interface} applies. In
particular, current candidate heads are conditionally independent,
future types are not inspected, and the output law at each history
and current type, averaged over the candidate heads and verification
randomness, is $p_\Theta$. Merely having the correct law after averaging
over an entire round is not this requirement.

Give a live count $k$ the potential $\phi(k)=\log k$ and give death
potential zero. At the current history and type, let $a_x$ be the
probability of accepting token $x$ and continuing, and let $b_x$ be
the probability of emitting it as a correction and stopping. Then
$a_x+b_x=p_\Theta(x)$. Let $f=\sum_xb_x$.
On acceptance of $Y$, the new count is at most $N_Y$. Set
$u_k=k^{-1/4}$ and $\delta_k=2V\exp(-2\sqrt{k})$.
For sufficiently large $k$, the good count event implies
\[
 \log(k/k')\ge-\log q_\Theta(Y)-u_k/\varepsilon.
\]
On its complement the potential drop is nonnegative and the omitted
draft cost is at most $b$. A correction drops the potential by
$\log k$. Therefore
\begin{align}
 \E[\phi(k)-\phi(k')\mid\text{history},\Theta]
 &\ge\sum_xa_x(-\log q_\Theta(x))+f\log k-e_k\notag\\
 &\ge g(\Theta)+f(\log k-b)-e_k,
 \qquad e_k=u_k/\varepsilon+b\delta_k\longrightarrow0.
 \label{app:converse-drift}
\end{align}
The error bound does not depend on the particular local verifier.
The current fresh type is independent of the history and count
before it is revealed. Averaging \eqref{app:converse-drift} over it
therefore gives a drift at least $C-e_k$ whenever $\log k\ge b$.

Fix $0<\xi<C$ and choose $m$ with $e_k\le\xi$ and $\log k\ge b$
for all $k>m$. Stop on reaching $k\le m$ or death. Summing the drift
up to a bounded truncation of this time and using nonnegative terminal
potential gives an expected number of attempts at most
$\log K/(C-\xi)$. Monotone convergence removes the truncation.
For $2\le k\le m$, the same count-reduction argument as before gives
at most $(m-1)/\delta_0$ expected attempts until one candidate or
death. At one candidate, statewise correctness bounds its successful
mass at token $x$ by both $p_\Theta(x)$ and $q_\Theta(x)$, hence its
acceptance probability is at most $1-\TV(p_\Theta,q_\Theta)$.
Fresh types make its conditional failure probability at least
$\eta$. The remaining expected number of attempts is at most
$1/\eta$. We obtain the uniform bound
\begin{equation}
 \E L_K\le\frac{\log K}{C-\xi}
       +\frac{m-1}{\delta_0}+\frac1\eta.
 \label{app:converse-finite}
\end{equation}
First let $K\to\infty$, and then let $\xi\downarrow0$. This proves
\eqref{eq:converse}, uniformly over the specified verifiers.
Recursive rejection satisfies the interface, has
$\mathcal H\le1/\eta$, and attains the coefficient by
\eqref{app:infinite-list}.

This is a converse for independent proposal paths and a particular
non-lookahead interface. It does not cover shared-randomness coupling
of proposal candidates, correction states that change the future
target law, or a verifier that reads future proposal tokens or rows
before committing the current token.

\subsection{Proof of the second-order list expansion}
\label{app:second-order-list}

\begin{proposition}[Second-order gap]\label{prop:second}
In the finite Markov model of Appendix~\ref{app:markov-tail}, with recursive rejection lists that keep every matching candidate and are charged for $KD$ unmerged nodes,
\begin{align}
\Alist(B)&=\frac{\log B-\log\log B}{C}+O(1),\notag\\
\Adet(B)&=\frac{\log B}{C}+O(1).
\label{eq:second}
\end{align}
\end{proposition}

Charged for $KD$ unmerged nodes, these sampled lists match the deterministic tree at first order and fall behind it by $\log\log B/C$ at second order. The bounded term of the list does not converge to a constant in general (Proposition~\ref{lem:fp-list-periodic}), while Theorem~\ref{thm:fp} gives a constant for trees with fixed non-lattice i.i.d.\ rows. Lattice trees can oscillate as well.

We now use the finite Markov model of Appendix~\ref{app:markov-tail},
with all model parameters fixed as $B\to\infty$. The list keeps all
matching unread suffixes. We first prove the stronger intermediate
statement
\begin{equation}
 \E L_K=\frac{\log K}{C}+O(1).
 \label{app:list-bounded-remainder}
\end{equation}
Let $h$ solve the finite Poisson equation
$h-Mh=g-C\mathbf1$. Shift it so that $0\le h\le H$, with
$H=\max h-\min h$. A solution exists because $\pi g=C$.
Use live-state potential
$\Phi(k,s)=\log k+H-h(s)$ and death potential zero.

Take $u_k=k^{-1/4}$ in \eqref{app:counts}. On its good event,
$|\log(k/N_x)+\log q_s(x)|\le2u_k/\varepsilon$ for every head.
On its complement the absolute difference, whenever an acceptance
occurs, is at most $\log k+b$. Thus the conditional expected error
in replacing the accepted logarithmic count drop by the accepted
draft cost is at most
\[
 e_k=2k^{-1/4}/\varepsilon
       +2V(\log k+b)e^{-2\sqrt{k}}.
\]
Let $f_k$ be the probability of complete rejection, so that
$f_k\le(1-\varepsilon)^k$. The accepted and correction token
masses sum to $p_s$, and a next state given a token follows $Q$.
Expanding the two cases and using $g-h+Mh=C$ gives
\begin{align}
 \E[\Delta\Phi\mid k,s]
  &=C+f_k(\log k+H)\notag\\
  &\quad-f_k\E[-\log q_s(Y)+h(S')\mid\text{correction}]+r_{k,s},
  \qquad |r_{k,s}|\le e_k.
 \label{app:poisson-count-drift}
\end{align}
If $f_k=0$, its product is understood as zero. In particular,
\begin{equation}
 \bigl|\E[\Delta\Phi\mid k,s]-C\bigr|
 \le b_k:=e_k+(1-\varepsilon)^k(\log k+H+b)
 =O(k^{-1/4}).
 \label{app:summable-drift-error}
\end{equation}

Choose a fixed $m_0$ large enough for these bounds and for the uniform
count-contraction probability of at least $1/2$. Partition counts
$k\ge m_0$ into bands
\[
 I_j=[m_0\rho^{-j},m_0\rho^{-(j+1)})\qquad(j\ge0).
\]
Number attempts from $t=0$, and let $k_t$ be the count just before
attempt $t$. Candidate counts never increase. One contraction by $\rho$ leaves
the current band permanently, so the expected number of attempts in
each band is at most two. Let $T$ be the first attempt after which
the count is below $m_0$ or the process dies. Then
\begin{equation}
 \E\sum_{t<T} b_{k_t}
 \le 2\sum_{j\ge0}\sup_{k\in I_j}b_k<\infty,
 \label{app:band-error-sum}
\end{equation}
uniformly in $K$. The first term is dominated by a geometric series
in $\rho^{j/4}$, and both exponential terms are summable.

The negative-binomial domination gives $\E T=O(\log K)$.
Sum \eqref{app:poisson-count-drift} up to $T\wedge n$ and then let
$n\to\infty$. For fixed $K$ the stopped potentials are bounded by
$\log K+H$, and \eqref{app:band-error-sum} bounds the total drift
error. Initial potential is $\log K+O(1)$ and terminal potential
lies between zero and $\log m_0+H$. Hence
$C\E T=\log K+O(1)$. The number of successes before $T$ differs
from $T$ by at most one. The small-count remainder has a uniformly
bounded expectation by \eqref{app:small-list}. This proves
\eqref{app:list-bounded-remainder}.

We also need a truncation estimate. The large-count time is dominated
by the waiting time for
\[
 n_K=\left\lceil\frac{\log(K/m_0)}{|\log\rho|}\right\rceil+1
\]
Bernoulli$(1/2)$ successes. If $G$ has the geometric distribution on
$1,2,\ldots$ with parameter $1/2$, then
$\E e^{\theta G}=e^\theta/(2-e^\theta)$ for $0<\theta<\log2$.
Consequently, for some constants $c_1,c_2$ independent of $K$,
$\E e^{\theta T}\le c_1K^{c_2}$.
At counts below $m_0$, every count decrease has a uniform geometric
tail, and the single-candidate absorption time has an exponential
tail because $\rho(R)<1$. Equivalently, the finitely many states
$(k,s)$ with $1\le k<m_0$ form a transient finite-state chain.
After reducing $\theta$ if needed, its remaining lifetime has a
uniform exponential moment. Conditional expectation at $T$ yields
\begin{equation}
 \E e^{\theta L_K}\le c_3 K^{c_2},
 \qquad
 \E(L_K-D)_+\le c_4K^{c_2}e^{-\theta D}.
 \label{app:list-truncation-tail}
\end{equation}
The last bound follows by summing
$\Pr(L_K>D+j)\le c_3K^{c_2}e^{-\theta(D+j)}$ over integers $j\ge0$.
Finitely many small values of $K$ are absorbed into the constants.

Now put $a_C=1/C$. Equation~\eqref{app:list-bounded-remainder} gives
\[
 \E\min(L_K,D)\le\min\{D,a_C\log K+c_0\}
\]
with a constant $c_0$ valid for every $K$. If
$D<(a_C/2)\log B$, the first bound is already smaller than the
claimed asymptotic upper bound for large $B$. Otherwise $K\le B/D$
implies
\[
 \E\min(L_K,D)
 \le a_C\log B-a_C\log D+c_0
 \le a_C\log B-a_C\log\log B+O(1).
\]
For the matching lower bound, fix
$c>\max\{1/C,c_2/\theta\}$, set $D=\lceil c\log B\rceil$, and
$K=\lfloor B/D\rfloor$. The tail in
\eqref{app:list-truncation-tail} is $o(1)$, so
\[
 \E\min(L_K,D)=a_C\log K+O(1)
 =a_C\log B-a_C\log\log B+O(1).
\]
This proves the first formula in \eqref{eq:second} under the stated
hard budget of $KD$ unmerged nodes.

\subsection{The deterministic bounded remainder and the comparison}
\label{app:second-order-tree}

For the deterministic formula in Proposition~\ref{prop:second}, assume
the actual target-path draft cost has the finite Markov additive
representation just used. The reference may vary with the state.
Write $\ell_t=-\log q(Y_t\mid Y_{<t})$, denote the Markov state after
$t$ emitted tokens by $W_t$, and use the same Poisson solution $h$. In
the natural target-path filtration,
\[
 S_n-Cn+h(W_n)-h(W_0)
\]
is a martingale. For $z\ge0$, define the natural threshold time
$T(z)=\inf\{n\ge0:S_n\ge z\}$. It is a stopping time bounded by
$\lceil z/a\rceil$. Its overshoot is at most $b$, so optional stopping
gives
\[
 \frac{z-H}{C}\le\E T(z)\le\frac{z+b+H}{C}.
\]
Set $t_B=\log F_B$. The pathwise frontier bound \eqref{eq:exit} and
strictly positive increments imply
\[
 T((t_B-b)_+)\le\tau_B\le T(t_B+b).
\]
This sandwich does not require $\tau_B$ itself to be a stopping time
in the natural filtration. In particular, the proof does not expose
future row information from the entire constructed tree before
applying optional stopping. The preceding bounds yield
\begin{equation}
 \frac{\log F_B-b-H}{C}-1
 \le\Adet(B)\le
 \frac{\log F_B+2b+H}{C}-1.
 \label{app:tree-poisson-bound}
\end{equation}
Thus $\Adet(B)=\log B/C+O(1)$. Subtracting the list formula gives
\[
 \Adet(B)-\Alist(B)=\frac{\log\log B}{C}+O(1).
\]
This comparison concerns the specified RRS list charged for $KD$ unmerged nodes
and the complete deterministic tree. It is not an upper bound over
all random trees or all verifiers, and it does not apply to a budget
that charges only distinct nodes.

An $O(1)$ remainder need not converge to a constant. For example, take
$r=(1/2,1/2)$, a target that always emits symbol $1$, and breadth-first
tie breaking with symbol $1$ first. At $B_d=2^{d+1}-2$ the tree has
all nodes through depth $d$, so $\Adet(B_d)=d$. The next selected
node is $1^{d+1}$, so $\Adet(B_d+1)=d+1$. The corresponding
remainders after subtracting $\log B/\log2$ tend to $-1$ and $0$.
The finite exact-rational checks in
\texttt{checks/second\_order\_check.py} of the supplementary material verify this example and the
formula $\E L_{K,D}=\sum_{d=1}^D[1-(1-s^d)^K]$ for a point-mass
target with proposal probability $s$. They are checks of finite
identities, not a substitute for the preceding general proof.

\subsection{The ranking reversal and the chain objective}
\label{app:ranking-objectives}

\paragraph{Proof of Proposition~\ref{prop:reversal}.}
The coordinatewise overlaps are
\[
\sum_i\min(p_i,q_{A,i})=\frac12+\frac3{10}+\frac1{100}
=\frac{81}{100},\qquad
\sum_i\min(p_i,q_{B,i})=\frac{29}{100}+\frac3{10}+\frac15
=\frac{79}{100}.
\]
The largest coordinates of $q_A$ and $q_B$ are the first and second
coordinates, respectively. Their greedy single-token acceptance values
are therefore $1/2$ and $3/10$. Direct substitution gives
\[
C_A=-\tfrac12\log(3/5)-\tfrac3{10}\log(39/100)-\tfrac15\log(1/100)
\approx1.458929411038147,
\]
\[
C_B=-\tfrac12\log(29/100)-\tfrac3{10}\log(2/5)-\tfrac15\log(31/100)
\approx1.128060993863644.
\]
The decimal displays are floating-point evaluations. The strict
inequality does not depend on them, since
\[
\exp\{10(C_A-C_B)\}
=\left(\frac{29}{60}\right)^5
 \left(\frac{40}{39}\right)^3 31^2
=\frac{19711214189}{720725850}>1.
\]
Both proposals have the uniform floor $1/100$. A single remaining
candidate has a fixed acceptance probability strictly below one, so
condition \textup{(R)} holds. Theorem~\ref{thm:rate} applies to both
protocols and gives the eventual strict preference for $q_B$.

For the finite tree calculation, initialize a maximum-priority queue
with the three one-token words. Removing a word $w$ adds $p(w)$ to the
accepted length and inserts the three children with priorities
$q(w)q_i$ and target masses $p(w)p_i$. Every queue operation and sum can
be performed with rational numbers. The resulting first twelve values
are
\begin{center}
\renewcommand{\arraystretch}{1.7}
$\begin{array}{lcccccccccccc}
\toprule
B&1&2&3&4&5&6&7&8&9&10&11&12\\
\midrule
\Adet(B,q_A)
&\frac12&\frac45&\frac{21}{20}&\frac65&\frac{27}{20}&\frac{59}{40}
&\frac{313}{200}&\frac{41}{25}&\frac{343}{200}&\frac{179}{100}
&\frac{741}{400}&\frac{759}{400}\\
\Adet(B,q_B)
&\frac3{10}&\frac12&1&\frac{109}{100}&\frac{23}{20}&\frac{121}{100}
&\frac{34}{25}&\frac{151}{100}&\frac{31}{20}&\frac{33}{20}&\frac74&2\\
\bottomrule
\end{array}$
\end{center}
This proves that the first strict reversal occurs at $B=12$.
The computation is an exact rational enumeration, not a numerical
grid. It is implemented in
\texttt{checks/ranking\_reversal\_check.py}.
For each proposal, equal prefix probabilities have the same token
counts. This follows by comparing prime factors in the displayed
rational coordinates. Equal priorities therefore also have equal
target masses, so the values do not depend on the order of ties.
The finite calculation and the asymptotic theorem establish the first
crossing and the eventual order. They do not by themselves assert
that there are no further crossings after $12$.

\paragraph{Exact chain objective.}
Fix the target, a finite vocabulary and a finite chain length $k$.
For a word $y_{1:d}$, the probability that all its tokens are proposed
and accepted by single-candidate recursive rejection sampling is
\[
\prod_{t=1}^d q(y_t\mid y_{<t})
 \min\left\{1,\frac{p(y_t\mid y_{<t})}{q(y_t\mid y_{<t})}\right\}
=\prod_{t=1}^d\min\{p(y_t\mid y_{<t}),q(y_t\mid y_{<t})\}.
\]
Summing over words and then using
$\E X=\sum_{d=1}^k\Pr(X\ge d)$ gives \eqref{eq:chainobj}.
Tokens with zero target probability make no contribution to this
sum. The ratio in its target-sampling form only needs to be defined
on target-supported paths.
For one independent target path $Y_{1:k}$, the random variable
\[
\widehat J_k(Y)=\sum_{d=1}^k\prod_{t=1}^d
\min\left\{1,\frac{q(Y_t\mid Y_{<t})}{p(Y_t\mid Y_{<t})}\right\}
\]
lies in $[0,k]$ and has expectation $J_k(q)$.
An average of such variables is an unbiased value estimator.

To state differentiability, let $q=q_\theta$ have continuously
differentiable coordinates on an open subset of a finite-dimensional
parameter space. On each compact parameter neighborhood the finite
path sum is locally Lipschitz, since the minimum of two locally
Lipschitz functions is locally Lipschitz. It is therefore
differentiable almost everywhere. At a parameter at which the relevant
minima are differentiable, its derivative is the expectation of the
pathwise derivative of $\widehat J_k$, because the path sum is finite
and the target law does not depend on $\theta$.
If an additional random initial context is averaged over, exchanging
this derivative and that expectation requires an integrable bound on
the local derivatives. Unbiased estimation of the value does not
require that derivative assumption.

\subsection{Tempering, calibration and distinct-node cost}
\label{app:tempering-distinct}

\paragraph{Convexity and calibration.}
First fix a strictly positive reference vector $r$. Put
$\ell_i=\log r_i$, $Z(\beta)=\sum_i e^{\beta\ell_i}$ and
$r_{\beta,i}=e^{\beta\ell_i}/Z(\beta)$ for $\beta\ge0$.
Let $\bP$ be the target row and $m=\E\bP$. The expected
cross-entropy is
\[
C(\beta)=\log Z(\beta)-\beta\sum_i m_i\ell_i.
\]
Differentiating this finite sum gives
\[
C'(\beta)=\sum_i r_{\beta,i}\ell_i-\sum_i m_i\ell_i,
\qquad
C''(\beta)=\operatorname{Var}_{r_\beta}(\ell_i)\ge0.
\]
It is strictly convex at every finite $\beta$ if $r$ is nonuniform.
A finite interior minimizer $\beta_0>0$ consequently satisfies
\begin{equation}
\E\left[\sum_i q_{\beta_0}(i\mid H)\log q(i\mid H)\right]
=\E\left[\sum_i p(i\mid H)\log q(i\mid H)\right].
\label{eq:calib}
\end{equation}
Here the outer expectation is over the target's context law, held
fixed while $\beta$ changes. For a fixed reference this reduces to
$\sum_i r_{\beta_0,i}\log r_i=\sum_i m_i\log r_i$.
For varying contexts the same calculation is averaged over contexts,
provided differentiation is dominated by integrable first and second
log-probability moments. A common uniform floor is a sufficient
condition. The second derivative is the expected conditional
variance. Thus a common sharpness matches one average moment. It
does not generally match every row or recover the whole vector $m$.
At $\beta=0$ the correct condition is the one-sided inequality
$C'(0)\ge0$. A minimizer can also occur only as $\beta\to\infty$.
For a uniform reference every sharpness gives the same proposal.

\paragraph{The single-token condition and two opposite orders.}
For an unrestricted proposal $s$ the single-token objective is the
concave function $\alpha(s)=\sum_i\E\min(\bP_i,s_i)$.
Its coordinatewise supergradient intervals are
\[
\left[\Pr(\bP_i>s_i),\Pr(\bP_i\ge s_i)\right].
\]
At a positive simplex maximizer there is a common multiplier $\lambda$
belonging to every one of these intervals. Concavity makes this
simplex condition both necessary and sufficient. Boundary coordinates
have the corresponding one-sided conditions.
On the sharpness curve the tangent is
\[
\dot r_{\beta,i}=r_{\beta,i}(\ell_i-\mu_\beta),
\qquad \mu_\beta=\sum_i r_{\beta,i}\ell_i.
\]
At an interior local optimum with no atoms at the thresholds, the
necessary condition is
\[
\sum_i\Pr(\bP_i>r_{\beta,i})r_{\beta,i}(\ell_i-\mu_\beta)=0.
\]
With atoms, zero must belong to the interval of tangent projections
of the displayed supergradients. The left derivative must be
nonnegative and the right derivative nonpositive. These are only
necessary conditions on the curved family, since its objective need
not be concave in $\beta$.

For an explicit example, take $r=(4/5,1/5)$ and write $U=\bP_1$.
For a binary proposal $(x,1-x)$,
$\alpha=1-\E|U-x|$, so a median of $U$ maximizes acceptance.
Let $U=3/5$ with probability $3/5$ and $U=9/10$ with probability $2/5$.
Its unique median is $3/5$ and its mean is $18/25$. Hence
\[
\beta_{\rm single}=\frac{\log(3/2)}{\log4}
<\frac{\log(18/7)}{\log4}=\beta_0.
\]
Instead assign probabilities $2/5$ and $3/5$ to the same two target
rows. The unique median becomes $9/10$ and the mean becomes $39/50$.
Now
\[
\beta_{\rm single}=\frac{\log9}{\log4}
>\frac{\log(39/11)}{\log4}=\beta_0.
\]
All values are exact analytic expressions. These two examples prove
that neither ordering of the optima is universal.

\begin{proposition}[Sharpening is free under distinct-node cost]\label{prop:plateau}
Fix a strictly positive reference $r$ and a finite $\beta\ge0$. Let target rows be i.i.d.\ across prefixes with $\E\,\TV(\bP,r_\beta)>0$. Draw $K$ independent paths of length $D$ from $r_\beta$, verify them by recursive rejection, choose $K$ and $D$ before sampling, and charge the expected number of distinct non-root prefixes in the list. The best accepted length under expected cost at most $B$ is $\log B/\min_{0\le\lambda\le\beta}C(\lambda)+o(\log B)$.
\end{proposition}

\paragraph{The model for Proposition~\ref{prop:plateau}.}
Fix $r_i>0$ and a finite $\beta\ge0$. At every prefix the reference
proposal is the same vector $s=r_\beta$. Target rows are independent
and identically distributed across prefixes, independently of the
drafting randomness, and
$\eta=\E\TV(\bP,s)>0$. Draw $K$ independent length-$D$ paths from
$s$ and apply the recursive rejection list protocol. Both integers are
chosen before drawing the paths. Let $N(K,D)$ be the number of
distinct non-root prefixes in the whole generated list. The budget
constraint is $\E N(K,D)\le B$. Generating duplicate paths is free in
this mathematical cost model. We optimize over these predetermined
integers $K,D$. We do not condition on a favorable realized tree or
resample until a hard distinct-node budget holds.

\begin{lemma}[Expected occupancy exponent]
\label{lem:app-occupancy}
For a fixed positive vector $s$, define
\[
c(v,s)=-\sum_i v_i\log s_i,\qquad
h_s(c)=\max_{v\in\Delta_V}
 \{H(v)-(c(v,s)-c)_+\}.
\]
If $D\to\infty$ and $\log K/D\to c\in(0,\infty)$, then
\[
\frac{\log\E N(K,D)}D\longrightarrow h_s(c).
\]
\end{lemma}
\begin{proof}
Let $n_d$ be the expected number of occupied prefixes at depth $d$.
Independence of the paths gives
\[
n_d=\sum_{w\in\mathcal V^d}\{1-(1-s(w))^K\}.
\]
For $0\le x\le1$,
\[
(1-e^{-1})\min(1,Kx)
\le1-(1-x)^K\le\min(1,Kx).
\]
The lower bound follows from $(1-x)^K\le e^{-Kx}$ and
$1-e^{-u}\ge(1-e^{-1})\min(1,u)$. The upper bound follows from
the union bound and the trivial bound by one.
For a depth-$D$ word of empirical type $v$, its probability is
$e^{-Dc(v,s)}$. Its type class has between
$(D+1)^{-V}e^{DH(v)}$ and $e^{DH(v)}$ words, and there are at most
$(D+1)^V$ types. Applying the preceding inequality to every type shows
that $D^{-1}\log n_D$ differs by $O(\log(D+1)/D)$ from
\[
\max_{v\text{ a }D\text{-type}}
 \{H(v)-(c(v,s)-D^{-1}\log K)_+\}.
\]
The objective is continuous on the compact simplex, and the types
become dense. Its maximum therefore converges to $h_s(c)$.
Every occupied prefix has an occupied descendant at the next depth,
so $n_d$ is nondecreasing. Consequently
$n_D\le\E N(K,D)\le Dn_D$, completing the proof.
\end{proof}

\paragraph{Optimization over $K$ and $D$.}
Put $C=-\sum_i m_i\log s_i>0$.
The list-length argument in Appendix~\ref{app:list-rate}, specifically
\eqref{app:infinite-list}, gives $L_K/\log K\to1/C$ in probability and in mean in the present
fresh-row model. Its small-population bound also makes $\E L_K$
bounded when $K$ is bounded. These facts use $\eta>0$.
For $\log K/D\to c\in(0,\infty)$, bounded truncation gives
\[
\frac{\E\min(L_K,D)}D\longrightarrow\min(1,c/C).
\]
Lemma~\ref{lem:app-occupancy} then gives the acceptance per logarithmic
cost
\[
\frac{\E\min(L_K,D)}{\log\E N(K,D)}
\longrightarrow\frac{\min(1,c/C)}{h_s(c)}.
\]
The equivalent representation
\[
h_s(c)=\max_v\min\{H(v),c-\KL(v\|s)\}
\]
shows that $h_s$ is nondecreasing and concave, with $h_s(0)=0$.
For completeness, the minimum is jointly concave in $(v,c)$.
Mixing maximizers at two values of $c$ proves concavity after
maximization. If $c\le C$, concavity gives
$h_s(c)/c\ge h_s(C)/C$. If $c\ge C$, monotonicity gives
$h_s(c)\ge h_s(C)$. Thus the last ratio is maximized at $c=C$
and its maximum is $1/h_s(C)$.

There are two unbounded endpoint regimes to check. If
$\log K/D\to\infty$ and $D\to\infty$, then
$K(\min_i s_i)^D\to\infty$. Every depth-$D$ word is occupied with
probability tending uniformly to one, so
$\log\E N(K,D)/D\to\log V$. The acceptance is at most $D$.
This gives a ratio at most $1/\log V\le1/h_s(C)$.
If $\log K/D\to0$ and $K\to\infty$, fix $a>0$ and take
\[
d=\left\lceil\frac{(1+a)\log K}{H(s)}\right\rceil\le D
\]
for all sufficiently large $K$.
Under the product law $s$, the total mass of depth-$d$ words with
$-\log s(w)\ge(1+a/2)\log K$ tends to one by the law of large
numbers. On these words $Ks(w)\le K^{-a/2}$. The occupancy bound
therefore gives $n_d\ge(1-e^{-1})(1-o(1))K$, and hence
$\log\E N(K,D)\ge(1-o(1))\log K$.
Using $\E\min(L_K,D)\le\E L_K\sim\log K/C$ gives a ratio at most
$1/C\le1/h_s(C)$. Bounded $K$ or bounded $D$ gives bounded
acceptance and cannot improve a positive logarithmic coefficient.
Every optimizing sequence has a subsequence in one of these cases,
so they prove the upper bound.

For the lower bound, fix $a>0$ and choose
\[
D=\left\lfloor\frac{\log B}{h_s(C)+a}\right\rfloor,
\qquad K=\lfloor e^{CD}\rfloor.
\]
The occupancy lemma makes $\E N(K,D)\le B$ for all large $B$.
The truncated list limit gives $\E\min(L_K,D)/D\to1$.
Letting $a\downarrow0$ proves
\begin{equation}
\sup_{K,D:\,\E N(K,D)\le B}\E\min(L_K,D)
=\frac{\log B}{h_s(C)}+o(\log B).
\label{app:expected-distinct-rate}
\end{equation}

\paragraph{The plateau identity.}
Now set $s=r_\beta$ and $z=\sum_i m_i\log r_i$.
Since $C(\beta)=\log Z(\beta)-\beta z$, direct substitution gives
\[
h_{r_\beta}(C(\beta))
=\max_v\{H(v)-\beta(z-\textstyle\sum_i v_i\log r_i)_+\}.
\]
For any $0\le\lambda\le\beta$, the nonnegativity of
$\KL(v\|r_\lambda)$ gives
\[
H(v)\le C(\lambda)+\lambda\left(z-\sum_i v_i\log r_i\right).
\]
Subtracting $\beta$ times the positive part of the expression in
parentheses proves
$h_{r_\beta}(C(\beta))\le C(\lambda)$.
Let $\lambda_*$ minimize the continuous convex function $C$ on
$[0,\beta]$. If $0<\lambda_*<\beta$, take $v=r_{\lambda_*}$.
Its log-reference moment is $z$ and its entropy is $C(\lambda_*)$,
so it attains the upper bound. If $\lambda_*=0$, the optimality
condition is $V^{-1}\sum_i\log r_i\ge z$. The uniform vector then
attains $\log V=C(0)$. If $\lambda_*=\beta>0$, the condition is
$\sum_i r_{\beta,i}\log r_i\le z$. Taking $v=r_\beta$ makes the
objective exactly $C(\beta)$. The case $\beta=0$ is immediate.
We have proved
\[
h_{r_\beta}(C(\beta))=\min_{0\le\lambda\le\beta}C(\lambda).
\]
Together with \eqref{app:expected-distinct-rate}, this proves
Proposition~\ref{prop:plateau} in the stated expected-cost model.
If the unrestricted minimum over $\beta\ge0$ is achieved at
a finite $\beta_0$, every finite $\beta\ge\beta_0$ has the same
first-order denominator. This is a first-order plateau, not equality
of finite-budget values or of generation costs. If
$\bP=r_\beta$ almost surely, the mismatch condition fails and a
single chain can accept linearly in $B$ instead.

\subsection{Median and mean sharpness in a binary model}
\label{app:median-mean}

This section states Proposition~\ref{prop:median-mean} precisely and proves it.

\begin{proposition}[Binary drafts for a sampled chain and a priority tree]
\label{prop:binary-median-mean}
Consider a single round starting at a fixed, previously unexamined root, and count accepted draft tokens as in Section~\ref{sec:setup}. Assume the following.
\begin{enumerate}
\item The alphabet is $\{1,0\}$. Each physical prefix $h$ receives an independent copy $U_h$ of a random variable $U$ on $[0,1]$, and the target row at $h$ is $(U_h,1-U_h)$. Given this environment the target uses its usual autoregressive law. Write $m=\E U$. Atoms, including at zero and one, are allowed.
\item The drafter uses the same row $q_x=(x,1-x)$ at every prefix and has no access to the target environment.
\item A sampled chain proposes $k\ge1$ tokens from $q_x$ with fresh independent draws. Its verifier uses single-candidate speculative sampling in draft order. Given proposal $z$ at $h$, it accepts with probability $\min\{1,p(z\mid h)/q_x(z)\}$ using fresh randomness. At the first rejection it emits a correction drawn in proportion to $(p(\cdot\mid h)-q_x)_+$ and ends the round. If all $k$ proposals are accepted, it emits a bonus target token.
\item The tree protocol uses the global $q_x$-priority tree of Section~\ref{sec:setup}. It keeps the $B\ge1$ highest-priority nonroot prefixes of positive probability, with ancestors first in a fixed tie order independent of the environment. Verification follows the target continuation until its first token outside the tree.
\end{enumerate}
\emph{Sampled chain.} Put $\alpha(x)=1-\E|U-x|$ and $\mathcal M=\{x\in[0,1]:\Pr(U\le x)\ge\tfrac12,\ \Pr(U\ge x)\ge\tfrac12\}$. The expected accepted length is $\sum_{d=1}^k\alpha(x)^d$, and its maximizers over $x\in[0,1]$ are exactly the median set $\mathcal M$.

\emph{Priority tree.} At every finite budget $B$, taking $x=m$ maximizes the expected accepted length. It attains the optimum over all ancestor-closed trees of $B$ nonroot nodes chosen independently of the target environment, including random choices of such trees. Other values of $x$ can attain the same optimum.
\end{proposition}

\begin{proof}
Given a fresh row $U_h=u$, the probability of both proposing and accepting token $z$ is $\min\{q_x(z),p(z\mid h)\}$. Summing over the two symbols gives $1-|u-x|$. Condition on the identities of the accepted tokens so far and on all randomness used to decide their acceptance. The prefix reached is selected by events at its strict ancestors. Its own row still has the law of $U$, the next proposal still has law $q_x$, and the next uniform acceptance draw is fresh. A pre-sampled chain can be exposed lazily because the verifier does not inspect its suffix before its current decision. The conditional probability of one more acceptance is therefore $\alpha(x)$ whenever the chain is still alive and fewer than $k$ proposals have been checked. Iterating gives $\Pr(X\ge d)=\alpha(x)^d$ for $1\le d\le k$, and summing the tail probabilities gives the mean.

The sum of powers is strictly increasing in $\alpha\in[0,1]$. The function $f(x)=\E|U-x|$ is convex with one-sided derivatives $f'_-(x)=2\Pr(U<x)-1$ and $f'_+(x)=2\Pr(U\le x)-1$. These follow from one-sided difference quotients bounded by one in absolute value. The minimum occurs exactly at the points with $f'_-(x)\le0\le f'_+(x)$. This gives all of $\mathcal M$, including an interval of medians when the law puts half its mass on either side of a gap. The derivative argument extends $f$ to the real line, so it also covers medians at the endpoints.

For a fixed word $w$ let $a(w)$ and $b(w)$ count its ones and zeros. Given the environment, the target probability $p(w)$ is a product of row coordinates along the word, read at distinct prefixes. Independence therefore gives $w_m(w):=\E p(w)=m^{a(w)}(1-m)^{b(w)}$. For a deterministic tree $\mathcal T$, the coverage identity \eqref{eq:coverage} gives $\E X=\sum_{w\in\mathcal T}w_m(w)$. For a random tree independent of the environment the same identity holds given the tree. Independence of the tree selection matters here, since a selection that used the target rows could change their law by conditioning on membership.

The sum of any $B$ word masses is at most the sum of the $B$ largest masses. For $0<m<1$ each child has strictly smaller mass than its parent, so the $B$ largest nonroot masses form an ancestor-closed tree. Equal masses at the cutoff may be resolved by the tie order without changing the sum. The draft $q_m$ ranks words by exactly $w_m(w)$ and thus attains the bound. If $m=0$ or $m=1$, the target is deterministic almost surely. Selecting its first $B$ prefixes accepts $B$ tokens, the largest possible value. Averaging over independently randomized trees cannot increase either bound.
\end{proof}

\begin{lemma}[Monotone tree coverage]\label{lem:mm-monotone}
In the setting of Proposition~\ref{prop:binary-median-mean}, for every $B$ the expected accepted length of the $q_x$-priority tree is nondecreasing in $x$ on $(0,m]$ and nonincreasing on $[m,1)$.
\end{lemma}

\begin{proof}
For $0<x<1$ the tree ranks words by increasing cost $a(w)+\lambda(x)b(w)$ with $\lambda(x)=\log(1-x)/\log x$, and $\lambda$ is strictly increasing in $x$. The target mass ranks words by the same cost with $\lambda(m)$ in place of $\lambda(x)$. Take $x_1<x_2$, a word entering the top $B$ at $x_2$ relative to $x_1$ and a word leaving it. Their cost difference, entering minus leaving, is affine in $\lambda$, nonnegative at $\lambda(x_1)$ and nonpositive at $\lambda(x_2)$. It therefore stays nonpositive at every $m\ge x_2$ and nonnegative at every $m\le x_1$. Both trees have exactly $B$ nodes, so equally many words enter and leave. When $m\ge x_2$ every entering word has target mass at least that of every leaving word, and pairing them shows that the coverage does not decrease from $x_1$ to $x_2$. The case $m\le x_1$ is symmetric. The argument allows ties at either comparison point, and continuity of the mass of each fixed tree in the target mean extends it to $m=0$ and $m=1$.
\end{proof}

\paragraph{Consecutive rounds.} In this model every round starts at a fresh prefix, so the rounds are independent and identically distributed. The long-run output per target call is therefore one plus the expected accepted length of a single round, and Proposition~\ref{prop:binary-median-mean} also orders the drafters by output per call.

\begin{remark}[Sharpness and reachability]
\label{rem:binary-median-mean-range}
Let the reference row be $r=(r_1,1-r_1)$ with $0<r_1<1$. For finite $\beta\ge0$ as in Appendix~\ref{app:tempering-distinct},
\[
 x(\beta)=\frac{r_1^\beta}{r_1^\beta+(1-r_1)^\beta},\qquad
 x'(\beta)=x(\beta)(1-x(\beta))\log\frac{r_1}{1-r_1}.
\]
If $r_1>1/2$, the image is $[1/2,1)$ and increasing $\beta$ sharpens the row by increasing $x$. If $r_1<1/2$, the image is $(0,1/2]$ and sharpening decreases $x$. For $r_1=1/2$ every $\beta$ gives the same row. For a nonuniform reference and an attainable $0<x<1$ the inverse map is $\beta=\log(x/(1-x))/\log(r_1/(1-r_1))$. For the chain, every attainable median is optimal, and only those medians are optimal when one is attainable. If the median interval lies beyond the included endpoint $1/2$ on the other side, take $\beta=0$. If the only median is the excluded deterministic endpoint in the sharpening direction, the chain supremum is approached only as $\beta\to\infty$. For the tree, an attainable mean attains the unrestricted optimum. If the mean lies across the included endpoint $1/2$, then $\beta=0$ attains the restricted optimum by Lemma~\ref{lem:mm-monotone}. If the mean equals the excluded deterministic endpoint, let $s$ be the draft probability of the favored symbol. For $s^B>1-s$ its first $B$ pure prefixes outrank any word containing the other symbol, so a finite $\beta$ attains the unrestricted tree optimum. On a finite grid it suffices to compare the two grid values that bracket the mean for the tree, or the median set for the chain. Finite tree rankings can be constant on intervals of $x$, since only words of length at most $B$ can be kept and their order changes only where the affine costs cross.
\end{remark}

\paragraph{Two orders of the optimal sharpness.}
Take $r_1=4/5$ and let $U$ take the values $3/5$ and $9/10$. If $\Pr(U=9/10)=3/5$, the unique median is $9/10$ and the mean is $39/50=0.78$. The chain optimum $\log 9/\log 4$ then exceeds the mean-matched tree optimum $\log(39/11)/\log 4$. If $\Pr(U=9/10)=2/5$, the unique median is $3/5$ and the mean is $18/25=0.72$. The chain optimum $\log(3/2)/\log 4$ is then below the mean-matched tree optimum $\log(18/7)/\log 4$. Both comparisons hold for every $k$ and $B$ with this choice of tree optimizer. A plateau of optimal tree drafters can include the chain optimizer at some budgets. In the first example a direct computation over word classes shows that $x=0.9$ attains the tree optimum for $B\le6$ and for no $B$ from $7$ to $256$.

At $B=256$ both examples separate the chain optimizer from every tree optimizer. Write $1^j$ and $0^j$ for the two constant words of length $j$. At $x=0.60$ the tree includes $0^4$, since $0.4^4>0.6^8$ and there are only $254$ nonroot words of length at most seven. It excludes $1^{13}$, since all those $254$ words and the two words $1^8$ and $1^70$ strictly outrank it. At $m=0.72$, however, $0.72^{13}>0.28^4$, so the selected words fail to attain the sum of the $256$ largest target masses. Lemma~\ref{lem:mm-monotone} then excludes every $x\le0.60$ from the tree optimum in this example. At $x=0.90$ the tree includes $1^{15}$, since $0.9^{15}>0.1$. It excludes $0^2$, since the $253$ words with one zero and at most $21$ ones, together with at least four pure words of ones, all strictly outrank it. At $m=0.78$ one has $0.78^{15}<0.22^2$, so the selected words again fail the upper bound, and Lemma~\ref{lem:mm-monotone} excludes every $x\ge0.90$.

\paragraph{Relation to the rate and the converse.}
Appendix~\ref{app:tempering-distinct} identifies the single-token median and the cross-entropy mean with the same two distributions. Proposition~\ref{prop:binary-median-mean} extends the median to every sampled-chain length and the mean to every finite tree budget. Averaged over the row environment the target text is an independent Bernoulli sequence with parameter $m$, so the draft cross-entropy is $C(x)=-m\log x-(1-m)\log(1-x)$, minimized uniquely at $x=m$. The set of finite-tree maximizers can strictly contain that point. For fixed $0<x<1$ the draft has a uniform floor and the target-path cost obeys the law of large numbers of Theorem~\ref{thm:rate}. The fresh row types also match the setting of Theorem~\ref{thm:converse} when the average mismatch $\E|U-x|$ is positive. That theorem concerns many independent candidates, while the chain here uses a single candidate and ordinary tokenwise rejection sampling.

\paragraph{Scope.}
These are single-round objectives averaged over fresh environments. The two examples exhibit a mechanism that can produce either order of the optimal sharpness. Showing that Qwen3, Llama or Gemma follows this mechanism would require separate evidence about their context-dependent rows. In this model the cross-entropy optimum always attains the finite-tree maximum, so a real tree optimum strictly better than the cross-entropy optimum at a smaller $\beta$ needs an explanation beyond the model.

\subsection{Deployment under the stated cost model}
\label{app:deployment-proof}

With a serial drafting cost $0<\delta<1$ the best speedup of sampled lists tends to $1/\delta$ as $\gamma\to0$, so the cross-entropy matters most for cheap drafters such as EAGLE heads \citep{li2024eagle,li2025eagle3}.

\paragraph{The asymptotic part of Corollary~\ref{cor:deploy}.}
Write $a=1/\CT$ and $L=\log(1/\gamma)$. The assumption is
$A(B)=a\log B+o(\log B)$ on integer budgets tending to infinity.
Take $B_\gamma=\lfloor1/(\gamma L)\rfloor$. Then
$\gamma B_\gamma\to0$ and $\log B_\gamma=L-\log L+o(1)$, so
\[
\sup_B S_\gamma(B)\ge S_\gamma(B_\gamma)=aL(1+o(1)).
\]
For every $e>0$ there is a finite $M_e$ such that
$1+A(B)\le(a+e)\log B+M_e$ for all $B\ge1$.
When $B\le1/\gamma$ this envelope is at most $(a+e)L+M_e$.
When $x=\gamma B>1$, it gives
\[
S_\gamma(B)\le
\frac{(a+e)(L+\log x)+M_e}{1+x}
\le(a+e)L+M_e+(a+e).
\]
Thus the upper limit divided by $L$ is at most $a+e$.
Letting $e\downarrow0$ proves the speedup asymptotic.

For every fixed $b>0$, budgets with
$\log B\le(1-b)L$ have normalized speedup at most
$(a+e)(1-b)+o(1)$ and cannot maximize once $e$ is small enough.
Budgets with $\log B\ge(1+b)L$ have $x\ge e^{bL}$.
The preceding envelope tends uniformly to zero there, since
$(L+\log x)/(1+x)$ decreases for $x\ge e^{bL}$ once $L$ is large.
Every maximizing budget therefore satisfies
$\log B^*/L\to1$. This also gives $B^*\to\infty$.
Substitution into the already proved speedup limit yields
\[
\frac{S_\gamma(B^*)}{aL}
=\frac{1+o(1)}{1+\gamma B^*}\longrightarrow1,
\]
so $\gamma B^*\to0$ as well. No sharper equivalent for $B^*$ is
implied by the assumed $o(\log B)$ remainder.

\paragraph{Monotone optimal budgets.}
Now fix the entire feasible budget set, the gain curve $A(B)$ and
the non-node cost $c(B)=1+\delta D(B)>0$. For $B_2>B_1$,
\[
\frac{S_\gamma(B_2)}{S_\gamma(B_1)}
=\frac{1+A(B_2)}{1+A(B_1)}
 \frac{c(B_1)+\gamma B_1}{c(B_2)+\gamma B_2}.
\]
The derivative of the final fraction has the sign of
$B_1c(B_2)-B_2c(B_1)$, which is nonpositive under the stated
condition on $B/c(B)$. Each larger budget therefore has a
single-crossing comparison against each smaller budget.
To include ties, suppose a smaller cost parameter admits an optimal
$B_1$ and a larger cost parameter admits $B_2>B_1$. Optimality and
the monotone ratio force equality of the two speeds at both
parameters, so both budgets are optimal at both. This proves
monotonicity of both the smallest and largest maximizers whenever
they exist. The option $B=0$ has constant speed one and every
positive-budget speed decreases with $\gamma$, so it respects the
same ordering. This argument does not compare models or values of $\beta$
whose feasible sets or gain curves change with $\gamma$.

The bound $A(B)\le B$ holds when the budget charges all draft nodes
that can be accepted. Therefore $\gamma\ge1$ and $\delta\ge0$ imply
\[
S_\gamma(B)=\frac{1+A(B)}{1+\gamma B+\delta D(B)}\le1.
\]
This conclusion is about the specified work and cost units.

\paragraph{Exact certificate for the deployment crossing.}
For the two rational proposals of Proposition~\ref{prop:reversal},
let $A_A(B)$ and $A_B(B)$ be the complete priority-tree values.
Exact rational queue enumeration gives
$A_A(7)=313/200$ and $A_B(12)=2$.
At both endpoints of the interval
$J=[11/250,9/200]$, exact rational comparison over every integer
$1\le B\le4096$ gives the unique maximizers $7$ and $12$:
\begin{center}
$\begin{array}{ccccc}
\toprule
\gamma & B_A^*&S_A(B_A^*)&B_B^*&S_B(B_B^*)\\
\midrule
11/250&7&855/436&12&375/191\\
9/200&7&513/263&12&150/77\\
\bottomrule
\end{array}$
\end{center}
For any competing budget, comparing it with the specified maximizer
and clearing the positive denominators gives an affine inequality
in $\gamma$. Strict inequalities at both endpoints prove strict
inequalities throughout $J$. The arithmetic and enumeration are
implemented in \texttt{checks/deployment\_certificate.py}.
This is an exact rational certificate, not a floating-point search
over costs.

An analytic bound excludes every omitted budget. Both proposals have
$q_{\min}\ge1/100$ and $q_{\max}\le3/5$. From
Lemma~\ref{lem:frontier} and the exit-time bound,
\[
1+A_i(B)\le
\frac{\log(3+2B)+\log100}{\log(5/3)}
<2\{\log(3+2B)+5\}.
\]
For $\gamma\ge1/25$ this gives
\[
S_{i,\gamma}(B)<g(B):=
\frac{2\{\log(3+2B)+5\}}{1+B/25}.
\]
The derivative is negative for $B\ge4096$, since
$2(25+B)/(3+2B)<5<\log(3+2B)+5$.
Also $\log8195<10$, so
$g(4096)<750/4121<1$. Thus every $B>4096$ loses to the
autoregressive option throughout $J$.
The logarithm inequalities can be certified with rational Taylor
bounds. The series for $e$, bounded after its fourth term by a
geometric tail starting at $1/5!$, gives
\[
e\le\sum_{j=0}^4\frac1{j!}
+\frac{1/5!}{1-1/6}<\frac{261}{96}<\frac{25}{9},
\]
which implies $\log(5/3)>1/2$. The finite positive sums
$\sum_{j=0}^7 5^j/j!>100$ and
$\sum_{j=0}^{20}10^j/j!>8195$ imply $\log100<5$ and
$\log8195<10$.

We have therefore certified the full-budget envelopes on $J$:
\[
S_A^*(\gamma)=\frac{513/200}{1+7\gamma},\qquad
S_B^*(\gamma)=\frac3{1+12\gamma}.
\]
The difference $S_B^*(\gamma)-S_A^*(\gamma)$ has the sign of
$87-1956\gamma$. They cross at
\[
\gamma^*=\frac{29}{652},\qquad
S_A^*(\gamma^*)=S_B^*(\gamma^*)=\frac{489}{250}=1.956.
\]
The lower-cost side prefers $q_B$ and the higher-cost side prefers
$q_A$, with both speeds greater than one. The certificate proves a
unique crossing inside $J$. It makes no claim that this is the only
crossing over the whole positive cost axis.

\subsection{An exact target-anchor construction}
\label{app:anchor}

Fix a realized autoregressive target and a block length $d$. Write $P_d$ for its law on $\mathcal V^d$ and $R_d$ for a proposal law that is positive on the support of $P_d$. Draw $Z_0\sim P_d$ and $Z_1,\ldots,Z_K\sim R_d$ independently. With $W_j=P_d(Z_j)/R_d(Z_j)$, choose an index according to
\begin{equation}
 \Pr(J=j\mid Z_0,\ldots,Z_K)=\frac{W_j}{\sum_{i=0}^K W_i},\qquad 0\le j\le K.
 \label{eq:isir}
\end{equation}
Output the whole block $Z_J$. Count $d$ accepted draft tokens if $J\ge1$ and zero if $J=0$. This conservative count ignores accidental matches with the anchor. The kernel is the iterated sampling-importance-resampling kernel of \citet[Section 2]{andrieu2018uniform}. Its exact invariance is an existing sampling result. We include the calculation to specify the resource and output interfaces.

\paragraph{Exactness for every finite $K$.}
Put $N=K+1$ and use $R_d^{\otimes N}$ as a reference law for all coordinates. The density of the actual input law is $W_0$. For a bounded test function $f$, the output expectation is
\[
 \E_{R_d^{\otimes N}}\left[W_0\frac{\sum_{i=0}^{K}W_i f(Z_i)}{\sum_{i=0}^{K}W_i}\right].
\]
Define the integrand to be zero when the denominator is zero. Under the actual input law the anchor has positive weight almost surely. The weighted average is invariant under permutations of the coordinates. Exchangeability therefore permits replacing its multiplier $W_0$ by $N^{-1}\sum_iW_i$. The expectation becomes
\[
 \frac1N\E_{R_d^{\otimes N}}\sum_{i=0}^{K}W_i f(Z_i)=\E_{P_d}f.
\]
Thus the output block has law $P_d$ for every realized target, not merely after averaging its posterior.

\paragraph{A finite failure bound.}
The same symmetry gives
\[
 \Pr(J=0)=\frac1N\E_{R_d^{\otimes N}}\frac{\sum_iW_i^2}{\sum_iW_i}.
\]
For any $\lambda>0$, the terms with $W_i\le\lambda$ contribute at most $\lambda$ inside the expectation. Each remaining term satisfies $W_i^2/\sum_jW_j\le W_i$. Hence
\begin{equation}
 \Pr(J=0)\le
 P_d\left\{\log\frac{P_d(Y)}{R_d(Y)}>\log\lambda\right\}
 +\frac{\lambda}{K+1}.
 \label{app:anchor-failure}
\end{equation}
The expected accepted draft length is consequently at least $d$ times one minus this upper bound, clipped at zero. This does not assert that the finite-$K$ kernel is an optimal coupling.

\paragraph{The rate and its converse in the independent-row model.}
For the rate statement, let the target rows at all prefixes be independent with a common law $\Pi$. Let the proposal be a fixed full-support vector $r$, independent of the environment, and set
\[
 d_r=\E_{\bP\sim\Pi}\KL(\bP\|r)>0,\qquad
 C=-\sum_x m_x\log r_x,\qquad m=\E\bP.
\]
Then $d_r=C-\E H(\bP)$. Under the joint law of the environment and a target path, the increments of $\log(P_d(Y)/r^{\otimes d}(Y))$ are independent with mean $d_r$. They are integrable because the vocabulary is finite and $r$ has full support. For any fixed $\eta>0$, take
\[
 d=\left\lfloor\frac{\log B}{d_r+2\eta}\right\rfloor,
 \quad K=\left\lfloor\frac Bd\right\rfloor,
 \quad \lambda=\exp\{d(d_r+\eta)\}.
\]
The probability in \eqref{app:anchor-failure} tends to zero by the law of large numbers and $\lambda/(K+1)\to0$. Thus the lower limiting coefficient is at least $1/(d_r+2\eta)$. Letting $\eta$ decrease to zero gives $1/d_r$.

For completeness, the matching upper bound uses the candidate support and is independent of the verifier's computation. Suppose candidate path lengths $\ell_j$ are fixed before sampling, each path has marginal law $r^{\otimes\ell_j}$ independent of the target environment, and $\sum_j\ell_j\le B$. Paths need not be mutually independent for this bound. Let $M_t$ be the number with $\ell_j\ge t$. For each environment define
\[
 E_t=\left\{y:\log\frac{P_t(y)}{r^{\otimes t}(y)}\ge t(d_r-\eta)\right\}.
\]
If $X\ge t$, the output prefix must occur among the candidate prefixes. Target losslessness and a union bound imply
\[
 \Pr(X\ge t\mid\text{environment})\le P_t(E_t^c)+M_t r^{\otimes t}(E_t)
 \le P_t(E_t^c)+M_t e^{-t(d_r-\eta)}.
\]
The averaged first term is at most $e^{-c_\eta t}$ for some $c_\eta>0$. Indeed, for $0<s<1$ the negative exponential moment of one increment is
\[
 \E_{\bP}\sum_x \bP_x^{1-s}r_x^s<\infty,
\]
its derivative at zero is $-d_r$, and a Chernoff bound applies. Summing the tail after an integer $n$ and using $\sum_tM_t\le B$ gives
\begin{equation}
 \E X\le n+\frac{e^{-c_\eta(n+1)}}{1-e^{-c_\eta}}+B e^{-(d_r-\eta)(n+1)}.
 \label{app:fixed-proposal-converse}
\end{equation}
Take $n=\lceil\log B/(d_r-\eta)\rceil$ and then let $\eta$ decrease to zero. Together with the anchor construction this proves the coefficient $1/d_r$ for this resource class. If $d_r=0$, the target equals $r$ almost surely and a matching chain accepts $B$ tokens instead.

\paragraph{Why this is not a one-call speculative decoder.}
The anchor must be an exact, conditionally independent target block. It can require $d$ new serial target calls. Counting its $d$ nodes by replacing $Kd\le B$ with $(K+1)d\le B$ leaves the node coefficient unchanged, but does not remove those calls. The procedure must output the whole selected block, including the whole anchor on failure, and then continue from the original target conditional law. Emitting only the first anchor token and discarding its suffix after selection does not follow from the block-invariance proof. A previously observed path or an approximate sampler state is not an exact anchor without a separate conditional-law argument.

\subsection{Lookahead on draft rows can beat the cross-entropy rate}
\label{app:lookahead}

The token-by-token converse does not extend to verifiers that read ahead. Let the vocabulary have $V$ tokens and let the drafter be uniform at every prefix. At every prefix, independently, the target row is uniform on a subset of $s$ tokens drawn uniformly at random, with $1<s<V$. The posterior mean is uniform, so $C=\log V$ and $d_r=\log(V/s)$. Draw $K$ independent uniform paths of length $d$ and read the target rows on their prefixes, which a single pass over the draft tree provides. Call a path supported if each of its tokens lies in the support of the target row at its prefix. If some path is supported, output the first supported path and count its $d$ tokens as accepted. Otherwise sample one token from the root row and end the round.

Fix the environment. Every prefix has exactly $s$ supported children, so the target law of a length-$d$ block is uniform on the $s^d$ supported paths. A uniform draft path is supported with probability $(s/V)^d$, and conditional on being supported it is uniform on the same set. The first supported path among independent drafts therefore has the target block law, and the fallback token has the target's first-token law. The output is exact for every environment, and
\[
\E X\ge d\Big[1-\big(1-(s/V)^d\big)^K\Big].
\]
Take $d=\lfloor(1-\eta)\log B/\log(V/s)\rfloor$ and $K=\lfloor B/d\rfloor$ for a fixed $\eta>0$. Then $K(s/V)^d\to\infty$, so $\E X\ge(1-o(1))(1-\eta)\log B/d_r$. Together with \eqref{app:fixed-proposal-converse} this gives the coefficient $1/d_r=1/\log(V/s)$, which exceeds $1/C=1/\log V$. The construction uses no target anchor and no target call outside the draft tree. It relies on the special structure of this posterior, and the best rate of such lookahead for a general posterior is open.

\subsection{Layer-wise generation and the charged budget}
\label{app:layerwise}

Consider the following precise layer-wise procedure. At each depth expand the $k$ generated prefixes with largest $q$ probability, or all generated prefixes if fewer than $k$ are available. Expand every vocabulary child of each selected parent. Continue to depth $D$ and retain the $B$ largest-probability nodes from the entire generated pool. Use a fixed tie order compatible with the global $q$-priority tree. The final verification budget is $B$. The cost of generating the larger pool is separate.

Put $a=-\log(1-(V-1)\varepsilon)$ and $b=\log(1/\varepsilon)$. The conditions
\[
 k\ge B,\qquad
 D\ge\left\lceil\frac{\log(V+(V-1)B)+b}{a}\right\rceil
\]
ensure that the generated pool contains $\Tq$. To see this, every ancestor of a top-$B$ node is itself in the top $B$, because every edge probability is strictly below one. At any depth there are at most $B$ such nodes, so layer pruning cannot remove one before it is expanded. Induction over depth proves inclusion. Lemma~\ref{lem:frontier} bounds the depth of every required node by the stated $D$. The final selection therefore recovers $\Tq$ exactly. The generated pool can have order $VB D$ nodes, so equality of final verification budgets does not imply equality of construction cost.

There is a concrete loss when the width is too small. Take $p=q$ uniform on $V\ge2$ tokens. At depth $d$ the generated pool has
\[
 n_d=\min(V^d,Vk)
\]
nodes. All nodes at that depth have probability $V^{-d}$ and shallower nodes have higher priority. If $N_d$ nodes are retained, then
\[
 A_{\mathrm{layer}}(B)=\sum_d N_dV^{-d},\qquad
 0\le N_d\le\min(V^d,Vk),\qquad \sum_dN_d=B
\]
whenever the depth supplies at least $B$ nodes. The infinite-pool sum is bounded by
\[
 \sum_{d\ge1}\min(1,VkV^{-d})=\log_V k+O_V(1).
\]
It equals $j+1+1/(V-1)$ when $k=V^j$. Thus fixed width permits only bounded acceptance in this example. If $k=\lfloor B^\alpha\rfloor$ for $0<\alpha<1$, choose, for example,
\[
 D\ge\lceil\log_V(Vk)\rceil+\lceil B/(Vk)\rceil+2.
\]
This generates at least $B$ nodes. The final retained depth exceeds $\log_V k$ by a quantity tending to infinity since $B/k\to\infty$. The unretained geometric tail is then bounded, and
\[
 A_{\mathrm{layer}}(B)=\frac{\alpha\log B}{\log V}+O_V(1).
\]
The full priority tree instead has coefficient $1/\log V$. These statements are about the stated generation rule. They do not certify a particular EAGLE-2 implementation without a separate check of its expansion, depth, scoring, tie handling and cost rules.

\section{Constructions}
\label{app:examples}

\subsection{Identical target-path records and different tree values}
\label{app:path-records}

\begin{figure}[!htbp]
\centering
\includegraphics[width=0.72\textwidth]{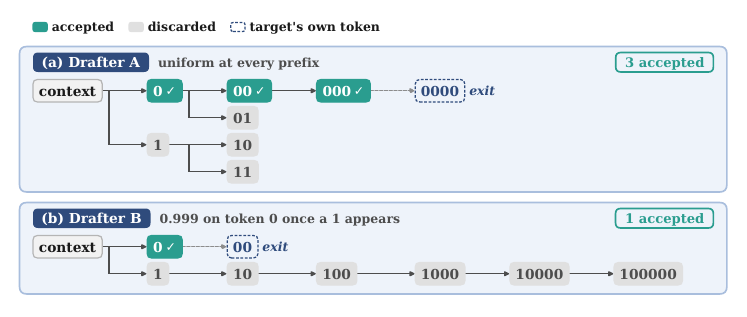}
\caption{\textbf{Records on the target's path do not determine the tree.} The vocabulary is $\{0,1\}$ and the target always emits $0$. Both drafters give probability $0.5$ to every token of the target's text $0,00,000,\dots$, so every record along it is the same. Each tree keeps the $B=7$ prefixes with the largest $q(h)$. (a) The uniform drafter $q_A$ keeps the target's text up to $000$ and accepts 3 tokens. (b) The drafter $q_B$ puts $0.999$ on token $0$ at every prefix that contains a $1$. The branch $1,10,100,\dots$ keeps $q(h)$ near $0.5$ and fills the budget, so $00$ with $q(h)=0.25$ stays outside and the tree accepts 1 token. At $B=256$ the counts are $8$ and $1$ (Proposition~\ref{prop:finite}(i)).}
\label{fig:path-records}
\end{figure}

We prove Proposition~\ref{prop:finite}(i) with vocabulary $\{0,1\}$, and Figure~\ref{fig:path-records} draws the construction at $B=7$. The target is $p(\cdot\mid h)=(1,0)$ at every prefix, so its only path is $000\cdots$. Drafter $q_A$ is uniform at every prefix. Drafter $q_B$ is uniform at $h=0^j$, including the root, and is $(999/1000,1/1000)$ at every prefix containing a $1$. Both drafters have the common global lower bound $1/1000$. Every full target row and draft row observed along a target path is identical in the two models. In particular, every draft cost on that path is $\log2$.

Resolve ties by generation order, expanding the child $0$ before the child $1$. Under $q_A$, the word $0^d$ is selected at position $2^d-1$. Therefore
\[
 A_A(B)=\lfloor\log_2(B+1)\rfloor.
\]
Under $q_B$, the first two selected nodes are $0$ and $1$. The off-path chain $1,10,100,\ldots$ has successive probabilities $\tfrac12(999/1000)^j$. Before any of the first $256$ selections, an unselected word on this chain has probability greater than $1/4$, because
\[
 (999/1000)^{254}\ge 1-254/1000=746/1000>1/2.
\]
The competing target word $00$ has probability $1/4$ and cannot be selected in the first $256$ nodes. Thus $A_B(B)=1$ for $2\le B\le256$. At $B=256$ the two values are $8$ and $1$. Any predictor based only on the target-path records has the same input law in these two models. The sum of its two expected absolute errors is at least $7$ by the triangle inequality. The example is a population nonidentifiability statement, not a claim about insufficient sample size. The target is a point mass. Corollary~\ref{cor:full-support-records} below gives a finite-sample counterpart for a target with full support.

The preceding argument is analytic and uses rational inequalities. The existing finite-tree certificate enumerates the same nodes with exact rational arithmetic. It checks the ordering implementation and does not supply an asymptotic argument.

\begin{corollary}[Finite target-path records under full support]
\label{cor:full-support-records}
There is an i.i.d.\ target with full support on three tokens and two
full-support drafters with the same target-path cross-entropy rate
$\log 3$ for which, at a budget of $256$ non-root nodes,
\[
 V_A:=\Adet(256;q_A)\ge 4,\qquad
 V_B:=\Adet(256;q_B)<1.0001
\]
under every ancestry-compatible priority tie rule.
Fix such a rule. In model $i\in\{A,B\}$, let $R_{i,n}$ contain the $n$
target tokens from the root and the full target and draft rows at the
root and every reached prefix through depth $n$ (including the terminal
row). Let $\widehat V=f(R_{i,n},U)$ be any real-valued measurable
predictor, with an optional independent random seed $U$. The same $f$
is used in both models, without the model label or off-path queries.
For every $n\ge1$,
\begin{equation}
 \max_{i\in\{A,B\}}\E_i\bigl|\widehat V-V_i\bigr|
 \ \ge\ \tfrac12(V_A-V_B)(1-10^{-4})^n .
 \label{eq:full-support-record-risk}
\end{equation}
The expectation is over the target path and the predictor's seed.
At $n=1000$ this lower bound exceeds $1.35720$ tokens for every tie
rule and $1.80955$ for generation order with children $0,1,2$.
\end{corollary}

\begin{proof}
Put $e=1/10000$, $s=9999/20000$, and $p=(s,s,e)$.
Let $q_A$ be uniform at every prefix. Let $q_B$ be uniform except
at prefixes $h$ with $|h|<256$ that contain a $2$, where its row is
$(999/1000,1/2000,1/2000)$. All rows have full support. Beyond the
first $256$ draws every path has draft cost $\log 3$ per token in
both models. The total deviation from $n\log 3$ is bounded uniformly
in $n$ and in the path, since only finitely many bounded costs can
differ. Thus the rate in \eqref{eq:ce} equals $\log 3$ on every path,
in particular almost surely.

By \eqref{eq:coverage}, each complete level contributes one.
The uniform tree first takes all $3+9+27+81=120$ prefixes through
depth four, then $136$ of the $243$ words at depth five. This proves
$V_A\ge4$. Generation order takes the lexicographically first $136$:
the $81$ starting with $0$, the $27$ starting with $10$, the $27$
starting with $11$, and $12000$. Hence its exact value is
\begin{align*}
 V_A&=4+s+2s^2+e s^4\\
    &=\frac{7999770004000599960001}{1600000000000000000000}
      \simeq 4.999856252500375 .
\end{align*}

For $q_B$, the three depth-one words have mass $1/3$. The $253$
words $20^j$, $1\le j\le253$, each have draft mass at least
\[
 \tfrac13(999/1000)^{253}
 \ge \tfrac13(1-253/1000)>1/9 .
\]
A word of depth at least two starting with $0$ or $1$ has mass at
most $1/9$. A word branching off the displayed chain before its last
node has mass at most $1/6000$. Descendants of its last node have
strictly smaller mass than that node, since all edge probabilities
are less than one. Thus exactly the three depth-one words and the
displayed chain are selected, for every tie rule. Their target masses
give the exact rational value
\begin{align*}
 V_B &=1+e\sum_{j=1}^{253}s^j
      =1+\frac{e s(1-s^{253})}{1-s}\\
     &\simeq 1.000099980002 < 1+e ,
\end{align*}
where the strict upper bound uses $s<1/2$.

Couple the two records by using the same target path and seed.
If the $n$ tokens contain no $2$, an event of probability $(1-e)^n$,
the two records and predictions coincide. On that event the sum of
the two absolute errors is at least $V_A-V_B$ by the triangle
inequality. Taking expectations and then half the sum proves
\eqref{eq:full-support-record-risk}. For $n=1000$, use
$(1-e)^{1000}\simeq0.904832894$, the exact $V_B$ above, and
either $V_A\ge4$ or its generation-order value.
\end{proof}

\paragraph{What a longer record can distinguish.}
With the terminal row observed, the coupled records coincide exactly
when no $2$ occurs in the first $\min(n,255)$ tokens. A first $2$
at depth at most $255$ reveals a nonuniform row under $q_B$, and a later
first $2$ cannot do so. For this known pair of models the exact
minimax absolute error is therefore
\[
 \inf_f\max_{i\in\{A,B\}}\E_i|\widehat V-V_i|
 =\tfrac12(V_A-V_B)(1-e)^{\min(n,255)} .
\]
Indeed, on a token string where a row distinguishes the models, return
the value of the identified model, and on a shared record return the
midpoint. This attains the lower bound under both models. For $m$
independent root paths of $n$ tokens each, the elementary lower bound
uses $(1-e)^{mn}$ and the exact two-model risk uses
$(1-e)^{m\min(n,255)}$ in place of the single-path factors.

\paragraph{What suffices.}
The records of Corollary~\ref{cor:full-support-records} lack one quantity, the threshold $\theta_B$ of Theorem~\ref{thm:fp}. It is the draft cost of the $B$th prefix that the drafter selects, so expanding the drafter alone determines it and no evaluation of the target is needed. In the two models of the corollary the thresholds at the root are $5\log 3\simeq5.49$ and $\log 3+253\log(1000/999)\simeq1.35$ nats. Given $\theta_B$, Theorem~\ref{thm:fp}(i) writes the accepted length as $\E T_{\ge}(\theta_B)-1+b_B$, where $T_{\ge}(\theta_B)$ is the first time the draft cost of the target's text reaches the threshold. Target text continued from a root therefore gives an unbiased sample of $T_{\ge}(\theta_B)-1$, and an average over roots estimates $\Adet(B;q)$ up to the boundary term $b_B$ without verifying a single tree node. The boundary term vanishes when the target almost surely visits no prefix of draft cost exactly $\theta_B$. Choosing among drafters at a budget $B$ thus needs target text and each drafter's own tree, while target-path records alone cannot decide it.

\subsection{The two-state persistence calculation}
\label{app:persistence-example}

For Proposition~\ref{prop:finite}(ii), let $\pi=(9/10,1/10)$ and
\[
 Q_a=(1-a)I+a\mathbf1\pi^\top,\qquad 0<a\le1.
\]
Draw the root state from $\pi$. At each prefix independently draw its child states from the row of $Q_a$ indexed by the parent state. The realized target row at state $s$ is the point mass on token $s$. Thus, after averaging the environment, the target output is the stationary Markov chain with initial law $\pi$ and transition $Q_a$. The drafter is the fixed vector $r=\pi$ and is not given the realized state tree. The one-node posterior row law is the same for every $a$.

The Markov ergodic theorem gives the common target-path cost rate
\[
 C=-\tfrac9{10}\log(9/10)-\tfrac1{10}\log(1/10)
   =0.3250829733914482\ldots,
 \qquad C^{-1}=3.0761377305228823\ldots.
\]
The $r$-priority tree is independent of $a$. Its exact mean coverage is
\begin{equation}
 A_a(B)=\sum_{x_{1:d}\in\mathcal T_B(r)}
   \pi_{x_1}\prod_{t=2}^d Q_a(x_{t-1},x_t).
 \label{app:persistence-coverage}
\end{equation}
Here the sum runs over all non-root nodes, not just leaves. To reproduce the finite value, initialize a priority queue with nodes $0$ and $1$ carrying proposal masses $r_i$ and target masses $\pi_i$. Pop the largest proposal mass, breaking ties by insertion order. Add its target mass to the total, then insert its children in token order $0,1$. A child $j$ of a node ending in $i$ receives proposal mass $r(h)r_j$ and target mass $P(h)Q_a(i,j)$. Stop after $B$ pops. All inputs and arithmetic are rational for $a=1$ and $a=1/10$.

At $B=64$, \eqref{app:persistence-coverage} gives
\[
 A_1(64)\approx10.780577350275376,
 \qquad A_{1/10}(64)\approx22.313997962683487.
\]
The finite sums are checked with exact rational arithmetic. The displayed logarithms and decimal conversions are floating-point evaluations, and no Monte Carlo estimate is used. Persistence changes these finite values while keeping the coefficient of the fixed $r$-priority tree unchanged. This statement does not keep the best value over all possible trees unchanged. In this example the averaged target entropy rate is $\sum_i\pi_i H(Q_a(i,\cdot))$, which does depend on $a$.

\subsection{Mixtures of response environments}
\label{app:response-mixtures}

The precise condition for Proposition~\ref{prop:finite}(iii) concerns the normalized acceptance, rather than the unnormalized expression $\log B/C(\omega)$. Let a response environment $\omega$ be drawn once and retained throughout the response. Suppose
\[
 \frac{A_\omega(B)}{\log B}\longrightarrow\frac1{C(\omega)}
 \quad\text{for almost every }\omega,
 \qquad 0<C(\omega)<\infty,
\]
and suppose the family $\{A_\omega(B)/\log B:B\ge2\}$ is uniformly integrable under the environment law. Vitali's convergence theorem then gives
\begin{equation}
 \frac{\E_\omega A_\omega(B)}{\log B}
 \longrightarrow \E_\omega\frac1{C(\omega)}.
 \label{app:mixture-limit}
\end{equation}
If $\E C(\omega)<\infty$, convexity of $x\mapsto1/x$ gives
\[
 \E[1/C(\omega)]\ge1/\E[C(\omega)].
\]
These are standard convergence and Jensen arguments. A convenient sufficient condition is an integrable $G$ with $A_\omega(B)\le G(\omega)\log B$ for all $B\ge2$. In the deterministic-tree case, a common vocabulary and a common positive proposal floor give such a bound directly from \eqref{eq:exit}. If the floor varies with $\omega$, the common bound is unavailable. Conditional first-order limits alone do not justify interchanging the environment expectation and $B\to\infty$. In particular, integrability of $1/C$ alone does not establish uniform integrability of the actual normalized acceptance.

\subsection{Consecutive rounds}
\label{app:consecutive}

Part (i) of Corollary~\ref{cor:consecutive} is an identity and needs no floor. Part (ii) follows from a bound that holds for every realized text.

\begin{lemma}[Rounds and draft cost]\label{lem:consecutive-bound}
In the setting of Corollary~\ref{cor:consecutive}, assume a vocabulary of size $V\ge2$ and the floor $q(x\mid h)\ge\varepsilon>0$ of Assumption~\ref{as:main}(i). Follow each response through the tree of every round and emit through its first token outside the tree, or stop at the end of the response. Set $t_B=\log(V+(V-1)B)$ and $b=\log(1/\varepsilon)$. For every realized set of texts with $t_B>b$,
\[
 \frac{S}{t_B+b}\ \le\ R_B\ \le\ \frac{S}{t_B-b}+M .
\]
The limit of Corollary~\ref{cor:consecutive}(ii) follows, and it holds in probability when the assumptions on the texts hold in probability.
\end{lemma}

\begin{proof}
In each round that emits its first token outside the tree, the emitted block is a frontier word of the tree grown at that round's start. By Lemma~\ref{lem:frontier} its conditional draft cost lies in $[t_B-b,t_B+b]$. A round cut inside the tree emits a prefix of a frontier word, so its cost is at most $t_B+b$, and there is at most one such round per response. The blocks partition each response and their conditional costs add up to $S$ by the chain rule. Thus $(R_B-M)(t_B-b)\le S\le R_B(t_B+b)$. The limit follows since $t_B/\log B\to1$ for fixed $V$.
\end{proof}

The weights with which responses are pooled depend on the quantity measured. Give the two environments of Proposition~\ref{lem:fp-mixture-ranking} equally many tokens in long responses, with the end condition above. At a root drawn equally from the two environments, $q_B$ has the larger mean coverage for all sufficiently large budgets. Over the complete texts $q_A$ has the larger limiting output per call after normalization by $\log B$, because its token-pooled cross-entropy is lower. The same pair of drafters, the same protocol and the same budget thus change winner with the quantity measured, for long texts of equal length and sufficiently large budgets.

\subsection{A stationary renewal counterexample for lists}
\label{app:renewal-counterexample}

Let independent cycles consist of one active location followed by $L$ quiet locations, with
\[
 \Pr(L\ge n)=n^{-\zeta},\qquad n\ge1,\qquad 1<\zeta<2.
\]
Then $\E L=\sum_{n\ge1}n^{-\zeta}<\infty$. Construct the stationary version by choosing the cycle containing the origin with probability proportional to its length and choosing the origin uniformly within that cycle. Cycle lengths include both $2$ and $3$, so the stationary renewal process is ergodic. Let all prefixes at the same depth share this time environment. At every location set $q=(1/2,1/2)$. Set $p=q$ at quiet locations and $p=(1,0)$ at active locations.

Every target path has total draft cost $S_n=n\log2$, so the cross-entropy rate exists with no fluctuation. The stationary mean total variation is $1/[2(1+\E L)]>0$. Nevertheless, the probability that the next $B$ locations are all quiet is
\[
 \frac{\E(L-B+1)_+}{1+\E L}
 =\frac{\sum_{n=B}^{\infty}n^{-\zeta}}{1+\sum_{n=1}^{\infty}n^{-\zeta}}.
\]
On this event a single candidate of length $B$ is accepted in full. Thus the admissible choice $K=1,D=B$ gives
\begin{equation}
 \Alist(B)\ge
 \frac{B\sum_{n=B}^{\infty}n^{-\zeta}}{1+\sum_{n=1}^{\infty}n^{-\zeta}}
 =\Omega(B^{2-\zeta}),
 \label{app:renewal-lower}
\end{equation}
which exceeds logarithmic growth. This identifies the missing expected-lifetime control rather than a failure of the path law of large numbers.

The same conclusion holds with strictly positive mismatch at every location. At the $j$th quiet location replace $p$ by
\[
 p_j=\left(\frac12+\frac1{8(j+1)^2},\frac12-\frac1{8(j+1)^2}\right).
\]
The conditional probability of accepting any consecutive quiet segment is at least
\[
 c_{\mathrm{surv}}=\prod_{j=1}^{\infty}\left(1-\frac1{8(j+1)^2}\right)>0.
\]
Positivity follows from summability of the subtracted terms. Multiplying \eqref{app:renewal-lower} by this constant preserves the lower bound. The marked renewal environment remains stationary and ergodic, the proposal floor remains $1/2$, and the target-path cost remains exactly $n\log2$. Condition \textup{(R)} fails in both versions.

\section{Full-scheme limits}
\label{app:limits}

\subsection{The information and query interfaces}
\label{app:limits-model}

This appendix compares three classes in a fixed posterior model. The comparison concerns accepted draft nodes in one round. It does not identify a number of target-model calls or a wall-clock speedup.

Fix the information available before drafting. Let $\Theta$ describe the unknown target probability system, and let $p_\Theta^{(d)}$ denote its distribution on words of length $d$. The drafter knows the law of $\Theta$ but not its realization. It draws a prefix-closed tree $\mathcal T$ independently of $\Theta$, with at most $B$ non-root nodes almost surely. Write $\mathcal T_d$ for its depth-$d$ nodes and $N_d=|\mathcal T_d|$. Thus $\sum_d N_d\le B$ on every realization.

In the unrestricted class, verification may use the full target system and arbitrary computation. Its output, together with a correct continuation, must have law $p_\Theta$ for each fixed environment, after averaging over tree and verification randomness. Denote that completed output by $Y$. The accepted count must satisfy
\begin{equation}
 \{X\ge d\}\subseteq\{Y_{1:d}\in\mathcal T_d\}.
 \label{app:honest-acceptance}
\end{equation}
This condition excludes counting unproposed tokens as accepted drafts. No conditional exactness given the realized random tree is imposed. A sequence-level coupling can require residual state for its correct continuation. It is therefore not automatically a standard round that can be restarted from only the emitted prefix.

This distinction is material. The fixed-tree ceiling of \citet[Theorem~1 and Appendix~A.1]{hu2026exit} assumes a target continuation that remains target-distributed after conditioning on the realized tree and its auxiliary control randomness. That interface gives the coverage ceiling in \eqref{eq:coverage}. Our unrestricted class only fixes the target marginal after averaging the tree randomness. It can couple the selected output with the random tree and is a larger class.

\subsection{Two information-spectrum bounds}
\label{app:information-spectrum}

Define the predictive word law and information density by
\begin{equation}
 Q_d(y)=\E_\Theta p_\Theta^{(d)}(y),\qquad
 Z_d=\log\frac{p_\Theta^{(d)}(Y_{1:d})}{Q_d(Y_{1:d})},
 \qquad Y\mid\Theta\sim p_\Theta.
 \label{app:information-density}
\end{equation}
Zero-probability words are omitted from these expressions. All probabilities involving $Z_d$ average both the environment and the target path. For dependent environments, $Q_d$ is the full predictive law. It need not be a product of one-step posterior means.

\begin{lemma}[Information-spectrum bounds]
\label{lem:app-information-spectrum}
Every scheme in the unrestricted class satisfies, for each real $a$,
\begin{equation}
 \Pr(X\ge d)\le \Pr(Z_d<a)+e^{-a}\E N_d.
 \label{app:spectrum-upper}
\end{equation}
Conversely, for integers $d\ge1$ and $M\ge1$ with $Md\le B$, there is an unrestricted lossless scheme satisfying, for every $a\ge0$,
\begin{equation}
 \E X\ge d\left[1-\Pr(Z_d>a)-\exp\{-M e^{-a}\}\right]_+.
 \label{app:spectrum-lower}
\end{equation}
\end{lemma}

\begin{proof}
For a fixed environment, let
\[
 A_\Theta=\{y:p_\Theta^{(d)}(y)\ge e^a Q_d(y)\}.
\]
If $X\ge d$, either $Y_{1:d}\notin A_\Theta$ or $\mathcal T_d$ intersects $A_\Theta$. For each fixed word with $Q_d(y)>0$, Markov's inequality gives
\[
 \Pr_\Theta(y\in A_\Theta)
 \le e^{-a}\E_\Theta\frac{p_\Theta^{(d)}(y)}{Q_d(y)}
 =e^{-a}.
\]
The tree is independent of the environment. Averaging the union bound over its depth-$d$ words proves \eqref{app:spectrum-upper}.

For the lower bound, draw $M$ independent words from $Q_d$ and use the union of their prefixes as the tree. Its size is at most $Md$. We use the finite random-set matching formula underlying multi-draft optimal transport \citep{sun2023spectr}. If a target law is $p$ and the candidates are independent with law $q$, the maximum matching probability is
\[
 \alpha^*(p,q,M)
 =1-\max_{A}\{p(A)-1+(1-q(A))^M\}.
\]
This is the finite coupling theorem, applied to the set of candidate values. Duplicates do not change the formula. It is an existing transport principle rather than a new contribution here.

Set $R=e^a$ and $\eta=p\{p(y)>Rq(y)\}$. For every set $A$, with $x=q(A)$,
\[
 p(A)\le\eta+\min(1,Rx),\qquad (1-x)^M\le e^{-Mx}.
\]
On $0\le x\le1/R$, the convex function $Rx-1+e^{-Mx}$ is bounded above by the larger of its endpoint values, namely $e^{-M/R}$. On $x\ge1/R$, the expression $\min(1,Rx)-1+e^{-Mx}$ is at most the same value. Consequently,
\[
 \alpha^*(p,q,M)\ge1-\eta-e^{-M/R}.
\]
Apply this to $p=p_\Theta^{(d)}$ and $q=Q_d$, using an optimal sequence coupling for each environment. On a matched word, accept all $d$ draft tokens. On the other event, claim no matched draft prefix and complete the output according to the remaining target law. The target marginal is exact for every environment. Averaging over environments proves \eqref{app:spectrum-lower}.
\end{proof}

The lower-bound construction can require the entire length-$d$ target distribution and a large transport plan. It is not a claim that one target pass on the sampled tree suffices. The upper bound remains valid if such extra queries or computation are prohibited.

\subsection{Independent posterior rows and the unrestricted limit}
\label{app:full-scheme-rate}

At every finite token prefix $h$, draw a row $\bP_h$ independently from a common posterior $\Pi$. These rows form the environment. Let
\begin{equation}
 m=\E_\Pi\bP,\qquad
 I=\E_\Pi\KL(\bP\|m)=H(m)-\E_\Pi H(\bP).
 \label{app:posterior-information}
\end{equation}
Assume $V\ge2$ and $m_i>0$ for every token. Individual target rows may have zero entries. Let $A_{\rm all}(B)$ be the largest Bayes expected accepted count over the unrestricted class above.

\begin{proposition}[Unrestricted posterior rate]
\label{app:all-rate}
If $I>0$, then
\[
 A_{\rm all}(B)=\frac{\log B}{I}+o(\log B).
\]
If $I=0$, then $A_{\rm all}(B)=B$.
\end{proposition}

\begin{proof}
Independence of the rows gives $Q_d=m^{\otimes d}$. Along a target path, every newly visited row is independent of all previously visited rows. Therefore
\[
 Z_d=\sum_{t=1}^d Z_t^{(1)},\qquad
 Z_t^{(1)}\overset{\rm iid}{\sim}\log\frac{\bP(Y)}{m(Y)},
 \quad Y\mid\bP\sim\bP,
\]
and $\E Z_t^{(1)}=I$. The moment-generating function is
\[
 M(s)=\E_\Pi\sum_i \bP_i^{1+s}m_i^{-s},\qquad s>-1.
\]
It is finite on a neighborhood of zero and differentiable there, with $M(0)=1$ and $M'(0)=I$. This follows from the finite alphabet, positive $m$, and the boundedness of $x^{1+s}|\log x|$ on $[0,1]$ for $s$ in a compact neighborhood of zero. Terms with $x=0$ are defined by continuity.

Fix $0<\delta<I$. Chernoff's inequality gives constants $c_+(\delta),c_-(\delta)>0$ such that
\[
 \Pr\{Z_d>d(I+\delta)\}\le e^{-dc_+(\delta)},\qquad
 \Pr\{Z_d<d(I-\delta)\}\le e^{-dc_-(\delta)}.
\]
For example, the two exponents can be any positive values obtained from
\[
 s(I+\delta)-\log M(s),\qquad
 -s(I-\delta)-\log M(-s),
\]
respectively, at sufficiently small $s>0$.

Take $d=\lfloor\log B/(I+2\delta)\rfloor$, $M=\lfloor B/d\rfloor$, and $a=d(I+\delta)$ in \eqref{app:spectrum-lower}. Both error terms tend to zero, since
\[
 \log M-a\ge \frac{\delta}{I+2\delta}\log B-O(\log\log B)\longrightarrow\infty.
\]
It follows that $\liminf A_{\rm all}(B)/\log B\ge1/(I+2\delta)$.

For the converse, sum \eqref{app:spectrum-upper} over depths greater than an integer $D$, with $a=d(I-\delta)$. The first $D$ tail probabilities are at most one. The node budget gives
\[
 \E X\le D+
 \frac{e^{-c_-(\delta)(D+1)}}{1-e^{-c_-(\delta)}}
 +B e^{-(I-\delta)(D+1)}.
\]
Set $D=\lceil\log B/(I-\delta)\rceil$. The last two terms are $O(1)$, uniformly over all allowed schemes. Hence $\limsup A_{\rm all}(B)/\log B\le1/(I-\delta)$. Letting $\delta$ decrease to zero proves the result.

If $I=0$, nonnegativity of KL implies $\bP=m$ almost surely. A length-$B$ chain drawn from $m$ can then be accepted in full. The node budget also gives $X\le B$, proving equality.
\end{proof}

\subsection{The deterministic benchmark}
\label{app:deterministic-benchmark}

In the same independent-row model, averaging a fixed tree's target coverage over the environment yields its coverage under the IID source $m$. The optimal deterministic tree is thus the $m$-priority tree. Its entropy rate is the classical Tunstall result \citep{tunstall1967}, applied to non-root node counting. This is a citation and direct corollary, not a new coding theorem. With
\[
 F_B=V+(V-1)B,\qquad m_{\min}=\min_i m_i,
\]
the corresponding finite bounds and first-order term are
\begin{equation}
 \frac{\log F_B+\log m_{\min}}{H(m)}-1
 \le A_{\rm det}^{\rm opt}(B)
 \le \frac{\log F_B}{H(m)}-1,
 \qquad
 A_{\rm det}^{\rm opt}(B)=\frac{\log B}{H(m)}+O(1).
 \label{app:tunstall-benchmark}
\end{equation}
The node-count conversion also follows directly from Lemma~\ref{lem:frontier} applied to the matched IID source, together with the exit-word entropy identity. For a fixed positive reference drafter $r$, its $r$-priority tree instead has denominator
\[
 C(m,r)=-\sum_i m_i\log r_i=H(m)+\KL(m\|r).
\]
The distinction is between an optimal deterministic tree given the posterior and a particular tree ordered by a possibly miscalibrated drafter.

\subsection{A precise local class and its rate}
\label{app:local-interface}

We now restrict the independent-row model to the following recursively generated local class. At each reached node, the current budget and draft-side state have been fixed before its target row is read. The state may depend on the token prefix, ancestor seeds, and remaining budget. It does not contain information about the unvisited target rows or descendant seeds. A new seed $U$, independent of the current row and all fresh descendant rows, chooses the children, their integer budgets, and a response function $g$. The response obeys
\[
 Y=g(\bP,U),\qquad Y\mid\bP\sim\bP
\]
at every possible pre-arrival state. All verifier randomness is included in $U$. The current output is accepted exactly when its token is among the proposed children. Otherwise it is a correction and the round ends. At the selected child the same interface is restarted with a fresh row and a fresh seed. Child budgets cannot be selected using descendant seeds. All these choices can be generated recursively before verification, so the proposed tree remains independent of the environment.

This class is more specific than all verifiers that read only the current target row. In particular, it does not include arbitrary correlated descendant seeds, selection based on future subtrees, or residual state that changes the fresh-row law. The interface is what permits the entropy argument below.

For a single valid representation, define
\[
 r_u(i)=\Pr_\Pi\{g(\bP,u)=i\},\qquad h(g,U)=H(Y\mid U)=\E H(r_U),
\]
and let
\begin{equation}
 \kappa_{\rm loc}
 =\inf_{U\perp\bP,\ Y=g(\bP,U),\ Y\mid\bP\sim\bP}H(Y\mid U)
 =I+\Psi(\bP\mathbin{\to}Y).
 \label{app:functional-cost}
\end{equation}
The excess functional information $\Psi$ and the representation identity are due to \citet[Section~VI]{li2018strong}. We use natural logarithms. In particular,
\[
 I\le\kappa_{\rm loc}\le H(m).
\]
These information quantities are existing definitions and identities. The result below concerns their operation under the stated tree interface.

\begin{proposition}[Local posterior rate]
\label{app:local-rate}
If $\kappa_{\rm loc}>0$, the optimal expected accepted count $A_{\rm loc}(B)$ in this local class satisfies
\begin{equation}
 A_{\rm loc}(B)=\frac{\log B}{\kappa_{\rm loc}}+o(\log B),\qquad
 A_{\rm loc}(B)\le\frac{\log F_B}{\kappa_{\rm loc}}-1.
 \label{app:local-rate-formula}
\end{equation}
\end{proposition}

\begin{proof}
Condition on all drafting seeds. The exit word $W$, including the correction token, belongs to the complete frontier code of the realized tree. The code has at most $F_B$ words, so
\[
 H(W\mid U_{\rm all})\le\log F_B.
\]
Given the seeds, the row-averaged transition probability at a visited node is $r_{U_t}(Y_t)$. Independent fresh target rows and the restriction on descendant seeds give the entropy chain rule
\[
 H(W\mid U_{\rm all})
 =\E\sum_{t=1}^{X+1}-\log r_{U_t}(Y_t).
\]
Before the new seed at a reached node is drawn, that state's response representation has conditional mean entropy at least $\kappa_{\rm loc}$. The event that this node is reached depends only on preceding rows and seeds. Taking expectations term by term therefore gives
\[
 H(W\mid U_{\rm all})\ge\kappa_{\rm loc}\E(X+1).
\]
This proves the upper bound. The sums are finite because $X\le B$.

For achievability, fix any representation with entropy $h=h(g,U)$ and an integer cutoff $B_0>V$. At a node with budget $b\ge B_0$, draw its seed and propose all $V$ children. Assign child $i$ the budget
\[
 b_i=\lfloor(b-V)r_U(i)\rfloor.
\]
The cost is $V+\sum_i b_i\le b$ on every realization. Output $g(\bP,U)$ and continue in that child's subtree. If $b<B_0$, draw the correct target token and stop without accepting another draft token.

Let $\tau$ be the number of accepted steps and let $b_t$ be the remaining budget along the chosen path. If a token has $r_U(i)=0$, it is selected with probability zero. On every other selected token,
\[
 \log(b+1)-\log(b_i+1)
 \le-\log r_U(i)+\eta_{B_0},\qquad
 \eta_{B_0}=\log\frac{B_0+1}{B_0-V}.
\]
The conditional expectation of the right side is $h+\eta_{B_0}$. Since $\tau\le B$ and the terminal budget satisfies $b_\tau+1\le B_0$, summing the conditional inequalities yields
\[
 A_{\rm loc}(B)\ge\E\tau
 \ge\frac{[\log(B+1)-\log B_0]_+}{h+\eta_{B_0}}.
\]
For a fixed representation, take $B_0=\lceil(\log B)^2\rceil$ for sufficiently large $B$. Then $\log B_0=o(\log B)$ and $\eta_{B_0}\to0$. Finally choose representations with $h$ arbitrarily close to $\kappa_{\rm loc}$. This proves the matching first-order term without requiring the infimum to be attained.
\end{proof}

The seed is shared between drafting and verification. It couples the proposed children to the later target response after averaging the unknown row. Exponential races provide a particular shared-randomness mechanism \citep[Section~3 and Algorithm~5]{kobus2025races}. That mechanism is not asserted to minimize \eqref{app:functional-cost}. The accepted-rank entropy optimized in that paper and the conditional entropy $H(Y\mid U)$ in this appendix are distinct objects. The exact local rate here relies on optimization over valid response representations and the stated budget construction.

\subsection{The inequality chain and its domain}
\label{app:denominator-chain}

For a fixed posterior with $m>0$, a fixed positive reference $r$, and $I>0$, the preceding results imply
\begin{equation}
 I\le I+\Psi\le H(m)\le C(m,r).
\label{eq:chain}
\end{equation}
The four denominators refer respectively to the unrestricted coupling class, the fresh-seed local class, the posterior-optimal deterministic tree, and the $r$-priority tree. They do not describe four implementations with the same oracle access or cost. In particular, the first optimum permits sequence-level target information, the second permits optimized shared randomness, and the last fixes the ordering rule to $r$.

The measured discrepancy of an actual drafter is
\[
 \E\KL(\bP\|r)=I+\KL(m\|r).
\]
It equals $I$ only when the drafter is calibrated to the posterior mean. When $I=0$, the unrestricted and local classes have value $B$, so their logarithmic formulas are replaced by this linear boundary case.

\subsection{Dependent environments and an information rate}
\label{app:dependent-information-rate}

Return to the arbitrary environment model of Appendix~\ref{app:limits-model}. Suppose there is a deterministic $I_{\rm rate}>0$ such that
\begin{equation}
 \frac{Z_d}{d}\longrightarrow I_{\rm rate}\quad\hbox{in probability},
 \label{app:density-rate}
\end{equation}
and, for each $0<\delta<I_{\rm rate}$,
\begin{equation}
 \sum_{d=1}^{\infty}\Pr\{Z_d<d(I_{\rm rate}-\delta)\}<\infty.
 \label{app:information-lower-tail}
\end{equation}
Stationarity is compatible with these assumptions but does not imply the lower-tail condition.

\begin{proposition}[Information-rate extension]
\label{app:information-rate-extension}
Under \eqref{app:density-rate} and \eqref{app:information-lower-tail},
\[
 A_{\rm all}(B)=\frac{\log B}{I_{\rm rate}}+o(\log B),\qquad
 I_{\rm rate}=\lim_{d\to\infty}\frac{I(\Theta\mathbin{;}Y_{1:d})}{d}.
\]
The same conclusion holds if the summability condition is replaced, for every such $\delta$, by
\[
 \sum_{d>\lceil\log B/(I_{\rm rate}-\delta)\rceil}^{B}
 \Pr\{Z_d<d(I_{\rm rate}-\delta)\}=o(\log B).
\]
\end{proposition}

\begin{proof}
Fix $0<\delta<I_{\rm rate}$. For the lower bound, take
\[
 d=\left\lfloor\frac{\log B-2\log\log B}{I_{\rm rate}+2\delta}\right\rfloor,
 \quad M=\lfloor B/d\rfloor,
 \quad a=d(I_{\rm rate}+\delta).
\]
The upper-tail error in \eqref{app:spectrum-lower} tends to zero by convergence in probability. Also $\log M-a\to\infty$. Therefore the lower limit of $A_{\rm all}(B)/\log B$ is at least $1/(I_{\rm rate}+2\delta)$.

For the upper bound, set $D=\lceil\log B/(I_{\rm rate}-\delta)\rceil$ and use \eqref{app:spectrum-upper} at $a=d(I_{\rm rate}-\delta)$. Summing and applying the hard node budget gives
\[
 \E X\le D+
 \sum_{d=D+1}^{B}\Pr\{Z_d<d(I_{\rm rate}-\delta)\}
 +B e^{-(D+1)(I_{\rm rate}-\delta)}.
\]
The probability sum tends to zero under summability, and it is $o(\log B)$ under the weaker condition. The last term is at most one. Let $B$ grow and then let $\delta$ decrease to zero.

It remains to identify the limit as a mutual-information rate. For a finite alphabet, $Z_d/d$ is uniformly integrable. Indeed, $Z_d\le-\log Q_d(Y_{1:d})$ and
\[
 \Pr\{-\log Q_d(Y_{1:d})>dt\}\le V^d e^{-dt}.
\]
For $t>\log V$, this is bounded by $e^{-(t-\log V)}$, uniformly in $d\ge1$. In the other direction, $\E e^{-Z_d}\le1$, so $\Pr(-Z_d>dt)\le e^{-dt}$. Integrating these exponential tail bounds proves uniform integrability of both positive and negative parts. Thus convergence in probability gives
\[
 \frac{\E Z_d}{d}\longrightarrow I_{\rm rate}.
\]
The identity $\E Z_d=I(\Theta\mathbin{;}Y_{1:d})$ proves the claimed interpretation.
\end{proof}

An explicit sufficient setting is a bounded additive information density driven by a finite irreducible aperiodic Markov chain,
\[
 Z_d=\sum_{t=1}^d g(W_{t-1},W_t)+O(1),
\]
with a uniformly bounded remainder. The tilted transition matrix $T_s(i,j)=T(i,j)e^{s g(i,j)}$ has a simple leading eigenvalue near $s=0$. Its logarithmic derivative at zero is the stationary mean of $g$. Taking a small negative tilt gives an exponential lower-tail bound and hence \eqref{app:information-lower-tail}. A general hidden-state filtering model need not have this finite additive representation. A mean information limit or an almost-sure density limit alone is insufficient to control the expected accepted length.

\section{First-passage formulas for draft-priority trees}
\label{app:fp-main}

A drafter that knows the target accepts about $\log B$ over the target's entropy \citep{pankratov2025speed}. This entropy limit is close to Tunstall coding \citep{tunstall1967}, and for matched sources Theorem~\ref{thm:fp} reduces to the renewal analysis of such parsing trees \citep{janson2012renewal,drmota2010tunstall}. Figure~\ref{fig:first-passage} shows the first passage in the example of Figure~\ref{fig:overview}. For the drafters of Proposition~\ref{prop:reversal} at $B=4096$ the expansion \eqref{eq:fpsecond} gives $6.96$ and $5.57$ accepted tokens for drafters B and A, exact enumeration gives $6.99$ and $5.51$, and $\log B/C$ gives $7.37$ and $5.70$. This appendix counts non-root draft nodes. The accepted length does not include
the extra target token produced when the target leaves the tree. All logarithms
are natural. The exact statements below concern a fixed root and a fixed
collection of draft rows. Random environments are conditioned on first and
averaged afterwards.
\subsection{Exact formulas, ties, and restricted support}
\label{app:fp-identity}

Let $q(\cdot\mid h)$ be a normalized distribution on a finite or countable
alphabet at each finite prefix $h$. Write
\[
 q(h)=\prod_{t=1}^{|h|}q(h_t\mid h_{<t}),\qquad s(h)=-\log q(h),
\]
with $s(h)=+\infty$ when $q(h)=0$. A draft-priority tree with budget $B\ge1$
contains $B$ positive-probability non-root prefixes of greatest draft
probability. Ties must be resolved in an ancestry-compatible order, so an
ancestor is selected before its descendant. Such a tree is denoted by
$\mathcal T_B$. This definition allows any choice among boundary prefixes
consistent with ancestry. Monotonicity of prefix probabilities alone does
not imply that an arbitrary prefix-closed tree is a priority tree.

\begin{lemma}[Existence on a countable alphabet]\label{lem:fp-existence}
For normalized draft rows with indefinite continuation, a draft-priority
tree exists at every finite budget. A uniform positive lower bound on token
probabilities is not needed. For a terminating tree, the same statement holds
up to its number of positive-probability prefixes.
\end{lemma}
\begin{proof}
Start with the root selected. The frontier consists of unselected children
of selected nodes. At every finite stage it is a countable prefix cut with
total draft probability one. Expanding a node replaces its mass by the sum
of its children's masses and preserves that total. Every positive summable
sequence attains its maximum. Indeed, if its supremum is $m>0$, only finitely
many entries can exceed $m/2$, and one of these attains the supremum. Select
a maximum frontier node and repeat. Every unselected descendant has
probability at most that of its frontier ancestor. The selected frontier
node therefore has greatest probability among all unselected prefixes.
This proves existence and ancestry compatibility by induction. For a
terminating tree the frontier has total mass at most one, and the same
argument applies while it is nonempty.
\end{proof}

Existence of the $B$th prefix does not imply that a finite cost sublevel set
is finite. For example, a deterministic draft has infinitely many prefixes
of cost zero. The result is an existence statement, not an algorithm for
finding the maximum of an arbitrary countable row.

Let $Y$ follow any target law $p$, with arbitrary dependence on its past.
Set $S_n=s(Y_{1:n})$ and
\[
 T_{\ge}(t)=\inf\{n\ge1:S_n\ge t\},\qquad
 T_{>}(t)=\inf\{n\ge1:S_n>t\}.
\]
An empty infimum is $+\infty$. Let $\tau_B$ be the first target prefix
outside $\mathcal T_B$. Prefix closure gives
$\Adet(B)=\E(\tau_B-1)=\sum_{h\in\mathcal T_B}p(h)\le B$.
Define the boundary cost and its included target occupation by
\[
 \theta_B=\max_{h\in\mathcal T_B}s(h),\qquad
 E_B=\{h\in\mathcal T_B:s(h)=\theta_B\},\qquad
 b_B=\sum_{h\in E_B}p(h).
\]

\begin{theorem}[Exact finite-budget first-passage formula]\label{lem:fp-exact}
For every target law and every draft-priority tree,
\begin{align}
 \Adet(B)
 &=\sum_{n\ge1}\Pr\{S_n<\theta_B\}+b_B
   =\E T_{\ge}(\theta_B)-1+b_B,\label{lem:fp-exact-eq}\\
 \E T_{\ge}(\theta_B)-1
 &\le \Adet(B)\le\E T_{>}(\theta_B)-1.\label{lem:fp-sandwich}
\end{align}
The upper bound is allowed to be infinite. If
$m_B=\sum_{n\ge1}\Pr\{S_n=\theta_B\}<\infty$, then
\begin{equation}
 \Adet(B)=\E T_{>}(\theta_B)-1-d_B,\qquad
 d_B=m_B-b_B\ge0.\label{lem:fp-deleted-boundary}
\end{equation}
The upper identity without a correction holds exactly when omitted boundary
prefixes have zero total target occupation. The two bounds in
\eqref{lem:fp-sandwich} coincide exactly when $m_B=0$.
No independence, rate limit, or uniform probability floor is assumed.
\end{theorem}
\begin{proof}
Every positive prefix with cost below $\theta_B$ is selected. No prefix with
cost above $\theta_B$ is selected. At the boundary precisely the prefixes in
$E_B$ are selected. Summing their target probabilities proves the first sum.
Since $S_n$ is nondecreasing, $\{T_{\ge}(t)>n\}=\{S_n<t\}$ and
$\{T_{>}(t)>n\}=\{S_n\le t\}$ for $n\ge1$. The tail-sum identity proves
the expectation formula and both inequalities. Subtracting the finite
boundary occupation proves \eqref{lem:fp-deleted-boundary}. All sums before
that subtraction have nonnegative terms, so Tonelli's theorem applies even
when an upper bound is infinite. Also
$T_{\ge}(\theta_B)\le\tau_B\le T_{>}(\theta_B)$ pathwise.
\end{proof}

If all finite target-path cost increments are strictly positive, a path
visits the boundary at most once and $0\le b_B\le m_B\le1$. Without this
condition $b_B$ is an occupation count, not a probability. For the
one-token model $p=q=1$, the tree is a chain of length $B$, $\theta_B=0$,
$T_{\ge}(0)=1$, $b_B=B$, and $T_{>}(0)=\infty$. This example rules out the
uncorrected strict first-passage identity under only parent-child
monotonicity. Even a uniform finite-alphabet draft requires a correction
when the budget stops partway through a depth level.

\begin{lemma}[The finite-tree cost identity]\label{lem:fp-predictable-cost}
Suppose $c(h)=\E_p[-\log q(Y_{|h|+1}\mid h)\mid h]$ is finite at
the root and every selected prefix. With $\tau_B$ denoting the first
exit from the selected tree,
\begin{align}
 \E S_{\tau_B}
 &=\sum_{h\in\{\varnothing\}\cup\mathcal T_B}p(h)c(h),\\
 \bar c_B
 &:=\frac{\sum_{h\in\{\varnothing\}\cup\mathcal T_B}p(h)c(h)}
          {1+\Adet(B)}.
\end{align}
If $\bar c_B>0$, then, with $O_B=S_{\tau_B}-\theta_B\ge0$,
\[
 1+\Adet(B)=\frac{\theta_B+\E O_B}{\bar c_B}.
\]
\end{lemma}
\begin{proof}
The exit time is at most $B+1$. At step $n$ the cost is incurred exactly
when the preceding prefix is the root or a selected node. Conditioning
on that prefix and summing gives the first identity. The corresponding
sum of visitation probabilities is $1+\Adet(B)$. Priority ordering
implies that every exit prefix has cost at least $\theta_B$, proving the
last assertion.
\end{proof}

The quantity $\bar c_B$ is a target-visitation-weighted mean of conditional
costs inside this finite tree. It is generally different from the root
cross-entropy and from an asymptotic target-path rate. Reporting it as
$\E S_{\tau_B}/(1+\Adet(B))$ is an exact accounting identity. It is not
an independent prediction of acceptance at an unseen budget.

\begin{corollary}[Top-$k$ support]\label{lem:fp-support}
Let $K(h)$ be an allowed child set at each prefix. Build an exact priority
tree with $B$ nodes inside this hereditary allowed subtree, using the
original unnormalized prefix probabilities $q(h)$. Assume that at least
$B$ positive allowed prefixes exist. Put
\[
 \sigma=\inf\{n\ge1:Y_n\notin K(Y_{<n})\}.
\]
For its boundary $\theta_B^K$ and included boundary mass $b_B^K$,
\begin{align}
 A_K(B)
 &=\E\min\{\sigma,T_{\ge}(\theta_B^K)\}-1+b_B^K,\\
 \E\min\{\sigma,T_{\ge}(\theta_B^K)\}-1
 &\le A_K(B)
 \le\E\min\{\sigma,T_{>}(\theta_B^K)\}-1.
\end{align}
If the selected tree includes all allowed boundary prefixes of positive
target mass, the upper expression is exact.
\end{corollary}
\begin{proof}
A prefix is allowed exactly when $n<\sigma$. Its strict interior inclusion
event is therefore $\{n<\sigma,S_n<\theta_B^K\}$. Sum these events and the
included boundary mass, then apply the same tail-sum identity.
\end{proof}

If scores use the draft after top-$k$ renormalization, the formulas instead
use its path costs. The support-exit variable remains necessary. If at
every allowed prefix the target assigns mass at least $\eta>0$ to omitted
tokens, then $\Pr(\sigma>n)\le(1-\eta)^n$ and
$A_K(B)\le(1-\eta)/\eta$ for all budgets. A full-support logarithmic rate
therefore does not follow for a fixed truncated support.

\subsection{What target-path records omit}
\label{app:fp-identifiability}

In Proposition~\ref{prop:finite}(i), take the stated tie rule that visits
the all-zero prefix first at each tied level. At budget $B=256$, the
uniform drafter $q_A$ has
\[
 \theta_{256}(q_A)=8\log2,\qquad \Adet(256,q_A)=8.
\]
For $q_B$, the first two prefixes are $0$ and $1$. Every subsequent
selection up to budget $256$ follows the nearly deterministic zero chain
below $1$. Thus
\[
 \theta_{256}(q_B)=\log2-254\log(999/1000),\qquad
 \Adet(256,q_B)=1.
\]
To verify the selection order, these chain masses are
$\tfrac12(999/1000)^j$ for $1\le j\le254$. They exceed $1/4$, since
$(999/1000)^{254}>1-254/1000>1/2$. Every competing continuation of the
target's first zero has mass at most $1/4$, and each off-chain child below
the first one has mass at most $1/2000$. Along the only target path both
drafts still have $S_n=n\log2$. Hence their distinct thresholds, which
depend on off-path draft rows, explain the distinct acceptance lengths.
In particular, the exact identity is not a formula for computing
$\theta_B$ from target-path observations alone.

\subsection{Counting prefixes under the draft law}
\label{app:fp-thresholds}

All counts in this subsection exclude the root and include only
positive-probability prefixes. For a fixed draft tree put
\[
 c(h)=-\log q(h),\qquad
 N(t)=\#\{h\ne\varnothing:c(h)\le t\},\qquad
 N(t-)=\#\{h\ne\varnothing:c(h)<t\}.
\]
Under the draft path law write $S_n^q=-\log q(X_{1:n})$ and
$U_q(t)=\sum_{n\ge1}\Pr_q(S_n^q\le t)$. These are draft-side
quantities. Neither $U_q$ nor the entropy below is measured on target
text.

\begin{lemma}[Change of measure for the prefix count]
\label{lem:fp-count}
For any normalized draft tree on a finite or countable alphabet,
\begin{equation}
 N(t)=\E_q\sum_{n\ge1}e^{S_n^q}{\bf1}\{S_n^q\le t\}.
 \label{app:fp-count-identity}
\end{equation}
The identity is valid in $[0,\infty]$. If $U_q(t)<\infty$, then
$N(t)<\infty$ and
\begin{equation}
 N(t)\le e^tU_q(t),\qquad
 U_q(t)=e^{-t}N(t)+\int_0^t e^{-s}N(s)\,ds.
 \label{app:fp-count-comparison}
\end{equation}
\end{lemma}

\begin{proof}
At depth $n$, a prefix $h$ is sampled with probability $q(h)$.
Its contribution after multiplication by $e^{c(h)}$ is one.
Sum over prefixes and then over depths by Tonelli's theorem.
The inequality follows from $e^{S_n^q}\le e^t$ on the event counted.
Conversely, $U_q(t)=\int_{[0,t]}e^{-s}\,dN(s)$.
Integration by parts gives the second identity, including any mass at
zero.
\end{proof}

\begin{theorem}[IID draft threshold]
\label{lem:fp-iid-threshold}
Let $q(x\mid h)=r_x$ for a fixed probability vector on a finite or
countable alphabet with at least two positive entries. Restrict the
alphabet to these entries. Assume
\[
 H_q=\sum_xr_x\log(1/r_x)<\infty.
\]
Let $L=-\log r_X$ for $X\sim r$, and let $\theta_B$ be the cost of
the $B$th prefix in any probability priority ordering. Then every
bounded cost interval contains finitely many prefixes, so $\theta_B$
exists for every positive integer $B$.

If there is no $d>0$ such that $L\in d\mathbb Z$ almost surely, then
\begin{equation}
 e^{-t}N(t)\longrightarrow H_q^{-1},\qquad
 \theta_B=\log B+\log H_q+o(1).
 \label{app:fp-iid-nonlattice}
\end{equation}
The threshold formula holds for any choice among tied prefixes.

Otherwise let $d>0$ be the largest span such that
$L\in d\mathbb Z$ almost surely, and set
\[
 a_q=\frac{d}{H_q(1-e^{-d})},\qquad
 r_d(t)=t-d\lfloor t/d\rfloor.
\]
Then
\begin{equation}
 e^{-t}N(t)=a_q e^{-r_d(t)}+o(1),\qquad
 \theta_B\in d\mathbb Z,
 \label{app:fp-iid-lattice}
\end{equation}
and
\begin{equation}
 -\log a_q+o(1)
 \le\theta_B-\log B
 \le d-\log a_q+o(1).
 \label{app:fp-iid-lattice-envelope}
\end{equation}
In particular $\theta_B/\log B\to1$ in both cases.
\end{theorem}

\begin{proof}
A nondegenerate discrete probability vector has
$r_{\max}=\sup_xr_x<1$, so $L\ge a=-\log r_{\max}>0$.
Consequently $U_q(t)\le\lfloor t/a\rfloor$, and
Lemma~\ref{lem:fp-count} gives local finiteness. There are infinitely
many positive prefixes and only finitely many below each cost bound,
which also gives existence of the priority ordering and
$\theta_B\to\infty$.

Let $\mathcal U=\sum_{n\ge0}\mathcal L(S_n^q)$ be the ordinary
renewal measure, including its atom at zero, and put
$g(v)=e^{-v}{\bf1}\{v\ge0\}$. Then
\begin{equation}
 e^{-t}\{N(t)+1\}=\int g(t-s)\,\mathcal U(ds).
 \label{app:fp-renewal-kernel}
\end{equation}
The function $g$ is directly Riemann integrable and has integral one.
The nonarithmetic key renewal theorem gives the first limit in
\eqref{app:fp-iid-nonlattice}. In the arithmetic case the same theorem
gives
\[
 \int g(t-s)\,\mathcal U(ds)
 =\frac{d}{H_q}\sum_{k\in\mathbb Z}g(t-kd)+o(1)
 =a_qe^{-r_d(t)}+o(1).
\]
We use the classical renewal theorem here, not a new counting
principle. The binary Khodak count is already stated by
\href{https://arxiv.org/pdf/0912.2174}{Janson (2012, Theorem~9.1)}, and its renewal formulation
is given there in Theorem~A.7. The same argument applies to the
finite-mean countable distribution used above.

For every tie rule,
\begin{equation}
 N(\theta_B-)<B\le N(\theta_B).
 \label{app:fp-threshold-sandwich}
\end{equation}
In the nonarithmetic case, for each fixed $\delta>0$,
$N(t-)$ lies between $N(t-\delta)$ and $N(t)$. Apply the count
limit and then let $\delta\downarrow0$ to get
$e^{-t}N(t-)\to H_q^{-1}$. Sandwiching $B$ proves the inverse
formula without excluding exact ties. In the arithmetic case,
$N(\theta_B-)=N(\theta_B-d)$. Substituting the two lattice count
asymptotics into \eqref{app:fp-threshold-sandwich} proves the stated
envelope.
\end{proof}

\begin{remark}[Lattice thresholds need not have a constant correction]
For the uniform binary draft,
$N(t)=2^{\lfloor t/\log2\rfloor+1}-2$ for $t\ge0$ and
\[
 \theta_B=\bigl(\lceil\log_2(B+2)\rceil-1\bigr)\log2.
\]
The lower and upper limits of $\theta_B-\log B$ are $-\log2$ and
zero. Thus both endpoints of
\eqref{app:fp-iid-lattice-envelope} can occur. A rounded logarithm
with an unspecified $o(1)$ inside the rounding operation is less
informative at budgets close to a whole tie block. The count sandwich
keeps these budgets explicit.
\end{remark}

\begin{lemma}[Bounds at every budget without a probability floor]
\label{lem:fp-all-budget-threshold}
For a fixed positive IID draft $r$ on exactly $V\ge2$ symbols, put
$r_{\max}=\max_xr_x$ and $a=-\log r_{\max}$. Then, for every $B\ge1$,
\begin{equation}
 \max\{a,\log[B(1-r_{\max})]\}
 \le\theta_B\le\log[(V-1)B+1].
 \label{app:fp-all-budget-threshold}
\end{equation}
The lower bound also applies to a countable IID alphabet.
More generally, both bounds hold for any full $V$-ary draft tree
with $q(x\mid h)\le r_{\max}<1$ at every prefix and token.
\end{lemma}

\begin{proof}
Along each draft path the costs increase by at least $a$. Hence
there is at most one $S_n^q$ in each half-open interval
$(t-(k+1)a,t-ka]$. Equation~\eqref{app:fp-count-identity} gives
\[
 N(t)\le\sum_{k\ge0}e^{t-ka}
 =\frac{e^t}{1-r_{\max}}.
\]
Use $B\le N(\theta_B)$ and the fact that every non-root cost is at
least $a$.

For the upper bound, take all prefixes with cost strictly below
$\theta_B$, together with the root, as internal nodes of a complete
$V$-ary tree. Its frontier has
$V+(V-1)N(\theta_B-)$ nodes. The frontier probabilities sum to one
because every draft path exits this finite tree. Every frontier
probability is at most $e^{-\theta_B}$. Therefore
\[
 e^{\theta_B}\le V+(V-1)N(\theta_B-)
 \le (V-1)B+1.
\]
No bound on the smallest coordinate of $r$ enters this proof.
\end{proof}

\paragraph{Exact finite computations.}
For a finite IID alphabet, the counting recurrence
\[
 N(t)=\sum_{x:-\log r_x\le t}
       \{1+N(t+\log r_x)\},\qquad N(t)=0\quad(t<0),
\]
and a probability priority queue both determine $\theta_B$ at a
finite budget. Comparisons of rational prefix probabilities can be
made exactly. Floating-point logarithms are not a certificate for
the relative order of tied or nearly tied prefixes.

\subsection{Finite-state draft sources}
\label{app:fp-markov-draft}

We first specify a deterministic source. The state $J_n$ is a known
function of the initial state and the emitted prefix. At state $i$,
the draft emits $x$ with probability $q_i(x)>0$ on its allowed
alphabet, then moves to $f(i,x)$. There are finitely many states.
Each row has at least two allowed tokens, and the alphabet may be
finite or countable. The draft transition matrix is
\[
 M^q_{ij}=\sum_{x:f(i,x)=j}q_i(x).
\]
Assume $M^q$ is irreducible, write $\pi^q$ for its stationary law,
and suppose
\begin{equation}
 H_q=\sum_i\pi_i^q\sum_xq_i(x)(-\log q_i(x))<\infty.
 \label{app:fp-markov-entropy}
\end{equation}
This is the entropy rate under the draft's own path law. The
corresponding target transition matrix and target cross-entropy
generally have different stationary weights.

\begin{theorem}[Finite-state draft count and its phases]
\label{lem:fp-markov-threshold}
Let $N_i(t)$ and $\theta_{B,i}$ start the preceding source in state
$i$. Call the cost kernel arithmetic if there are $d>0$ and real
numbers $\beta_i$ such that every allowed edge satisfies
\begin{equation}
 -\log q_i(x)\in \beta_{f(i,x)}-\beta_i+d\mathbb Z.
 \label{app:fp-markov-arithmetic}
\end{equation}
In the arithmetic case take the largest possible $d$ and choose
representatives of the $\beta_i$ modulo $d$.

If the kernel is nonarithmetic, then for every initial state
\begin{equation}
 e^{-t}N_i(t)\longrightarrow H_q^{-1},\qquad
 \theta_{B,i}=\log B+\log H_q+o(1).
 \label{app:fp-markov-nonlattice}
\end{equation}
No aperiodicity assumption on $M^q$ is needed.

In the arithmetic case let $r_{ij}(t)$ be the representative of
$t-\beta_j+\beta_i$ in $[0,d)$, and let $r^-_{ij}(t)$ be its
representative in $(0,d]$. Define
\begin{align}
 c_i(t)&=\frac{d}{H_q(1-e^{-d})}
          \sum_j\pi_j^q e^{-r_{ij}(t)},\notag\\
 c_i^-(t)&=\frac{d}{H_q(1-e^{-d})}
          \sum_j\pi_j^q e^{-r^-_{ij}(t)}.
 \label{app:fp-markov-phases}
\end{align}
Then
\begin{equation}
 e^{-t}N_i(t)=c_i(t)+o(1),\qquad
 e^{-t}N_i(t-)=c_i^-(t)+o(1).
 \label{app:fp-markov-lattice-count}
\end{equation}
In particular the threshold obeys the explicit phase bounds
\begin{equation}
 -\log c_i(\theta_{B,i})+o(1)
 \le\theta_{B,i}-\log B
 \le-\log c_i^-(\theta_{B,i})+o(1).
 \label{app:fp-markov-lattice-threshold}
\end{equation}
A phase-free envelope is
\[
 \log\frac{H_q(1-e^{-d})}{d}+o(1)
 \le\theta_{B,i}-\log B
 \le\log\frac{H_q(1-e^{-d})}{d}+d+o(1).
\]
\end{theorem}

\begin{proof}
Since there are finitely many nondegenerate rows,
$a=\min_i[-\log\max_xq_i(x)]>0$. Thus the counting measures are
locally finite. Under the draft law $(J_n,S_n^q)$ is a Markov
additive process with mean cost $H_q$ per step. Define
\[
 \mathcal U_{ij}(A)
 =\sum_{n\ge0}\Pr_i(J_n=j,S_n^q\in A).
\]
The change of measure gives
\[
 e^{-t}\{N_i(t)+1\}
 =\sum_j\int g(t-s)\,\mathcal U_{ij}(ds),\qquad
 g(v)=e^{-v}{\bf1}\{v\ge0\}.
\]
The Markov renewal theorem applies to this directly Riemann
integrable kernel. Its nonarithmetic limit is
$H_q^{-1}\sum_j\pi_j^q\int g=H_q^{-1}$. One source is
\href{https://www.uni-muenster.de/Stochastik/alsmeyer/Publikationen/MRTheorem1.pdf}{Alsmeyer (1994, corrected 1998, Theorem~2.1 and the periodic-chain
remark following Corollary~2.2)}. The finite-state stationary
measure is a probability distribution and every initial state has
positive stationary mass, so the theorem applies to each state.
The same left-limit argument as in
Theorem~\ref{lem:fp-iid-threshold} proves the inverse assertion.

For the arithmetic case, the renewal mass into state $j$ is supported
on $\beta_j-\beta_i+d\mathbb Z$. The arithmetic Markov renewal
theorem gives limiting mass $d\pi_j^q/H_q$ at each successive point
of that grid. Convolving with $g$ gives
\[
 \frac{d\pi_j^q}{H_q}
 \sum_{k\ge0}e^{-r_{ij}(t)-kd}
 =\frac{d\pi_j^q e^{-r_{ij}(t)}}{H_q(1-e^{-d})}.
\]
For the strict count replace a zero residue by $d$. This proves the
two displayed count formulas. To see that they hold as $t$ varies,
observe that the union of the state grids has finitely many phases
per period. At each phase the arithmetic renewal limit applies.
Between successive phases the count is constant and its scaled
version changes by the factor $e^{-t}$, exactly as the proposed
formula does. The remainder is therefore uniform over a period.
Use $N_i(\theta_{B,i}-)<B\le N_i(\theta_{B,i})$ for the threshold
bounds. Finally $e^{-d}\le e^{-r^-_{ij}(t)}\le1$ and
$e^{-d}\le e^{-r_{ij}(t)}\le1$ imply the phase-free envelope.
\end{proof}

\begin{remark}[Why ordinary one-step nonlatticeness is insufficient]
Let states $A$ and $B$ alternate deterministically. State $A$ has two
equiprobable symbols and state $B$ has three. The one-step costs are
$\log2$ and $\log3$, whose ratio is irrational. Nevertheless the
Markov cost is arithmetic with $d=\log6$, $\beta_A=0$ and
$\beta_B=\log2$, and $H_q=\tfrac12\log6$. At $t=n\log6$ the
exact non-root counts are
\[
 N_A(t)=\frac85(6^n-1),\qquad
 N_B(t)=\frac95(6^n-1).
\]
Thus even the scaled count at the same phase depends on the initial
state. The coboundary condition
\eqref{app:fp-markov-arithmetic}, rather than the marginal increment
distribution, is the relevant lattice test.
\end{remark}

\paragraph{Relation to the stochastic state model.}
The model in Appendix~\ref{app:markov-tail} draws a next state from
$Q(j\mid i,x)$ after a token decision. It specifies a law along a
sampled path. By itself it does not specify the joint states at all
off-path prefixes of one fixed draft tree. Theorem
\ref{lem:fp-markov-threshold} applies directly when that state is a
deterministic function of the token prefix. Treating $(x,j)$ as a
larger emitted symbol gives a different source with edge probability
$q_i(x)Q(j\mid i,x)$ and adds the transition surprise to the cost.
That is not the token tree in the question.

There is a useful random-tree extension if the off-path construction
is specified. It gives convergence in probability. A target-side
argument is still required to pass from this threshold limit to an
expected acceptance expansion.

\begin{proposition}[Independent subtree construction]
\label{lem:fp-random-markov-count}
Let the state space and token alphabet be finite, and let every
$q_i(x)$ be positive with at least two tokens. Independently at each
node of state $i$, draw the state of its $x$th child with law
$Q(\cdot\mid i,x)$. Child states at one node may be dependent, but
the descendant trees are conditionally independent given these
states. Assume the draft transition matrix
$M^q_{ij}=\sum_xq_i(x)Q(j\mid i,x)$ is irreducible. Suppose its
Markov cost kernel is nonarithmetic, using
\eqref{app:fp-markov-arithmetic} on every edge with positive
$q_i(x)Q(j\mid i,x)$. Define $H_q$ by
\eqref{app:fp-markov-entropy}. For the random realized prefix count,
\[
 e^{-t}N_i(t)\longrightarrow H_q^{-1}\quad\hbox{in }L^2,
 \qquad
 \theta_{B,i}-\log B\longrightarrow\log H_q
 \quad\hbox{in probability}.
\]
\end{proposition}

\begin{proof}
Put $Z_i(t)=e^{-t}N_i(t)$ for $t\ge0$, and set it to zero for
$t<0$. The mean count has the same change-of-measure representation
as above, now averaged over the environment, with transition kernel
$q_i(x)Q(j\mid i,x)$. Hence $m_i(t)=\E Z_i(t)\to H_q^{-1}$.
There is a uniform $a=\min_{i,x}[-\log q_i(x)]>0$.
The interval argument in Lemma~\ref{lem:fp-all-budget-threshold}
gives $0\le Z_i(t)\le(1-e^{-a})^{-1}$ for every realization.

For $t$ greater than the largest one-step cost, write
$\ell_i(x)=-\log q_i(x)$ and let $J_x$ be the child state. The tree
recursion is
\[
 Z_i(t)=V e^{-t}+
       \sum_xq_i(x)Z_{J_x}^{(x)}(t-\ell_i(x)).
\]
Conditional on the child states the summands have independent
descendant randomness. Consequently, with $v_i(t)=\operatorname{Var}Z_i(t)$,
\[
 v_i(t)=\sum_xq_i(x)^2\E v_{J_x}(t-\ell_i(x))
 +\operatorname{Var}\!\left(
       \sum_xq_i(x)m_{J_x}(t-\ell_i(x))\right).
\]
The last term tends to zero because all the finitely many means
converge to the same number and $\sum_xq_i(x)=1$. Let
$v=\max_i\limsup_{t\to\infty}v_i(t)$, which is finite by the uniform
bound, and $\kappa=\max_i\sum_xq_i(x)^2<1$.
Taking upper limits yields $v\le\kappa v$, so $v=0$.

For any fixed $\delta>0$, evaluate the count at
$t_\pm=\log(BH_q)\pm\delta$. The normalized counts satisfy
$N_i(t_\pm)/B\to e^{\pm\delta}$ in probability.
With probability tending to one the $B$th cost lies between these
two values. This proves the inverse assertion and handles ties
without identifying the selected subset of a boundary level.
\end{proof}

\subsection{Removing a global probability floor from the threshold rate}
\label{app:fp-general-threshold}

\begin{theorem}[An occupation condition equivalent to the count rate]
\label{lem:fp-occupation-condition}
For a fixed normalized draft tree suppose
\begin{equation}
 S_n^q/n\longrightarrow H\in(0,\infty)
 \quad\hbox{in probability under }q,
 \qquad U_q(t)<\infty\quad(t<\infty).
 \label{app:fp-draft-lln}
\end{equation}
Then the following two conditions are equivalent:
\begin{align}
 &\log(1+U_q(t))=o(t),\label{app:fp-subexp-occupation}\\
 &\log N(t)=t+o(t).\label{app:fp-exponential-count}
\end{align}
Either condition implies
\begin{equation}
 \theta_B/\log B\longrightarrow1.
 \label{app:fp-general-threshold-rate}
\end{equation}
A sufficient moment condition is
$\E_q T_q(t)^r\le K(1+t)^m$ for some fixed $r\ge1$, $m<\infty$
and all $t\ge0$, where
$T_q(t)=\inf\{n\ge1:S_n^q>t\}$.
In particular a uniform $(1+\delta)$ moment bound on
$T_q(t)/(1+t)$ suffices.
\end{theorem}

\begin{proof}
Fix $0<\delta<H$ and let $n=\lfloor t/(H+\delta)\rfloor$.
By \eqref{app:fp-draft-lln}, the probability that
$(H-\delta)n\le S_n^q\le(H+\delta)n$ tends to one.
Equation~\eqref{app:fp-count-identity} restricted to this depth gives
\[
 N(t)\ge e^{(H-\delta)n}
       \Pr_q((H-\delta)n\le S_n^q\le(H+\delta)n).
\]
Thus $\liminf_{t\to\infty}\log N(t)/t\ge(H-\delta)/(H+\delta)$.
Letting $\delta\downarrow0$ gives the lower bound one.
The upper bound follows from $N(t)\le e^tU_q(t)$ and
\eqref{app:fp-subexp-occupation}.

Conversely suppose \eqref{app:fp-exponential-count} holds. For each
$\eta>0$ there is a finite constant $K_\eta$ such that
$N(s)\le K_\eta e^{(1+\eta)s}$ for all $s\ge0$.
Equation~\eqref{app:fp-count-comparison} then bounds $U_q(t)$ by
$K_\eta e^{\eta t}+K_\eta(e^{\eta t}-1)/\eta$.
Take logarithms, divide by $t$ and let $\eta\downarrow0$.

Local finiteness and the LLN give $\theta_B\to\infty$.
For any fixed $u>0$,
$N(\theta_B-u)<B\le N(\theta_B)$.
Using \eqref{app:fp-exponential-count} on both sides gives
\eqref{app:fp-general-threshold-rate}. Finally the nonnegative
costs imply $T_q(t)-1=\sum_{n\ge1}{\bf1}\{S_n^q\le t\}$
pathwise. For $r\ge1$, the stated moment bound and Lyapunov's
inequality give a polynomial bound on $U_q(t)$, which implies
\eqref{app:fp-subexp-occupation}.
\end{proof}

\begin{corollary}[Finite alphabets do not need a draft LLN]
\label{lem:fp-finite-alphabet-occupation}
For a full finite alphabet of size $V\ge2$, assume only that
$U_q(t)<\infty$ for every finite $t$. Then the following are
equivalent:
\[
 \log(1+U_q(t))=o(t),\qquad
 \log N(t)=t+o(t),\qquad
 \theta_B/\log B\longrightarrow1.
\]
The polynomial occupation moment condition in
Theorem~\ref{lem:fp-occupation-condition} is therefore sufficient
without any draft-side LLN. Alternatively, the single deterministic
condition $\sup_{h,x}q(x\mid h)<1$ implies the threshold rate by
Lemma~\ref{lem:fp-all-budget-threshold}, with no lower bound on
the smallest token probability.
\end{corollary}

\begin{proof}
Take all prefixes of cost at most $t$, together with the root, as
the internal nodes of a complete $V$-ary tree. Local finiteness
follows from Lemma~\ref{lem:fp-count}. Its frontier has
$V+(V-1)N(t)$ nodes with total probability one, and every frontier
probability is at most $e^{-t}$. Thus
\[
 N(t)\ge\frac{e^t-V}{V-1}.
\]
This supplies the lower exponential count bound without a draft
LLN. The rest of the equivalence between the first two conditions
and their implication for the threshold follows from the preceding
proof. For the remaining converse, let $m=N(t)$.
Then $\theta_m\le t<\theta_{m+1}$ and $m\to\infty$ as
$t\to\infty$. If $\theta_B/\log B\to1$, these inequalities imply
$\log m/t\to1$, including thresholds that meet a whole block of
ties.
\end{proof}

\begin{remark}[Scope of the weakening]
The occupation condition is necessary and sufficient for the
exponential count rate within the class
\eqref{app:fp-draft-lln}. This is not a claim that the draft LLN is
necessary for every conceivable tree. A uniform lower bound on all
token probabilities is one convenient way to bound the occupation
time. It is not needed by the change of measure or by the threshold
rate under the replacement conditions. To obtain a target-side
expected acceptance rate from a pathwise first-passage limit, one
must separately justify uniform integrability under the target law.
The draft occupation assumption alone does not supply that step.
\end{remark}

\begin{proposition}[A positive binary draft LLN does not suffice]
\label{lem:fp-lln-counterexample}
There is a fixed binary draft with both token probabilities strictly
positive at every prefix such that
$S_n^q/n\to\log2$ almost surely, every bounded cost interval has
finitely many prefixes, and nevertheless
\[
 \liminf_{B\to\infty}\frac{\theta_B}{\log B}=0.
\]
\end{proposition}

\begin{proof}
First toss fair binary tokens until the first zero. If it occurs at
position $j$, the prefix $1^{j-1}0$ has probability $2^{-j}$.
Set $L_j=2^{j^2}$. After that prefix create a corridor of $L_j$
steps. At a corridor node, continuation along token one has
probability $1-1/L_j$ and token zero has probability $1/L_j$.
Leaving the corridor, either by a zero or by completing its $L_j$
steps, leads to an ordinary fair binary subtree forever. This rule
specifies every prefix and makes every row strictly positive.

The first zero has finite index almost surely. Every realized
corridor has finite length. After a finite random time all subsequent
cost increments equal $\log2$, proving the asserted almost sure
LLN. For a fixed cost bound, only finitely many corridors can be
entered because the entrance cost is $j\log2$. Each has finite
length, and every fair subtree has only finitely many nodes under
the remaining cost budget. The all-one entrance path also has only
finitely many nodes below that budget. Thus the count is locally
finite.

The $L_j$ corridor prefixes have costs at most
\[
 j\log2-L_j\log(1-1/L_j)\le j\log2+2,
\]
using $L_j\ge2$. At $B_j=L_j$ it follows that
\[
 0\le\frac{\theta_{B_j}}{\log B_j}
 \le\frac{j\log2+2}{j^2\log2}\longrightarrow0.
\]
The failure is visible in the occupation condition. Each of these
corridor prefixes has probability at least
$2^{-j}(1-1/L_j)^{L_j}\ge2^{-j}/4$, so
\[
 U_q(j\log2+2)\ge 2^{j^2-j}/4.
\]
Its growth is not subexponential in the cost threshold.
\end{proof}

\subsection{Finite-budget bounds and the target renewal constant}
\label{app:fp-target-renewal}

Except in the random-tree extension stated below, this section uses a
deterministic complete draft tree and a fixed prefix-compatible rule for
ties. Its root is not charged to the budget.
Write $\tau_B=\min\{n\ge1:Y_{1:n}\notin\mathcal T_B(q)\}$, so that
$\Adet(B)+1=\E\tau_B$. All draft costs in this section are strictly
positive. Thus a target path can meet a specified cost level at most
once. In the notation of Lemma~\ref{lem:fp-exact}, the excluded boundary
mass satisfies
\[
 d_B=\sum_{n\ge1}\Pr(S_n=\theta_B,\ Y_{1:n}\notin\mathcal T_B(q)),
 \qquad 0\le d_B\le\sum_{n\ge1}\Pr(S_n=\theta_B)\le1.
\]
In particular,
\begin{equation}
 \Adet(B)+1=\E T_>(\theta_B)-d_B,
 \qquad
 T_\ge(t)\le\tau_B\le T_>(t)\quad(t=\theta_B),
 \label{app:fp-positive-ties}
\end{equation}
with $T_\ge(t)=\min\{n\ge1:S_n\ge t\}$ and
$T_>(t)=\min\{n\ge1:S_n>t\}$.

\begin{theorem}[IID bounds for every budget]
\label{lem:fp-iid-finite}
Suppose $Y_1,Y_2,\ldots$ are independent with common law $p$, the
reference draft is the fixed distribution $r$, and
$\ell=-\log r(Y_1)>0$ almost surely. Assume
$C=\E\ell\in(0,\infty)$ and $m_2=\E\ell^2<\infty$.
For every finite priority tree that exists,
\begin{equation}
 \frac{\theta_B}{C}
 \le \Adet(B)+1
 \le \frac{\theta_B}{C}+\frac{m_2}{C^2}.
 \label{app:fp-lorden-bound}
\end{equation}
No common positive lower bound on the probabilities $r_i$ is assumed.
For a finite alphabet of size $V$, put $r_* =\max_i r_i<1$ and
$a=-\log r_*$. The threshold bounds from the preceding section give
the fully explicit bounds
\begin{equation}
 \frac{\max\{a,\log[B(1-r_*)]\}}{C}-1
 \le \Adet(B)
 \le \frac{\log[(V-1)B+1]}{C}+\frac{m_2}{C^2}-1.
 \label{app:fp-combined-finite}
\end{equation}
The lower bound can be increased to zero and the upper bound decreased
to $B$.
\end{theorem}

\begin{proof}
Wald's identity at $T_\ge(\theta_B)$ gives
$C\E T_\ge(\theta_B)=\E S_{T_\ge(\theta_B)}\ge\theta_B$.
The stopping times have finite means. For example, a fixed positive
increment size occurs with positive probability, and waiting for enough
such increments is an integrable upper bound. The first inequality
then follows from \eqref{app:fp-positive-ties}.

Lorden's renewal inequality gives
\[
 0\le \E[S_{T_>(t)}-t]\le m_2/C
 \qquad(t\ge0).
\]
Wald's identity and the other side of
\eqref{app:fp-positive-ties} prove the upper bound. These are applications
of classical results, rather than new renewal inequalities.
Lorden (1970, Theorem 1) proves the uniform excess bound. Carlsson and
Nerman (1986) give a short alternative proof for nonnegative increments.
Partial selection of a cost level does not invalidate either inequality.
\end{proof}

\paragraph{A short proof of the renewal upper bound.}
For completeness, the following is the stationary-delay proof of
Carlsson and Nerman. Rescale increments to have mean one and write
$U(t)=0$ for $t<0$. The renewal function is subadditive on the real
line. For nonnegative arguments this follows by restarting after the
first crossing, and for an argument below zero it follows from
monotonicity. Let $Z_1,Z_2$ be independent with density
$\Pr(\ell>z)$ on $z\ge0$. The stationary renewal identity is
$\E U(t-Z_i)=t$ for $t\ge0$. It follows directly by convolving the
renewal equation with this density. Also $\E Z_i=\E\ell^2/2$.
Subadditivity gives
\[
 U(t)\le U(t+Z_1-Z_2)+U(Z_2-Z_1).
\]
Condition on $Z_1$ in the first term and on $Z_2$ in the second.
Taking expectations yields $U(t)\le t+\E Z_1+\E Z_2=t+\E\ell^2$.
Rescaling proves the upper bound used above.

\begin{theorem}[IID second-order expansion, including boundary ties]
\label{lem:fp-iid-constant}
Under the assumptions of Theorem~\ref{lem:fp-iid-finite}, suppose first
that the target cost law is nonarithmetic. This means that its support
is not contained in $a\mathbb Z$ for any $a>0$. As $\theta_B\to\infty$,
\begin{equation}
 \Adet(B)=\frac{\theta_B+\rho}{C}-1+o(1),
 \qquad \rho=\frac{m_2}{2C}.
 \label{app:fp-iid-threshold-expansion}
\end{equation}
If the draft threshold law is also valid,
$\theta_B=\log B+\log H_r+o(1)$, then
\begin{equation}
 \Adet(B)=\frac{\log B+\log H_r+\rho}{C}-1+o(1).
 \label{app:fp-iid-budget-expansion}
\end{equation}
Here $H_r=-\sum_i r_i\log r_i$ is evaluated under the draft law.

If instead the target costs have maximal arithmetic span $a>0$, then
\begin{equation}
 \Adet(B)=
 \frac{a\lfloor\theta_B/a\rfloor}{C}
 +\frac{m_2}{2C^2}+\frac{a}{2C}-1-d_B+o(1).
 \label{app:fp-target-iid-lattice}
\end{equation}
Consequently
\begin{equation}
 \left|\Adet(B)-\left(\frac{\theta_B+\rho}{C}-1\right)\right|
 \le \frac{a}{2C}+o(1).
 \label{app:fp-lattice-envelope}
\end{equation}
If the draft law is arithmetic with the same span $a$, set
$c_r=a/[H_r(1-e^{-a})]$. Combining its threshold bounds with
\eqref{app:fp-lattice-envelope} gives
\begin{align}
 \liminf_{B\to\infty}\left(\Adet(B)-\frac{\log B}{C}\right)
 &\ge \frac{-\log c_r+\rho-a/2}{C}-1,\label{app:fp-lattice-low}\\
 \limsup_{B\to\infty}\left(\Adet(B)-\frac{\log B}{C}\right)
 &\le \frac{a-\log c_r+\rho+a/2}{C}-1.
 \label{app:fp-lattice-high}
\end{align}
These envelopes need not be attained simultaneously.
\end{theorem}

\begin{proof}
Let $U(t)=\sum_{n\ge0}\Pr(S_n\le t)=\E T_>(t)$ for $t\ge0$.
The ordinary renewal theorem with finite second moment gives
\[
 U(t)=\frac{t}{C}+\frac{m_2}{2C^2}+o(1)
\]
in the nonarithmetic case. One can obtain the constant by applying
the key renewal theorem to
$f(u)=\E[(\ell-u)_+]\mathbf1_{\{u\ge0\}}$.
Its integral is $m_2/2$, and the resulting convolution is the mean
strict overshoot. Wald's identity then gives the displayed expansion.
The finite second moment makes $f$ integrable and decreasing on the
positive half-line, as required by the key renewal theorem.

Blackwell's renewal theorem also implies that
$\sum_{n\ge1}\Pr(S_n=t)\to0$ in the nonarithmetic case. Indeed, for
any fixed $\eta>0$, that atom is at most the renewal mass of an interval
of length $2\eta$ about $t$. Its limiting upper bound is $2\eta/C$.
Let $\eta$ decrease to zero. Hence $d_B=o(1)$ even if many distinct
words have equal draft probabilities. Substituting in
\eqref{app:fp-positive-ties} proves
\eqref{app:fp-iid-threshold-expansion} and then
\eqref{app:fp-iid-budget-expansion}.

For an arithmetic increment law, the lattice renewal theorem gives
\[
 U(t)=\frac{a\lfloor t/a\rfloor}{C}
       +\frac{m_2}{2C^2}+\frac{a}{2C}+o(1),
 \qquad
 \sum_{n\ge1}\Pr(S_n=ma)\longrightarrow\frac aC.
\]
For clarity, the strict overshoot at $t=ma$ converges in mean to
$(m_2+aC)/(2C)$. This follows by summing the residual contributions
$\E[(\ell-ka)_+]$ over integers $k\ge0$ and using the lattice renewal
theorem. Between adjacent lattice points the renewal function is
constant. These observations give the stated formula for $U(t)$.
At a nonlattice threshold $d_B=0$, and
$a/2-(t-a\lfloor t/a\rfloor)$ lies between $-a/2$ and $a/2$.
At a lattice threshold the extra subtraction $d_B$ lies between
zero and $a/C+o(1)$. Both cases imply
\eqref{app:fp-lattice-envelope}.
\end{proof}

\paragraph{Two nonarithmetic conditions.}
The draft threshold theorem concerns costs under $r$, whereas
Theorem~\ref{lem:fp-iid-constant} concerns costs under $p$. One condition
does not imply the other when $p$ has smaller support. For example, a
point-mass target has a constant cost even when the draft cost law is
nonarithmetic. On a finite vocabulary, full support of $p$ makes the
two cost supports identical and removes this distinction. No rate for
the $o(1)$ terms is asserted. Nearly arithmetic laws can converge slowly.

\subsection{The finite-state target correction}
\label{app:fp-markov-target}

Let $(W_n,S_n)$ be a finite-state Markov additive process under the
target law. Write its one-step kernel as $K_{ij}(d\ell)$, so the next
state and positive cost depend on the past only through the current
state. Assume costs lie in $[a,b]$ for some $0<a\le b<\infty$ and the
transition matrix $M_{ij}=\int K_{ij}(d\ell)$ is irreducible.
Let $\pi$ be its stationary law and define
\begin{equation}
 g_i=\sum_j\int\ell K_{ij}(d\ell),\qquad
 C=\sum_i\pi_i g_i,\qquad
 h-Mh=g-C\mathbf1,\qquad \pi h=0.
 \label{app:fp-poisson-definition}
\end{equation}
The Poisson solution is finite and unique with this normalization.
The initial state has law $\alpha$.

\begin{theorem}[Exact Markov correction and its limit]
\label{lem:fp-markov-constant}
Assume the draft priority tree is a deterministic function of the
observed root information, and condition on that information, so its
threshold $\theta_B$ is deterministic and $\tau_B\le B+1$. Assume also,
as a separate hypothesis, that there is a filtration
$(\mathcal F_n)$ to which $(W_n,S_n)$ is adapted, for which $\tau_B$ is
a stopping time, and under which the conditional law of
$(W_{n+1},S_{n+1}-S_n)$ given $\mathcal F_n$ is $K_{W_n,\cdot}$ for
every $n$. Here $\alpha$ is the initial state law in this conditional
space. Fixing the tree does not imply this hypothesis, because tokens
already seen may reveal the next cost. It holds in the usual model that
generates the token and the next state from the current state. Put
$O_B=S_{\tau_B}-\theta_B$.
For every $B$,
\begin{equation}
 C(\Adet(B)+1)
 =\theta_B+\E O_B+\E h(W_{\tau_B})-\alpha h,
 \qquad 0\le O_B\le b.
 \label{app:fp-markov-exact}
\end{equation}
In particular,
\begin{equation}
 \frac{\theta_B+\min_i h_i-\alpha h}{C}
 \le\Adet(B)+1
 \le\frac{\theta_B+b+\max_i h_i-\alpha h}{C}.
 \label{app:fp-markov-finite}
\end{equation}

Suppose further that the Markov additive law is nonarithmetic and
$\theta_B\to\infty$. In precise terms, there is no $d>0$ and state
function $\gamma$ such that every positive-kernel increment from $i$
to $j$ belongs to $\gamma(i)-\gamma(j)+d\mathbb Z$ almost surely.
Define
\begin{equation}
 \rho=\frac1{2C}\sum_{i,j}\pi_i\int\ell^2 K_{ij}(d\ell),
 \qquad
 \nu_j=\frac1C\sum_i\pi_i\int\ell K_{ij}(d\ell).
 \label{app:fp-markov-rho-nu}
\end{equation}
Then
\begin{equation}
 \Adet(B)=\frac{\theta_B+\rho+\nu h-\alpha h}{C}-1+o(1).
 \label{app:fp-markov-threshold-expansion}
\end{equation}
If $\theta_B=\log B+\log H_q+o(1)$ also holds under the draft law,
the budget expansion is
\begin{equation}
 \Adet(B)=\frac{\log B+\log H_q+\rho+\nu h-\alpha h}{C}-1+o(1).
 \label{app:fp-markov-budget-expansion}
\end{equation}
The terminal-state correction $\nu h-\alpha h$ cannot in general be
omitted, even with the stationary initial law $\alpha=\pi$.
\end{theorem}

\begin{proof}
The process $S_n-Cn+h(W_n)-h(W_0)$ is a martingale by
\eqref{app:fp-poisson-definition}. Optional stopping at the bounded
stopping time $\tau_B$ gives \eqref{app:fp-markov-exact}. The superlevel
property gives $0\le S_{\tau_B}-\theta_B\le b$, including a possible
unselected boundary word. Bounding the terminal value of $h$ proves
\eqref{app:fp-markov-finite}.

For a deterministic threshold $t$, the Markov renewal theorem gives
the limiting crossing pair. It is enough to apply that theorem to
the compactly supported functions
\[
 f_i(u)=\sum_j\int(\ell-u)\mathbf1_{\{0\le u<\ell\}}K_{ij}(d\ell),
 \quad
 f_{i,j}(u)=\int\mathbf1_{\{0\le u<\ell\}}K_{ij}(d\ell).
\]
The renewal convolution of $f$ is
$\E[S_{T_>(t)}-t]$. The convolution of $f_{\cdot,j}$ is
$\Pr(W_{T_>(t)}=j)$. The limiting integrals are respectively $\rho$
and $\nu_j$. Thus the expected overshoot tends to $\rho$, and the
terminal state converges to $\nu$. Finite state space and bounded
increments also imply convergence of the expectations used here.
The required Markov renewal theorem is classical. Alsmeyer (1994,
corrected 1998, Theorem 2.1 and its semi-Markov consequence) gives the
nonarithmetic theorem under more general recurrence assumptions.

The Markov renewal mass at any single level tends to zero. This follows
from its interval version by letting the interval length decrease, just
as in the IID proof. Hence the boundary deletion $d_B$ is $o(1)$.
Applying the martingale identity at $T_>(\theta_B)$ and then subtracting
$d_B$ proves \eqref{app:fp-markov-threshold-expansion}. The threshold
law gives \eqref{app:fp-markov-budget-expansion}.
\end{proof}

\paragraph{Draft entropy and the model boundary.}
For a known finite-state unifilar draft, let $f(s,x)$ be the next-state
map and $q_s$ its row. Its own transition matrix is
$M^q_{ss'}=\sum_{x:f(s,x)=s'}q_s(x)$. If this matrix is irreducible
with stationary law $\pi^q$, then
\[
 H_q=\sum_s\pi^q_s\sum_xq_s(x)(-\log q_s(x)).
\]
This uses the draft's stationary law rather than the target's. A fixed
reference distribution is a special case. The target kernel may also
contain hidden states if the reference tree remains deterministic.
If prebuilding a tree reveals future random row states, conditioning
on that tree need not preserve the target kernel. The optional-stopping
proof at the actual exit time is then unavailable. The next lemma
provides a different route when the random threshold concentrates.
For an arithmetic Markov additive law, state-dependent phases can persist.
In the deterministic-tree model the finite bound
\eqref{app:fp-markov-finite} remains valid, but a single constant in
\eqref{app:fp-markov-budget-expansion} is not asserted.

\begin{lemma}[Replacing a concentrating random threshold]
\label{lem:fp-random-threshold-transfer}
Consider a random complete draft tree with all realized edge costs at
least $a>0$. Draw its target continuation under the same joint model.
Let $X_B$ denote its saturating accepted length. Suppose deterministic
$t_B\to\infty$ satisfy
\[
 \theta_B-t_B\longrightarrow0\ \hbox{in probability},
 \qquad |\theta_B-t_B|\le K
\]
for a fixed finite $K$ and all sufficiently large $B$. Suppose also the
unconditional target cost process satisfies the nonarithmetic renewal
interval limit
\[
 \sum_{n\ge1}\Pr(S_n\in[t-\delta,t+\delta])\longrightarrow 2\delta/C
 \qquad\hbox{for every fixed }\delta>0.
\]
Then
\begin{equation}
 \E X_B=\E T_>(t_B)-1+o(1).
 \label{app:fp-random-threshold-transfer}
\end{equation}
The random threshold need not be independent of the target path.
\end{lemma}

\begin{proof}
On $|\theta_B-t_B|\le\delta$, the superlevel property bounds the
difference between $X_B$ and $\sum_{n\ge1}\mathbf1_{\{S_n\le t_B\}}$
by the number of visits to $[t_B-\delta,t_B+\delta]$. This includes any
partial boundary level. On the complementary event, the difference
is at most $\lfloor2K/a\rfloor+2$, since all visits that can contribute
lie in $[t_B-K,t_B+K]$ and successive costs increase by at least $a$.
Taking expectations, then the upper limit as $B\to\infty$, gives a
bound $2\delta/C$ on the absolute difference of the means. Letting
$\delta$ decrease to zero proves the result. No stopping argument at
$\theta_B$ is used.
\end{proof}

\begin{corollary}[Random finite-type trees]
\label{lem:fp-random-markov-second-order}
Use the random finite-type draft model of
Lemma~\ref{lem:fp-random-markov-count}. Suppose the target rows are
$p_i(x)$ and its next-state kernel is the same $Q(j\mid i,x)$ as in
that model. Assume the target transition matrix
$M_{ij}=\sum_xp_i(x)Q(j\mid i,x)$ is irreducible and its cost kernel
\[
 K_{ij}(d\ell)=\sum_xp_i(x)Q(j\mid i,x)
                  \delta_{-\log q_i(x)}(d\ell)
\]
is nonarithmetic. The draft nonarithmetic condition is imposed
separately as in that lemma. For an initial state law $\alpha$, the
expected coverage over both the random tree environment and the target
path satisfies
\begin{equation}
 \E X_B=
 \frac{\log B+\log H_q+\rho+\nu h-\alpha h}{C}-1+o(1),
 \label{app:fp-random-markov-expansion}
\end{equation}
with $C,h,\rho,\nu$ given by
\eqref{app:fp-poisson-definition} and \eqref{app:fp-markov-rho-nu}.
The same conclusion holds conditional on any fixed root state, replacing
$\alpha h$ by that state's value of $h$.
\end{corollary}

\begin{proof}
Finite state space, a finite full alphabet of size at least two, and
positive draft entries give uniform positive lower and upper bounds
on every edge cost. Lemma~\ref{lem:fp-random-markov-count} gives
$\theta_B-t_B\to0$ in probability for
$t_B=\log B+\log H_q$. Lemma~\ref{lem:fp-all-budget-threshold} bounds
$\theta_B-\log B$ in a fixed compact interval for every realization.
The target Markov renewal theorem supplies the interval limit in
Lemma~\ref{lem:fp-random-threshold-transfer}. Apply that lemma and then
the deterministic-threshold Poisson calculation from
Theorem~\ref{lem:fp-markov-constant}. In particular, this proof does not
claim that revealing the complete tree preserves the target Markov
kernel at the random exit time.
\end{proof}

\subsection{The persistence example at its actual finite threshold}
\label{app:fp-persistence-decomposition}

Use the two-state example in Appendix~\ref{app:persistence-example},
with $r=\pi=(9/10,1/10)$ and
$Q_a=(1-a)I+a\mathbf1\pi^\top$. Introduce a stationary predecessor
$W_0\sim\pi$ and generate $W_1$ from $Q_a(W_0,\cdot)$. This gives
the same stationary target word law. Its edge cost is
$\ell_j=-\log\pi_j$ when the new state is $j$. Direct substitution in
\eqref{app:fp-poisson-definition} gives
\[
 C=\pi\ell=0.3250829733914482\ldots,
 \qquad h_j=\frac{1-a}{a}(\ell_j-C),\qquad \pi h=0.
\]
At $B=64$ the last selected prefix has draft probability
$4782969/10^8$, so both models have
$\theta_{64}=3.04010870259883\ldots$. The exact finite identity is
\[
 \Adet(64)=\frac{\theta_{64}}C-1
           +\frac{\E O_{64}}C
           +\frac{\E h(W_{\tau_{64}})}C.
\]
Its terms, displayed as floating-point evaluations of finite sums, are
\begin{center}
\begin{tabular}{crrrr}
\toprule
$a$ & $\theta_{64}/C-1$ & $\E O_{64}/C$
    & $\E h(W_{\tau_{64}})/C$ & $\Adet(64)$ \\
\midrule
$1$ & $8.351793085$ & $2.428784265$ & $0$ & $10.780577350$ \\
$1/10$ & $8.351793085$ & $1.368679153$ & $12.593525725$
       & $22.313997963$ \\
\bottomrule
\end{tabular}
\end{center}
The corresponding mean exit overshoots are $0.789556410697$ and
$0.444934288569$. The mean terminal Poisson corrections are zero and
$4.093940788184$. Persistence increases acceptance mainly through
the terminal Poisson term in this calculation. Its mean overshoot is
smaller, not larger. Neither $C$ nor the draft threshold changes.
The script \texttt{checks/overshoot\_check.py} verifies the stopping identity as an exact identity
between rational coefficients of $\log(10/9)$ and $\log10$.
It does not rely on a Monte Carlo estimate or a floating-point residual.

\subsection{A constant is not available for all sampled lists}
\label{app:fp-list-periodicity}

\begin{proposition}[A lattice obstruction for the list remainder]
\label{lem:fp-list-periodic}
There is a one-state instance covered by the finite-state list model
for which
\[
 \Alist(B)-\frac{\log B-\log\log B}{C}
\]
has no limit. Thus Proposition~\ref{prop:second} cannot in general have
its $O(1)$ remainder replaced by a scalar constant plus $o(1)$.
\end{proposition}

\begin{proof}
Let the target always emit token $0$, and let the fixed draft satisfy
$q(0)=s\in(0,1)$ and $q(1)=1-s$. Here $C=-\log s$. Recursive rejection
with all matching candidates retained succeeds precisely while at least
one of the original candidates still has the all-zero prefix. For $K$
independent infinite candidates, its accepted length $L_K$ satisfies
\begin{equation}
 m(K):=\E L_K=\sum_{d\ge1}\{1-(1-s^d)^K\},
 \qquad
 \Pr(L_K\ge d)=1-(1-s^d)^K.
 \label{app:fp-geometric-maximum}
\end{equation}
A depth-$D$ list accepts $\min\{L_K,D\}$ and costs $KD$.

Put $K_0=CB/\log B$. We first show
\begin{equation}
 \Alist(B)=m(\lfloor K_0\rfloor)+o(1).
 \label{app:fp-list-optimum-reduction}
\end{equation}
The series in \eqref{app:fp-geometric-maximum} gives
$m(K)=\log K/C+O(1)$. It also gives a uniform logarithmic continuity
bound $|m(K')-m(K)|\le c_s|K'/K-1|$ whenever $K'\ge K\ge1$.
For example, differentiate the same expression with real $K$ and use
$-\log(1-s^d)\le s^d/(1-s)$. The sum
$\sum_d Ks^d e^{-Ks^d}$ is uniformly bounded by splitting it at
$Ks^d=1$ and bounding the resulting two geometric tails.

For a lower bound choose
$D=\lceil\log B/C+\sqrt{\log B}\rceil$ and $K=\lfloor B/D\rfloor$.
Then $K/K_0\to1$ and
$\E(L_K-D)_+\le Ks^{D+1}/(1-s)=o(1)$.
For an upper bound, the lower construction first implies that the
optimizing depth satisfies
$D\ge(\log B-\log\log B)/C-O(1)$, since accepted length is at most
$D$. Hence every optimizer has $K\le(1+o(1))K_0$.
Monotonicity and the logarithmic continuity bound prove
\eqref{app:fp-list-optimum-reduction}.

Write $b=1/s$ and define the continuous, period-one function
\begin{equation}
 F_b(x)=-x+\sum_{j\ge1}(1-e^{-b^{x-j}})
             -\sum_{j\le0}e^{-b^{x-j}},\qquad 0\le x\le1.
 \label{app:fp-list-profile}
\end{equation}
The two tails converge uniformly, and shifting indices shows
$F_b(1)=F_b(0)$. Replacing $(1-s^d)^K$ by $e^{-Ks^d}$ in
\eqref{app:fp-geometric-maximum} changes the sum by $o(1)$.
Indeed the error is at most a fixed multiple of
$\sum_d K s^{2d}e^{-Ks^d}=O(K^{-1})$.
Writing $\log_bK=n+x$ and shifting $d=n+j$ therefore gives
$m(K)=\log_bK+F_b(\{\log_bK\})+o(1)$.
Using \eqref{app:fp-list-optimum-reduction}, we obtain the explicit
oscillating remainder
\begin{equation}
 \Alist(B)=\frac{\log B-\log\log B}{C}
 +\frac{\log C}{C}
 +F_b\!\left(\left\{\log_b\frac{CB}{\log B}\right\}\right)+o(1).
 \label{app:fp-list-oscillation}
\end{equation}

For $s=1/16$, direct rational Taylor bounds for the exponentials give
\[
 -0.303134<F_{16}(0)<-0.303133,
 \qquad
 -0.280572<F_{16}(1/2)<-0.280571.
\]
These disjoint bounds are certified by \texttt{checks/overshoot\_check.py}. It sums
the positive-index terms through $j=20$, bounds the remaining tail by
a geometric series, and bounds the negative-index terms by the positive
Taylor series for $e^x$ with a geometric remainder. The omitted terms
with exponential arguments at least $256$ are bounded using $e>2$.
Finally $\log_b(CB/\log B)$ increases without bound and its increments
along integer $B$ tend to zero. There are subsequences approaching both
phases. The remainder cannot converge.
\end{proof}

\paragraph{What this obstruction does and does not prove.}
The example rules out a universal scalar constant under the paper's
current finite-state assumptions. It does not rule out a separate
nonarithmetic list theorem. Such a theorem would also have to resolve
the verifier's small-candidate dynamics and the optimal truncation
boundary. The target overshoot constant alone does not supply those
quantities. The general list statement should retain $O(1)$.

\subsection{Certified comparison of the two IID drafters}
\label{app:fp-crossover}

For Proposition~\ref{prop:reversal}, the exact inputs are
$p=(1/2,3/10,1/5)$,
$r_A=(3/5,39/100,1/100)$, and
$r_B=(29/100,2/5,31/100)$.
The constants, evaluated numerically, are
\begin{center}
$\begin{array}{crrr}
\toprule
 & C & \log H_r & \rho\\
\midrule
A&1.458929411&-0.328817440&1.589514152\\
B&1.128060994& 0.084861767&0.572831165\\
\bottomrule
\end{array}$
\end{center}
The finite tree values and the inequalities are exact or certified by rational intervals. The renewal constants and displayed logarithms are evaluated numerically.
Their second-order expressions cross at a budget near four, which is
outside a range in which an unspecified $o(1)$ term certifies an ordering.

The finite bounds give a genuine certificate whenever
\begin{equation}
 \frac{\theta_B(r_B)}{C_B}
 -\frac{\theta_B(r_A)}{C_A}
 -\frac{m_{2,A}}{C_A^2}>0.
 \label{app:fp-crossover-certificate}
\end{equation}
At budget $12$ the left side is approximately $-1.625279$, so these
bounds do not locate the observed small-budget crossing. At budgets
$16384$ and $65536$ it is respectively greater than $0.119393$ and
$0.345069$. Exact rational priority ordering and rational enclosures
for every logarithm certify both positive signs.

There is also a certificate that does not enumerate either large tree.
The universal threshold bounds yield
\[
 \Adet(B,r_B)-\Adet(B,r_A)
 \ge\frac{\log(3B/5)}{C_B}
      -\frac{\log(2B+1)}{C_A}-\frac{m_{2,A}}{C_A^2}.
\]
The right side exceeds $0.133470$ at $B=10^7$. Its derivative is
positive for $B\ge1$, since $C_A>C_B$. Hence $r_B$ wins for every
$B\ge10^7$. This is a valid but loose eventual-ordering certificate.

If the desired quantity is the first strict reversal budget itself,
finite exact renewal or priority enumeration is much sharper. The
first twelve exact coverages give $A_A(B)>A_B(B)$ for $1\le B\le11$
and
\[
 A_A(12)=759/400<2=A_B(12).
\]
Thus the first crossing is certified as $12$, not predicted by the
asymptotic formula. This finite certificate does not assert that later
budgets cannot recross before the eventual-ordering range.

\subsection{A first-order corollary without a uniform probability floor}
\label{app:fp-first-order}

\begin{corollary}[From threshold growth to accepted length]
\label{lem:fp-first-order}
Fix a full-support priority-tree problem. Suppose its deterministic
thresholds satisfy $\theta_B/\log B\to1$. Under the target law suppose
\[
 S_n/n\longrightarrow C\quad\hbox{in probability},\qquad 0<C<\infty,
\]
and the family $\{T_{>}(t)/(t+1):t\ge1\}$ is uniformly integrable. Then
\[
 \frac{\Adet(B)}{\log B}\longrightarrow\frac1C.
\]
Thus a uniform lower bound on every token probability is not necessary
for the deterministic-tree conclusion. It can be replaced by threshold
growth on the draft side and this passage-time integrability condition
on the target side.
\end{corollary}
\begin{proof}
For $\delta>0$ with $\delta<1/C$, set
$n_\pm(t)=\lfloor t(1/C\pm\delta)\rfloor$. The target law of large
numbers gives $\Pr\{S_{n_-(t)}\ge t\}\to0$ and
$\Pr\{S_{n_+(t)}\le t\}\to0$. By monotonicity these bounds imply
both $T_{\ge}(t)/t\to1/C$ and $T_{>}(t)/t\to1/C$ in probability.
Uniform integrability of the upper passage time gives convergence of
both expectations after division by $t$. Apply
\eqref{lem:fp-sandwich} at $t=\theta_B$ and use
$\theta_B/\log B\to1$.
\end{proof}

One sufficient target-side condition is a bounded $(1+\delta)$th moment
of $T_{>}(t)/(t+1)$ uniformly in $t$, for some $\delta>0$. In the fixed
i.i.d. model, the renewal theorem supplies the needed expectation limit
under a positive finite mean even without this particular sufficient
condition. The threshold results above give draft-side conditions that
do not require a uniform probability floor. A target law of large numbers
alone does not justify passing to expectations, and a draft law of large
numbers alone does not exclude excessive occupation on rare branches.

The exact finite-budget theorem, the i.i.d. second-order theorem, and this
corollary have different assumptions. They should not be combined into
one claim that a generic autoregressive model has an i.i.d. overshoot
constant. In particular, the exact theorem needs no entropy-rate limit at
all. The second-order theorem needs separate renewal hypotheses under
the draft and target path laws.

\subsection{Response environments and conditional root contexts}
\label{app:fp-mixtures}

Let $\Omega$ be sampled once at the beginning of a response. Conditional
on $\Omega=\omega$, the target and drafter are fixed stochastic processes.
The environment may include an observed root context and the initial state
of a finite-state model. It does not include the future target continuation.
For each root, construct its own budget-$B$ priority tree and let
$A_\omega(B)$ be its conditional expected accepted length. Define
$A(B)=\E_\Omega A_\Omega(B)$ using a fixed distribution of root contexts.
The threshold $\theta_B(\omega)$ is a function of that same environment.

\begin{proposition}[Averaging first and second orders]
\label{lem:fp-mixture-orders}
Suppose that, for almost every $\omega$, $0<C_\omega<\infty$ and
\[
 \frac{A_\omega(B)}{\log B}\longrightarrow \frac1{C_\omega}.
\]
If the family $\{A_\Omega(B)/\log B:B\ge2\}$ is uniformly integrable, then
\[
 \frac{A(B)}{\log B}\longrightarrow
 a:=\E_\Omega\frac1{C_\Omega}<\infty.
\]
An integrable random upper bound on this family is a sufficient condition.
Without uniform integrability, Fatou's lemma still gives
\[
 \liminf_{B\to\infty}\frac{A(B)}{\log B}
 \ge \E_\Omega\frac1{C_\Omega},
\]
with the right side allowed to be infinite.

For a second-order statement, suppose instead that
\[
 A_\omega(B)=\frac{\log B}{C_\omega}+\beta_\omega+R_B(\omega),
 \qquad R_B(\omega)\longrightarrow0
\]
almost surely. If $\E(1/C_\Omega)<\infty$, $\E|\beta_\Omega|<\infty$
and the family $\{R_B(\Omega):B\ge2\}$ is uniformly integrable, then
\[
 A(B)=a\log B+\E\beta_\Omega+o(1).
\]
An integrable bound on $|R_B|$ is sufficient. Uniform integrability of the
first-order normalization alone does not justify this second conclusion.
\end{proposition}

\begin{proof}
The conditional assertions are pointwise convergence statements on the
environment probability space. Uniform integrability upgrades the first
convergence to convergence in $L^1$. Fatou's lemma applies without that
condition because accepted lengths are nonnegative. For the second
assertion, uniform integrability and pointwise convergence of $R_B$ give
$\E|R_B|\to0$. Taking expectations in the displayed expansion proves the
claim. The normalized first-order error is $(\beta+R_B)/\log B$ and may converge in
$L^1$ even when $R_B$ does not. These are distinct requirements.
\end{proof}

For example, suppose each conditional model is an i.i.d. target with a
fixed reference draft distribution. Assume the nonarithmetic renewal and
boundary-tie conditions needed for the conditional expansion
\[
 \theta_B(\omega)=\log B+\log H_q(\omega)+o(1),
 \qquad
 A_\omega(B)=\frac{\theta_B(\omega)+\rho_\omega}{C_\omega}-1+o(1),
\]
with $\rho_\omega=\E[\ell^2\mid\omega]/(2C_\omega)$ and
$\ell=-\log q(Y)$. Proposition~\ref{lem:fp-mixture-orders} gives
\begin{equation}
 A(B)=\E_\Omega\left[
 \frac{\log B+\log H_q(\Omega)+\rho_\Omega}{C_\Omega}
 \right]-1+o(1)
 \label{app:fp-mixture-iid-expansion}
\end{equation}
provided the stated integrability and second-order uniform integrability
hold. Those conditions are additional to the conditional renewal theorem.
For a finite mixture they follow directly from the corresponding
conditional expansions.

For a Markov-additive conditional model the analogous substitution uses
its full initial-state correction. In the notation
$h-Mh=g-C$, $\pi h=0$, let $\alpha$ be the initial-state law, $\nu$ the
limiting state law at passage, and $\rho$ the limiting mean overshoot.
Then the conditional constant to average is
\[
 \beta_\omega=
 \frac{\log H_q(\omega)+\rho_\omega
       +\nu_\omega h_\omega-\alpha_\omega h_\omega}{C_\omega}-1.
\]
All quantities in this expression belong to the same conditional root.
If an arithmetic model has a bounded oscillatory term rather than a
constant, that term must also remain inside the expectation.

At a finite budget the conditional threshold must likewise remain paired
with the reciprocal rate. Whenever the quantities are integrable,
\[
 \E\frac{\theta_B(\Omega)+\rho_\Omega}{C_\Omega}
 =\E[\theta_B(\Omega)+\rho_\Omega]\,\E\frac1{C_\Omega}
  +\operatorname{Cov}\left(\theta_B(\Omega)+\rho_\Omega,
                           \frac1{C_\Omega}\right).
\]
There is no reason for this covariance to vanish. Estimates from different
root populations cannot be substituted for the paired expectation.
Moreover, variation of finite response averages does not by itself
establish the existence of different asymptotic component rates.

\begin{proposition}[An exact reversal between pooled and reciprocal rates]
\label{lem:fp-mixture-ranking}
Let two environments have probability $1/2$ each. In both environments the
target emits independent tokens from $p=(1/2,1/2)$. Drafter $q_A$ uses
$(1/16,15/16)$ in both environments. Drafter $q_B$ uses $(1/2,1/2)$ in the
first environment and $(1/256,255/256)$ in the second. Then
\[
 \E C_A<\E C_B,
 \qquad
 \E\frac1{C_A}<\E\frac1{C_B}.
\]
Consequently the pooled forward-KL criterion prefers $q_A$, whereas
$q_B$ has larger expected priority-tree acceptance for all sufficiently
large budgets.
\end{proposition}

\begin{proof}
Put $h=\log2$. The three component rates are
\[
 C_A=4h-\tfrac12\log15,\qquad
 C_{B,1}=h,\qquad
 C_{B,2}=8h-\tfrac12\log255.
\]
The inequalities $8<15<16$ give $2h<C_A<5h/2$, and $255<256$ gives
$C_{B,2}>4h$. Thus $\E C_B>5h/2>C_A$. On the other hand,
\[
 \E\frac1{C_B}
 =\frac1{2h}+\frac1{2C_{B,2}}
 >\frac1{2h}>\frac1{C_A}.
\]
All proposal probabilities are at least $1/256$. The ordinary first-order
priority-tree theorem applies in every component, including arithmetic
components. Averaging over two components proves that the difference of
expected acceptances divided by $\log B$ has a strictly positive limit.
The target entropy is $h$ in both environments, so subtracting it gives
the same ordering for pooled forward KL.
\end{proof}

\subsection{Training for the mixture coefficient}
\label{app:fp-mixture-training}

\begin{proposition}[When forward KL agrees with the mixture criterion]
\label{lem:fp-fkl-agreement}
Suppose each environment has a target entropy rate $H_\omega>0$ and a
cross-entropy decomposition
\[
 C_q(\omega)=H_\omega+D_q(\omega),\qquad D_q(\omega)\ge0.
\]
Assume the expectations below are finite, including $\E(1/H_\Omega)$.
In an unrestricted family containing $q=p$, that choice minimizes
$\E C_q$ and maximizes $J(q):=\E[1/C_q]$.

The same agreement holds in a restricted family if it contains a
pointwise minimizer $q_\star$, meaning
$C_{q_\star}(\omega)\le C_q(\omega)$ almost surely for every feasible $q$.
A sufficient special case is
$C_q(\omega)=u(\omega)+v(\omega)t(q)$ with $v(\omega)>0$ and all rates
positive. Minimizing $t$ then solves both problems. Without such a
condition the two optima can differ, even for a family consisting of two
strictly positive drafters.
\end{proposition}

\begin{proof}
In the unrestricted case $C_p=H$ and $C_q\ge H$ pointwise. The function
$x\mapsto1/x$ is decreasing on positive numbers. These pointwise
inequalities can be integrated, proving both optima. The same argument
proves the claim for a pointwise minimizer and its scalar special case.
Proposition~\ref{lem:fp-mixture-ranking} supplies the restricted-family
counterexample. No uniqueness is asserted from a rate identity alone.
If target entropy is zero, the reciprocal criterion can be infinite and
the present finite-rate statement does not apply.
\end{proof}

The population distribution of environments in $J$ is part of the
criterion. Pooling all tokens weights a response by its length. The
pooled average estimates the ratio of expected total loss to expected
length. It agrees with $\E C$ under the stated response law when the
length is uncorrelated with the response rate, for example when lengths
are fixed, and otherwise the pooling weights must be corrected. The same care is needed for
round-start contexts in a deployment model.

\begin{proposition}[A consistent sample objective and its finite-length bias]
\label{lem:fp-reciprocal-estimator}
Let $q_\vartheta$ be a differentiable drafter family and fix a parameter
$\vartheta$. Conditional on an environment, suppose the target cost and
its parameter gradient form a stationary ergodic sequence
\[
 L_t=-\log q_\vartheta(Y_t\mid Y_{<t}),\qquad G_t=\nabla_\vartheta L_t.
\]
The target law and environment law do not depend on $\vartheta$. Assume
in a parameter neighborhood that $0<a_0\le L_t\le b_0<\infty$ and
$\|G_t\|\le G_0$, with constants shared across environments. For the
gradient statement assume in addition that for every $\vartheta'$ in
this neighborhood and every $t$ the conditional mean of
$L_t(\vartheta')$ given the environment is the same number
$C_{\vartheta'}(\omega)$. Without this the limit of the sample gradient
need not be $\nabla C_\vartheta$, as costs of the form
$1+\vartheta-\arctan(t\vartheta)/t$ show. Define
\[
 \widehat C_n=\frac1n\sum_{t=1}^n L_t,
 \qquad \widehat G_n=\frac1n\sum_{t=1}^nG_t.
\]
For $M$ independent response environments and target samples, set
\[
 \widehat J_{M,n}=\frac1M\sum_{m=1}^M\frac1{\widehat C_{m,n}},
 \qquad
 \nabla\widehat J_{M,n}
 =-\frac1M\sum_{m=1}^M
       \frac{\widehat G_{m,n}}{\widehat C_{m,n}^{2}}.
\]
As $M\to\infty$ and $n=n(M)\to\infty$, these quantities converge in
probability to
\[
 J(\vartheta)=\E\frac1{C_\vartheta(\Omega)},
 \qquad
 \nabla J(\vartheta)
 =-\E\frac{\nabla C_\vartheta(\Omega)}{C_\vartheta(\Omega)^2}.
\]
This is pointwise consistency at the chosen parameter, not a claim of
uniform optimization consistency.

For each environment and finite $n$, stationarity gives
$\E[\widehat C_n\mid\omega]=C_\omega$. The exact upward bias is
\begin{equation}
 \E\left[\frac1{\widehat C_n}\,\middle|\,\omega\right]
 -\frac1{C_\omega}
 =\E\left[
 \frac{(\widehat C_n-C_\omega)^2}
      {C_\omega^2\widehat C_n}\,\middle|\,\omega\right].
 \label{app:fp-reciprocal-bias}
\end{equation}
In particular this bias lies between
$\operatorname{Var}(\widehat C_n\mid\omega)/(C_\omega^2b_0)$ and
$\operatorname{Var}(\widehat C_n\mid\omega)/(C_\omega^2a_0)$.
The finite-sample gradient need not be unbiased and has no corresponding
one-sided sign guarantee.
\end{proposition}

\begin{proof}
The conditional ergodic theorem gives
$\widehat C_n\to C_\omega$ and
$\widehat G_n\to\nabla C_\vartheta(\omega)$ almost surely. Differentiating
the stationary expectation is justified by the bound on $G_t$. The
positive lower bound on $L_t$ bounds the reciprocal by $1/a_0$ and its
gradient norm by $G_0/a_0^2$. Dominated convergence therefore applies both
to the conditional limits and to the environment average. For each $n$,
independence across responses bounds the variance of the sample average
by a constant times $1/M$. Chebyshev's inequality completes the triangular
limit in the statement. The same argument applies coordinate by
coordinate to the gradient.

For positive $x$ and $C$ the exact algebraic identity
\[
 \frac1x=\frac1C-\frac{x-C}{C^2}
              +\frac{(x-C)^2}{C^2x}
\]
implies \eqref{app:fp-reciprocal-bias} after taking the conditional
expectation. Bounding $1/\widehat C_n$ between $1/b_0$ and $1/a_0$ proves
the two variance bounds. Differentiation gives the displayed empirical
gradient, whose ratio of correlated random quantities is generally
biased at finite $n$.
\end{proof}

For independent costs with variance $v_\omega$, the bias bounds are of
order $1/n$. More precisely the same identity gives
\[
 \left|\operatorname{Bias}_\omega(1/\widehat C_n)
       -\frac{\operatorname{Var}(\widehat C_n\mid\omega)}{C_\omega^3}
 \right|
 \le\frac{\E[|\widehat C_n-C_\omega|^3\mid\omega]}{C_\omega^3a_0}.
\]
For bounded independent costs this remainder is $O(n^{-3/2})$.
For stationary dependent costs, the variance includes the temporal
covariances. A nonstationary start can make $\widehat C_n$ biased for the
limiting rate, so the one-sided claim must not be carried over unchanged.

If no common positive lower bound is available, replacing
$1/\widehat C_n$ by $1/\max\{\widehat C_n,\eta_n\}$ with $\eta_n\downarrow0$
preserves pointwise conditional consistency whenever $C_\omega>0$.
It does not by itself provide an integrable envelope over environments.
Uniform integrability, or a suitable bound on the probability of very
small estimated rates, is still needed for consistency of the population
mean and gradient. The reciprocal weights can otherwise amplify rare
nearly zero rates without bound.

The random-product construction below is a bounded-cost specialization
of the established reciprocal-mean estimator analyzed by
\href{https://people.smp.uq.edu.au/DirkKroese/ps/WSC2019-MKJ.pdf}{Moka,
Kroese and Juneja (2019), equation (1)}. It is included to delimit the fixed-sample
impossibility claim, not as a new unbiased-estimation method.

\begin{proposition}[Fixed-sample impossibility and an unbiased randomized construction]
\label{lem:fp-unbiased-reciprocal}
There is no statistic of a fixed finite number $n$ of independent samples
from an arbitrary unknown positive bounded cost law that is unbiased for
the reciprocal of its mean for every such law. This remains true if the
statistic uses additional randomness independent of the unknown law.

An unbounded random sample count changes the conclusion. Suppose the
costs are conditionally independent and identically distributed with
$0<a_0\le L_i\le b_0$, and $a_0<b_0$. Set $r=1-a_0/b_0<1$. Choose
$r^2<s<1$ and draw $K$ independently with
$\pi_k=\Pr(K=k)=(1-s)s^k$, $k=0,1,\ldots$. Then
\begin{equation}
 Z=\frac1{b_0\pi_K}
       \prod_{i=1}^K\left(1-\frac{L_i}{b_0}\right)
 \label{app:fp-unbiased-geometric}
\end{equation}
is a nonnegative unbiased estimator of $1/C$, has finite variance, and
uses $\E K=s/(1-s)$ samples. If the costs are differentiable with a common
gradient bound in a parameter neighborhood and the target law is fixed,
its pathwise derivative is also unbiased for $\nabla(1/C)$ and has finite
second moment. The same bounds can be shared across environments to
estimate $J$ and its gradient without bias.
\end{proposition}

\begin{proof}
For the impossibility claim restrict attention to laws supported on two
distinct values $a_0,b_0$, with $\Pr(L=b_0)=t$. The expectation of any
integrable statistic of $n$ samples is a polynomial in $t$ of degree at
most $n$. Extra independent randomness only replaces each statistic
value by its conditional expectation. The desired mean is
$1/[a_0+(b_0-a_0)t]$, which cannot equal a polynomial on $(0,1)$.
Indeed multiplying a hypothetical polynomial by its nonconstant linear
denominator would give the constant polynomial one, an impossibility.

For the construction, let
$P_k=\prod_{i=1}^k(1-L_i/b_0)$ and $P_0=1$. Independence yields
$\E P_k=(1-C/b_0)^k$. Nonnegativity permits summation, giving
\[
 \E Z=\frac1{b_0}\sum_{k=0}^\infty(1-C/b_0)^k=\frac1C.
\]
Moreover $0\le P_k\le r^k$, so
\[
 \E Z^2=\frac1{b_0^2}\sum_{k=0}^\infty\frac{\E P_k^2}{\pi_k}
 \le\frac1{b_0^2(1-s)}\sum_{k=0}^\infty(r^2/s)^k<\infty.
\]
The geometric mean sample count is the value in the statement. If
$\|\nabla L_i\|\le G_0$, direct differentiation of the product gives
$\|\nabla P_k\|\le kG_0r^{k-1}/b_0$ for $k\ge1$. This bound is summable
in $k$ and its square divided by $\pi_k$ is summable because $r^2<s$.
It justifies interchanging the derivative, expectation and series and
proves the gradient assertions. The constants $a_0,b_0,s$ are held fixed
while differentiating.
\end{proof}

The construction is a mathematical alternative to a fixed-length plug-in
estimator. It can be expensive when $a_0/b_0$ is small. It also requires
independent draws of the conditional cost law. Products of consecutive
correlated token costs do not have the factorized expectation used in
the proof. Thus it does not supply an unbiased estimator for an arbitrary
stationary autoregressive response from a single observed trajectory.

A second-order training objective also needs the draft-side constant.
In the conditional i.i.d. model its target-side contribution
$\rho/C=\E_p\ell^2/(2C^2)$ has a direct plug-in estimator. The term
$\log H_q/C$ additionally needs $H_q$, obtainable from the known fixed
draft row or from a separate suitable draft-sampling model. In a general
autoregressive model, target-path logs alone need not identify $H_q$.
For instance let the target always emit token zero. Let both drafters
use $(1/2,1/2)$ until the first token one occurs. After that event one
drafter remains uniform and the other always uses $(1/4,3/4)$. All
target-path rows and costs are identical. Under draft sampling the event
occurs almost surely in finite time, so the two draft entropy rates are
$\log2$ and the strictly smaller binary entropy of $1/4$. Off-target
access or additional model assumptions are therefore required for that
second-order objective in this observation model.

\subsection{Deployment with a genuine second-order expansion}
\label{app:fp-deployment}

\begin{proposition}[The optimal budget and speed under fixed overhead]
\label{lem:fp-deployment-second-order}
Suppose a fixed acceptance curve on integer budgets satisfies
\[
 1+A(B)=a\log B+d+r(B),\qquad a>0,\qquad r(B)\longrightarrow0.
\]
Let the per-round cost be $c+\gamma B$ with fixed $c>0$, and define
\[
 S_\gamma(B)=\frac{1+A(B)}{c+\gamma B},\qquad
 z_\gamma=W\left(\frac c\gamma e^{d/a-1}\right),\qquad
 B_0(\gamma)=\frac c{\gamma z_\gamma}.
\]
Here $W(x)$ is the positive solution of $W(x)e^{W(x)}=x$. Then every
integer maximizer $B^*(\gamma)$ satisfies, as $\gamma\downarrow0$,
\begin{align}
 \frac{B^*(\gamma)}{B_0(\gamma)}&\longrightarrow1,\notag\\
 \max_{B\ge1}S_\gamma(B)&=\frac ac z_\gamma+o(1)\notag\\
 &=\frac ac\left[
 \log\frac1\gamma-\log\log\frac1\gamma+
 \log c+\frac da-1\right]+o(1).
 \label{app:fp-deployment-expanded}
\end{align}
The Lambert formula is the exact interior maximizer only for the
continuous logarithmic proxy with $r=0$. The result for the actual curve
is asymptotic and does not certify a finite-budget maximizer.
\end{proposition}

\begin{proof}
For the continuous proxy
$S^0_\gamma(B)=(a\log B+d)/(c+\gamma B)$, differentiating shows that its
unique positive stationary maximum satisfies
\[
 \frac c{\gamma B}=\log B+\frac da-1.
\]
For small $\gamma$ its solution is $B_0>1$. Substitution gives
$S^0_\gamma(B_0)=az_\gamma/c$. If $B=tB_0$, direct algebra gives the
exact loss from the proxy maximum,
\begin{equation}
 S^0_\gamma(B_0)-S^0_\gamma(tB_0)
 =\frac ac\frac{z_\gamma}{z_\gamma+t}
                    (t-1-\log t).
 \label{app:fp-deployment-proxy-gap}
\end{equation}
Rounding $B_0$ to an integer changes this value by $o(1)$.

For each fixed $\gamma>0$, the objective tends to zero as $B\to\infty$,
so an integer maximizer exists. The proxy value at the rounded $B_0$
diverges as $\gamma\downarrow0$, and the true value differs there by
$o(1)$. Thus any actual maximizing budgets tend to infinity. At those
budgets the difference between true and proxy values is at most
$|r(B)|/c=o(1)$. Comparing the actual maximum with the rounded proxy
maximum proves that the maximum values differ by $o(1)$.

Equation~\eqref{app:fp-deployment-proxy-gap} consequently tends to zero
at $t=B^*/B_0$. This forces $t\to1$. To see this, if $t\le z_\gamma$ the
factor $z_\gamma/(z_\gamma+t)$ is at least $1/2$, so
$t-1-\log t\to0$. If $t>z_\gamma\to\infty$, then
$t-1-\log t\ge t/2$ eventually, and the gap is at least
$az_\gamma/(4c)$, a contradiction. Finally, solving
$z_\gamma+\log z_\gamma=\log(c/\gamma)+d/a-1$ gives
$z_\gamma=\log(1/\gamma)-\log\log(1/\gamma)+\log c+d/a-1+o(1)$.
\end{proof}

For the response mixture in \eqref{app:fp-mixture-iid-expansion}, the
coefficients are
\[
 a=\E\frac1{C_\Omega},\qquad
 d=\E\frac{\log H_q(\Omega)+\rho_\Omega}{C_\Omega}.
\]
Thus the constant in the optimal speed uses a paired second-order
expectation. Markov initial-state corrections enter $d$ in the same way.

An $o(1)$ remainder controls the value and the relative budget as above.
It does not justify the stronger assertion
$c/(\gamma B^*)=z_\gamma+o(1)$. The proxy gap also gives a quantitative
alternative. Put
$\epsilon_\gamma=\sup_{B_0/2\le B\le2B_0}|r(B)|$, with the supremum over
integer budgets. Comparing with a nearest integer to $B_0$ and using
$t-1-\log t\ge(t-1)^2/8$ on $[1/2,2]$ yields
\[
 \left|\frac{B^*}{B_0}-1\right|
 =O\left(\sqrt{\epsilon_\gamma}+\frac1{B_0}\right).
\]
Consequently $r(B)=o((\log B)^{-2})$ is sufficient for
$c/(\gamma B^*)=z_\gamma+o(1)$ even without differentiability.
Another sufficient extra condition is a
differentiable extension with
\[
 B\log B\,r'(B)\longrightarrow0
\]
and a maximizing continuous budget in the interior. At such a budget,
writing $z=c/(\gamma B^*)$, the first-order condition is
\[
 z+\log z=\log(c/\gamma)+d/a-1+
          \frac{r(B^*)}{a}-\frac{z+1}{a}B^*r'(B^*).
\]
The relative-budget result gives $z\sim\log B^*$. The last two terms
therefore tend to zero, and the derivative of $z+\log z$ is at least one.
It follows that $z-z_\gamma=o(1)$. Without such local control, optimizing
a small but irregular remainder can shift the maximizing budget by
more than this finer scale.

For a concrete obstruction at the level of acceptance curves, take
$a=c=1$, $d=0$, $b_n=\exp(n^3)$ and $\delta_n=1/n$ for $n\ge32$.
Add to $\log B$ disjoint triangular bumps of height $2/n^2$, centered
at $b_n(1+\delta_n)$, with support
$[b_n(1+3\delta_n/4),b_n(1+5\delta_n/4)]$.
Their sum is an $o(1)$ remainder. Its slope on the $n$th support has
magnitude $8/(nb_n)$, so the resulting numerator is increasing for
large $B$. At $\gamma_n=1/[b_n(n^3-1)]$ the proxy optimum is $b_n$.
The bump center loses $(1+o(1))/(2n^2)$ in proxy value and gains
$(2+o(1))/n^2$ from the bump. A true maximizer must therefore lie on a
bump. The relative-budget conclusion places it on the $n$th bump for
all large $n$, so $B^*/b_n-1\ge3/(4n)$. Consequently
$1/(\gamma_nB^*)-(n^3-1)$ tends to minus infinity. Rounding budgets to
integers does not change these estimates. This is a counterexample to
an inference from an expansion alone, not a claim that a particular
priority tree has this acceptance curve.

All deployment claims above fix the acceptance curve and the distribution
of round-start contexts. If changing the budget changes that distribution,
or if serial drafting adds a budget-dependent overhead, these formulas
do not follow from the same offline curve. The option of emitting only
the target token can be retained. It does not alter the small-$\gamma$
asymptotics when the speculative optimum diverges.

\subsection{Attribution of the classical tools}
\label{app:fp-sources}

The first-passage tail sum and the finite-tree change of measure are
elementary identities. The renewal limits used here are classical.
\href{https://msp.org/pjm/1953/3-2/pjm-v3-n2-p03-s.pdf}{Blackwell (1953,
Theorem~1)} supplies the interval renewal theorem, extending his 1948
result. Wald's stopped-sum identity is due to
\href{https://doi.org/10.1214/aoms/1177731118}{Wald (1945)}, and the
uniform overshoot inequality is due to
\href{https://authors.library.caltech.edu/records/8eyxa-q6789}{Lorden
(1970)}. The short nonnegative-increment argument reproduced above is
from \href{https://doi.org/10.2307/1427260}{Carlsson and Nerman (1986)}.
The IID prefix count has the same renewal structure as the classical
Khodak and Tunstall code counts. See
\href{https://arxiv.org/pdf/0912.2174}{Janson (2012, Section~9 and
Appendix~A)}. The finite-state renewal input is
\href{https://www.uni-muenster.de/Stochastik/alsmeyer/Publikationen/MRTheorem1.pdf}{Alsmeyer
(1994, corrected 1998, Theorem~2.1)}.
These results are used as inputs, not claimed as new renewal or coding
theorems. The statements here specify their consequences and their
limits for the draft-tree, target-path, and response-mixture models.

\section{Experimental details}
\label{app:exp}

\paragraph{Scoring.} Responses are sampled from the target at $T=1$ and every response position is scored at $T\in\{0.3,0.6,1,1.5,2\}$ with full-vocabulary rows. When $\beta$ is selected from data it is selected on half of the prompts and evaluated on the other half.

\begin{figure*}[!htbp]
\centering
\includegraphics[width=\textwidth]{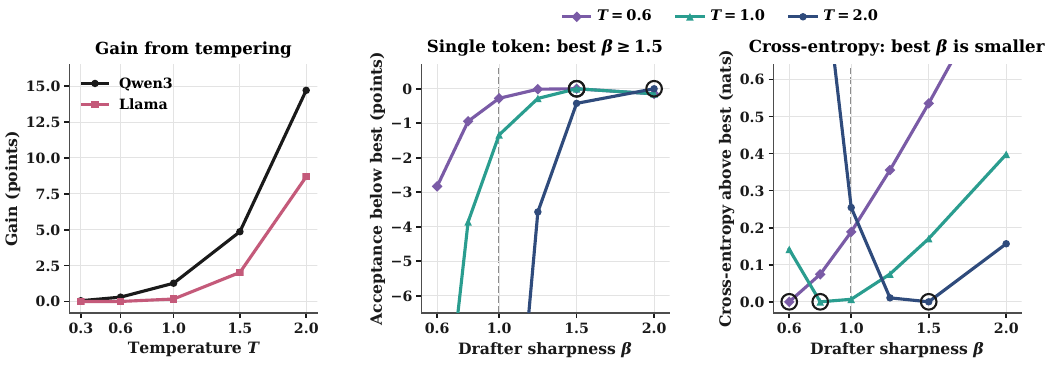}
\caption{\textbf{Tempering helps one token and hurts the cross-entropy.} Left: gain in single-token acceptance from the best $\beta$ over $\beta=1$, with $\beta$ chosen on half of the prompts and evaluated on the other half. Middle and right: single-token acceptance and the drafter's cross-entropy as functions of $\beta$ for Qwen3, with full-vocabulary rows at $348$ positions of the target's own text. Each curve is relative to its own optimum, marked by a circle, and the dashed line marks the untempered drafter $\beta=1$. Both vertical axes are cut near the optima, so points far from them lie outside the panels, at most $68$ points below and $2.6$ nats above.}
\label{fig:tempering}
\end{figure*}

\paragraph{Tempering at fixed positions.} Figure~\ref{fig:tempering} scores single-token acceptance and the drafter's cross-entropy at fixed positions of the target's text. Sharpening the drafter helps a single sampled token, and the gain grows with temperature in both families. For Qwen3 the gain rises from $0.05$ points at $T=0.3$ to $14.7$ points at $T=2$, and for Llama from zero to $8.7$ points. The Llama drafter is closer to its target, with KL $0.24$ at $T=1$ against $0.55$ for Qwen3. The cross-entropy is smallest at $\beta=0.6$, $0.8$ and $1.5$ for $T=0.6$, $1$ and $2$, with $0.6$ at the edge of the grid. Single-token acceptance is largest at $\beta=1.5$, $1.5$ and $2$.

\paragraph{Trees.} Roots are placed at several positions of each response. Accepted lengths of deterministic trees use \eqref{eq:coverage}. Restricting each node to its $32$ most likely children changes the mean coverage over the roots by at most $0.03\%$ at $T\le1$ and $0.96\%$ at $T=2$ for every budget up to $256$, while single trees can change more. Sampled children are drawn without replacement from $q_\beta$ and verified with recursive rejection, and their accepted lengths are exact expectations over the verifier.

\paragraph{Thresholds of real trees.} From $B=16$ to $256$ the threshold lies about $1.3$ nats below $\log B$ at $T=0.6$, $0.6$ below at $T=1$, and $1.1$ to $1.5$ above at $T=2$. The signs agree with the logarithm of the drafter's mean entropy at the roots, $-1.1$, $-0.4$ and $+1.3$, a comparison that Theorem~\ref{thm:fp}(iii) motivates. Across the $1645$ trees of Section~\ref{sec:exp-distill} the offset has correlation $0.93$ with the logarithm of the mean draft entropy of the tree's nodes, with fitted slope $0.90$.

\paragraph{Accepted length without verifying a tree.} Theorem~\ref{thm:fp}(i) turns a drafter's own thresholds and a sample of target text into an estimate of the accepted length. At each of the $329$ roots of Section~\ref{sec:exp-distill} we take the threshold $\theta_B$ of the drafter's tree, which needs the drafter only, and sample $16$ continuations of $160$ tokens from the target. The estimate is the mean number of positions $n$ at which the draft cost of the continuation up to $n$ is at most $\theta_B$. No continuation is still below the threshold at its last token. Table~\ref{tab:fp-estimate} compares the estimate with the coverage computed by evaluating the target on every node. At $B=64$ and $B=256$ the two agree within $0.14$ tokens for all five drafters and give the same order, with the original drafter last, where the pooled cross-entropy would place it second. With the common threshold $\log B$ in place of each drafter's own, the mean absolute error at $B=256$ rises from $0.05$ to $3.9$ tokens. This cruder estimate still orders the five drafters correctly at $B=256$, with reverse KL and the chain objective $0.04$ tokens apart, and swaps these two at $B=64$. At $B=8$ they agree within $0.33$ tokens, which does not separate the four distilled drafters, whose trees differ by at most $0.17$. At $B=1$ the accepted token is the boundary prefix itself, so the comparison is an equality test between two half-precision forward passes and the estimate is not usable. The same continuations give the chain value $J_8$ of \eqref{eq:chainobj} at these roots, the mean of $\sum_{d\le8}\prod_{t\le d}\min\{1,q(Y_t\mid Y_{<t})/p(Y_t\mid Y_{<t})\}$ over the sampled text. A sampled chain of eight accepts $3.74$, $4.27$, $4.33$, $4.34$ and $4.32$ tokens for the original, forward KL, total variation, reverse KL and chain drafters, so with eight nodes the three other objectives are ahead of forward KL on the chain and behind it on the tree.

\begin{table}[!htbp]
\centering
\caption{Qwen3 drafters at $T=1$ on $329$ roots. Tree is the coverage from evaluating the target on every node. Estimate uses the drafter's thresholds and sampled target text only.}
\label{tab:fp-estimate}
\small
\begin{tabular}{lcccccc}
\toprule
 & \multicolumn{2}{c}{$B=8$} & \multicolumn{2}{c}{$B=64$} & \multicolumn{2}{c}{$B=256$} \\
drafter & tree & estimate & tree & estimate & tree & estimate \\
\midrule
original & 3.950 & 3.932 & 10.719 & 10.654 & 14.044 & 14.142 \\
forward KL & 4.248 & 4.158 & 12.392 & 12.461 & 16.659 & 16.706 \\
total variation & 4.078 & 4.268 & 11.701 & 11.577 & 15.543 & 15.558 \\
reverse KL & 4.118 & 4.435 & 11.213 & 11.348 & 14.503 & 14.536 \\
chain $J_5$ & 4.095 & 4.425 & 11.436 & 11.366 & 14.914 & 14.965 \\
\bottomrule
\end{tabular}
\end{table}

\paragraph{Trees at fixed roots.} These results use Qwen3 roots at several positions of each response. In a chain or in a fixed tree with widths $(4,2,2,1,1)$, children sampled from the sharpened drafter $q_{1.5}$ help, with $+8.7\%$ on the chain at $T=1$ and $+20.1\%$ at $T=2$. Without sharpening they barely help, and on the chain at $T=2$ they lose $8.6\%$. The adaptive $q$-priority tree accepts two to three times more than any fixed shape, and sampling its last child changes the result by between $-2.9\%$ and $+3.6\%$. In a model tree with real (target, drafter) rows and an independent row at every node, the tree accepts $5.8$ tokens at $B=64$ against $9.3$ for real trees. Shuffling rows within each response raises the model value to $8.7$, and keeping the text order raises it to $10.8$. The cross-entropy of single responses ranges from $0.24$ to $1.37$ nats between the 10th and 90th percentiles. At $B=256$ and $T=1$ the draft cost is $0.24$ nats per accepted token and $3.9$ nats at the exit, and the tree's threshold averages $4.96$ nats, below $\log 256=5.55$. Trees rebuilt from $q_{0.8}$ and $q_{1.5}$ at the same roots agree at $B=1$, because tempering keeps the top token. The root cross-entropy is $0.839$, $0.846$ and $1.009$ nats for $\beta=0.8$, $1$ and $1.5$. The tree from $q_{1.5}$ falls behind by $2.3\%$ at $B=8$, $6.9\%$ at $B=64$ and $8.4\%$ at $B=256$, and the tree from $q_{0.8}$ is ahead by $0.4\%$ to $1.3\%$ from $B=4$ on.

\begin{figure*}[!htbp]
\centering
\includegraphics[width=\textwidth]{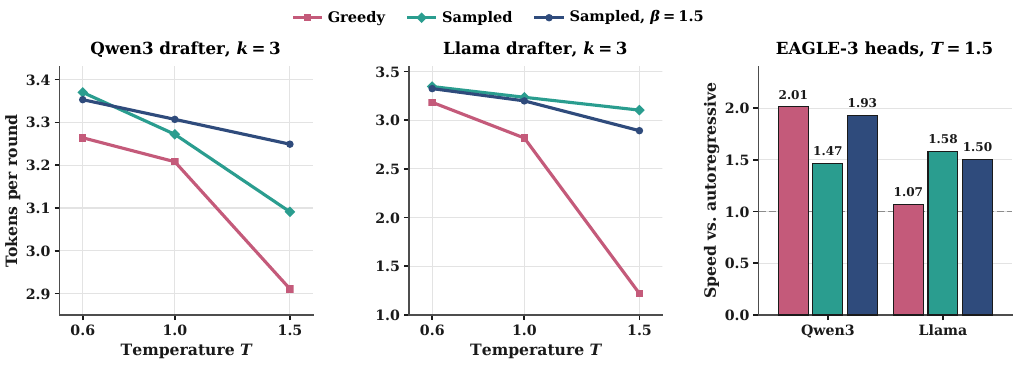}
\caption{\textbf{Sampled and sharpened drafts in vLLM.} Left and middle: tokens emitted per round with a separate draft model, the accepted draft tokens plus the target's token, for greedy drafting (the vLLM default), sampled drafting, and sampled drafting from $q_{1.5}$. Right: single-request speed of EAGLE-3 heads at $T=1.5$ relative to autoregressive decoding, with the same three drafting rules.}
\label{fig:vllm}
\end{figure*}

\paragraph{Serving.} The vLLM runs \citep{kwon2023vllm} use a separate draft model with greedy or sampled drafting and with standard or block rejection sampling. Speed is the single-request output rate relative to autoregressive decoding on the same prompt, averaged over $45$ prompts. With the Llama-3.2-1B draft model and three draft tokens at $T=1.5$, greedy drafting reaches $0.80$ times the speed of autoregressive decoding and sampled drafting $1.94$ times. With a separate draft model, sampled drafting emits more tokens per round than greedy drafting at every decoding temperature (Figure~\ref{fig:vllm}). EAGLE-3 heads accept fewer tokens per round than the separate draft models but run faster, because a drafting step costs far less. This is the regime of small $\delta$ in Corollary~\ref{cor:deploy}.

\paragraph{Distillation.} Training prompts come from the GSM8K training split and from Alpaca. Evaluation prompts are $500$ GSM8K test questions and Alpaca instructions that do not occur among the training prompts. The target samples $6000$ responses of up to $384$ tokens at $T=1$, and we store its top $64$ probabilities at every position together with the remaining mass. Each objective fine-tunes all drafter parameters for two epochs with learning rate $10^{-5}$ and batch size $8$. All four Qwen3 drafters raise single-token acceptance by about three points, and only forward KL lowers the cross-entropy, from $0.76$ to $0.67$ nats. The chain objective uses the unbiased estimator $\prod_{t\le d}\min\{1,q/p\}$ along target paths. It did not win on its own protocol, accepting $3.19$ tokens in a sampled chain of five, below the $3.24$ of total variation. Chains are scored on $400$ held-out responses with $103585$ tokens and full-vocabulary rows. Trees use $329$ root positions from $98$ responses to the first $100$ evaluation prompts, the same positions for every drafter. Shares of responses compare per-response means. In vLLM chains of three or five tokens the four distilled Qwen3 drafters differ by less than $0.08$ tokens per round. At the matched Qwen3 roots, total variation, reverse KL and the chain objective gain $3\%$ to $4\%$ over the original drafter at $B=8$ and $10.7\%$, $3.3\%$ and $6.2\%$ at $B=256$, against $18.6\%$ for forward KL. The lead of forward KL over total variation grows from $0.17$ accepted tokens at $B=8$ to $1.1$ at $B=256$. With eight draft nodes at these roots, the total-variation drafter minus the forward-KL drafter accepts $+0.060$ $[-0.021,+0.140]$ tokens on a sampled chain and $-0.170$ $[-0.261,-0.085]$ on a tree. At fixed positions a sampled chain of eight accepts $4.51$ tokens with total variation and $4.42$ with forward KL, ahead on $75\%$ of the responses, while with greedy drafting forward KL is ahead, $4.13$ to $4.10$.

\paragraph{Distillation on Llama.} Llama-3.2-1B is distilled on $6000$ responses of Llama-3.1-8B to the same training prompts and evaluated on the same held-out prompts. With the learning rate $10^{-5}$ used for Qwen3 every objective got worse during warm-up and was still recovering when training ended, so we chose between $3\times10^{-6}$ and $10^{-6}$ by the forward-KL loss on $100$ validation responses that are disjoint from the evaluation prompts. This selected $10^{-6}$, at which all four objectives improve on their own loss. Table~\ref{tab:llama-distill} reports the result. At $\beta=1$ total variation gives the best sampled chains, $4.76$ tokens against $4.64$ for forward KL, and forward KL the best trees, ahead of total variation by $2.9\%$ at $B=256$ on $90\%$ of the responses. Section~\ref{sec:exp-distill} compares the two after tempering. Forward KL lowers the cross-entropy from $0.850$ to $0.822$ nats and the other objectives leave it between $0.848$ and $0.872$. On trees forward KL is ahead of the original drafter by $3.5\%$ at $B=8$ and $4.9\%$ at $B=256$, and ahead of total variation and reverse KL at $B=256$ on $90\%$ and $95\%$ of the responses. The run at $10^{-5}$ gives the same ordering between forward KL and total variation, with forward KL ahead by $4.5\%$ on trees at $B=256$ and total variation ahead by $1.7\%$ on sampled chains, but there the chain objective ends below its starting value.

\begin{table}[!htbp]
\centering
\caption{Llama-3.2-1B distilled with four objectives at learning rate $10^{-6}$, $T=1$. Chains are expected accepted tokens of a chain of eight on $400$ held-out responses. Trees are coverage on $329$ root positions.}
\label{tab:llama-distill}
\small
\begin{tabular}{lcccccc}
\toprule
 & cross- & \multicolumn{2}{c}{chain, $k=8$} & \multicolumn{3}{c}{tree coverage} \\
drafter & entropy & random & greedy & $B=8$ & $B=64$ & $B=256$ \\
\midrule
original & 0.850 & 4.559 & 3.677 & 3.786 & 9.403 & 12.802 \\
forward KL & 0.822 & 4.637 & 3.734 & 3.919 & 9.794 & 13.428 \\
total variation & 0.848 & 4.761 & 3.737 & 3.883 & 9.580 & 13.047 \\
reverse KL & 0.872 & 4.738 & 3.736 & 3.837 & 9.314 & 12.718 \\
chain $J_5$ & 0.855 & 4.742 & 3.737 & 3.874 & 9.543 & 12.952 \\
\bottomrule
\end{tabular}
\end{table}

\paragraph{Chains over whole responses.} The chain values of Section~\ref{sec:exp-distill} weight every position with at least eight tokens left equally. In decoding a round starts right after the previous one ends, so positions enter with their probability of starting a round. For each held-out response we compute these probabilities exactly by dynamic programming over round starts. The conditional acceptance of each sampled target token $y$ is $\min\{1,q(y)/p(y)\}$, with both rows taken from the full-vocabulary log-softmax and not from the top-$64$ training labels. A rejection outputs the target's correction and the next round starts at the following position. A fully accepted chain adds the target's bonus token, and the last round is cut at the end of the response. Table~\ref{tab:chain-replay} reports three weightings. Weighting responses by their expected number of rounds alone lowers the forward-KL value on Qwen3 from $4.424$ to $3.690$, and weighting positions within a response by their probability of starting a round lowers it further to $3.454$. In the Qwen3 forward-KL replay, $75.2\%$ of the rounds after the first follow a rejection and $24.8\%$ follow a fully accepted chain. Table~\ref{tab:chain-replay} uses the stored drafter rows, computed in bfloat16 for Qwen3 and with a different batching for Llama. On these rows total variation needs $2.90\%$ fewer rounds than forward KL on Qwen3 and $2.28\%$ fewer on Llama. Section~\ref{sec:exp-distill} recomputes all rows in float32. The gaps are then $2.88\%$ $[2.49,3.26]$ and $2.24\%$ $[2.03,2.44]$, with paired bootstrap intervals from $20000$ resamples of responses.

\paragraph{Tempered chains.} For each drafter we choose $\beta$ from $\{0.6,0.7,0.8,0.9,1,1.1,1.2,1.35,1.5,1.75,2\}$ by the expected rounds of a sampled chain of eight on one half of the responses, split by prompt, and evaluate it on the other half. Both halves select the same $\beta$ for every drafter, $1.5$ for forward KL and $1.1$ for total variation on Qwen3 and $1.2$ and $1$ on Llama. On Qwen3 forward KL then needs $0.77\%$ fewer rounds than total variation, with a paired bootstrap interval of $[0.44\%,1.10\%]$ from $20000$ resamples of responses at the selected values of $\beta$. On Llama total variation needs $0.63\%$ fewer, with $[0.37\%,0.91\%]$. Tempering lowers the rounds of forward KL by $3.8\%$ on Qwen3 and $1.6\%$ on Llama, and those of total variation by at most $0.2\%$. Chains of three and five tokens select the same $\beta$.

\begin{table}[!htbp]
\centering
\caption{Sampled chains of eight at $T=1$ on $400$ held-out responses: accepted draft tokens per round under three weightings of the round start, and expected rounds per response. Uniform: every position with eight tokens left. Round starts: the same positions weighted by their probability of starting a round. Whole responses: all rounds, with the last round cut at the end of the response.}
\label{tab:chain-replay}
\small
\begin{tabular}{llcccc}
\toprule
 & & \multicolumn{3}{c}{accepted per round} & rounds per \\
family & drafter & uniform & round starts & whole responses & response \\
\midrule
Qwen3 & forward KL & 4.424 & 3.454 & 3.419 & 58.79 \\
Qwen3 & total variation & 4.513 & 3.590 & 3.552 & 57.09 \\
Llama & forward KL & 4.637 & 4.170 & 4.125 & 48.71 \\
Llama & total variation & 4.761 & 4.290 & 4.244 & 47.60 \\
\bottomrule
\end{tabular}
\end{table}

\paragraph{Trees over whole responses.} We replay each of the $400$ held-out Qwen3 responses round by round. Every round grows a $256$-node $q$-priority tree from the full prefix, follows the response through the tree, and emits the accepted tokens and the first token outside the tree. A round that reaches the end of the response inside the tree is cut there. Given the text the replay is deterministic and calls only the drafter. Trees are computed in float32 and match the node-by-node $q$-priority construction exactly on test contexts, while the matched-root trees of Table~\ref{tab:fp-estimate} use bfloat16. On ten responses at $\beta=1$ the two precisions give the same $291$ rounds in total. Table~\ref{tab:tree-replay} reports the result. In every group the tokens of the rounds add up to the response length, and their draft costs add up to the total draft cost of the responses within a relative $10^{-4}$. Forward KL needs $10.1\%$ fewer rounds than the original drafter, with a paired bootstrap interval of $[9.2\%,11.1\%]$ from $20000$ resamples of responses. The original drafter needs $1.1\%$ fewer rounds than total variation, with $[-0.05\%,2.2\%]$, and the chain objective and reverse KL are not separated, with $[-0.6\%,0.7\%]$. A proxy that weights the $329$ matched roots by an estimated number of rounds, $L_i/(1+\bar A_i)$ for response $i$ with $L_i$ the midpoint of its known length range and $\bar A_i$ the mean coverage of its roots, predicts about $10.0\%$ more tokens per call for forward KL and the same order of the five drafters at $B=256$. At this single budget the tokens per call are $1.24$ to $1.39$ times the first-order value $\log 256$ over the pooled cost, and one budget cannot test the limit. The replay counts target calls, not wall-clock time, and does not cover the fixed-width serving trees of SGLang. On all $400$ Llama responses, forward KL needs $3.5\%$ fewer rounds than the original drafter, with $[3.0\%,4.0\%]$, and $2.8\%$ fewer than total variation, with $[2.4\%,3.2\%]$, both at $\beta=1$. After tempering for trees the lead over total variation is $0.53\%$ $[-0.15,1.24]$ on the development responses (Section~\ref{sec:exp-distill}). The three Llama drafters follow the order of the pooled cross-entropy, $0.822$, $0.847$ and $0.849$ nats for forward KL, total variation and the original drafter.

\begin{table}[!htbp]
\centering
\caption{Consecutive replay of $256$-node $q$-priority trees over $400$ held-out responses per family at $T=1$ ($103585$ Qwen3 tokens and $99509$ Llama tokens). Tokens per call: output tokens per target call. Accepted: draft tokens accepted per round. Cost: mean draft cost of the response tokens in nats. Rounds: change in the number of rounds relative to the original drafter of the same family at $\beta=1$.}
\label{tab:tree-replay}
\small
\begin{tabular}{lcccccc}
\toprule
drafter & $\beta$ & tokens per call & accepted & cost & $\log 256/\text{cost}$ & rounds \\
\midrule
\multicolumn{7}{l}{\emph{Qwen3}} \\
original & 1.0 & 9.221 & 8.255 & 0.758 & 7.313 & -- \\
original & 0.8 & 9.388 & 8.422 & 0.752 & 7.378 & $-1.8\%$ \\
original & 1.5 & 8.200 & 7.229 & 0.911 & 6.087 & $+12.5\%$ \\
forward KL & 1.0 & 10.260 & 9.297 & 0.671 & 8.259 & $-10.1\%$ \\
total variation & 1.0 & 9.118 & 8.152 & 0.813 & 6.818 & $+1.1\%$ \\
reverse KL & 1.0 & 8.675 & 7.707 & 0.889 & 6.238 & $+6.3\%$ \\
chain $J_5$ & 1.0 & 8.682 & 7.714 & 0.869 & 6.383 & $+6.2\%$ \\
\midrule
\multicolumn{7}{l}{\emph{Llama}} \\
original & 1.0 & 8.548 & 7.580 & 0.849 & 6.535 & -- \\
forward KL & 1.0 & 8.856 & 7.889 & 0.822 & 6.746 & $-3.5\%$ \\
total variation & 1.0 & 8.608 & 7.640 & 0.847 & 6.544 & $-0.7\%$ \\
\bottomrule
\end{tabular}
\end{table}

\paragraph{Gemma.} Gemma-3-12B samples one response of up to $384$ tokens at $T=1$ to each of the $400$ held-out prompts, without top-$k$ or top-$p$ truncation, for $96836$ tokens. Its output layer has $64$ more rows than those of the drafters. These rows are image placeholders. The target puts at most $2.5\times10^{-8}$ of its mass on them, and no response contains them. The drafters are used as released, with no distillation. All Gemma models run with eager attention, because in float32 the SDPA kernel of PyTorch returned wrong logits for their head size of $256$ at some sequence lengths. On the Qwen3 and Llama drafters the two kernels agree to $6\times10^{-5}$ for lengths from $90$ to $600$. Tree replay passes explicit masks for the sliding-window layers of Gemma, and at $7$ positions and three values of $\beta$ per drafter the trees match full forward passes without a cache.

\paragraph{Tempering for chains and trees.} The comparison in Section~\ref{sec:exp-tempered} uses $100$ of the $400$ held-out responses, drawn once at random, with the same prompts in every family. Chains are scored as in Table~\ref{tab:chain-replay} and trees are replayed as in Table~\ref{tab:tree-replay}. The chain grid is $\{0.6,0.7,0.8,0.9,1,1.1,1.2,1.35,1.5,1.75,2\}$ for the development drafters, and Table~\ref{tab:temp-order} lists the tree values of $\beta$. Two groups of tree values were added after a first grid placed the tree optimum at its lower edge. For Gemma we added $\beta=0.4$ and $0.5$, and for the forward-KL and total-variation drafters of Qwen3 and the total-variation drafter of Llama we added $0.5$ to $0.7$. Before these additions the chain optimum was already above the tree optimum for every drafter. Chains of three and five tokens select the same $\beta$ as chains of eight. Section~\ref{sec:exp-rate} compares the order by tokens per call with the order by pooled cross-entropy over the $45$ tree groups of the three families. In $25$ of the $35$ exceptions one drafter is flattened to $\beta\le0.7$, and the flatter drafter emits more tokens per call than its pooled cross-entropy suggests.

\begin{table}[!htbp]
\centering
\caption{Best tempering for a sampled chain of eight and for a $256$-node tree at $T=1$, over $100$ held-out responses per drafter. Development drafters use one set of $100$ responses and new drafters (Section~\ref{sec:exp-new}) another. Chain grids are $0.6$ to $2$ for development drafters and $0.4$ to $1.75$ for new drafters. Tree values of $\beta$ are the replayed subsets of these grids, with ties going to the smaller $\beta$. The last column gives the share of $20000$ resamples of the responses with the chain optimum above the tree optimum.}
\label{tab:temp-order}
\small
\begin{tabular}{lllcccc}
\toprule
family & drafter & responses & tree $\beta$ grid & best chain $\beta$ & best tree $\beta$ & chain above tree \\
\midrule
Qwen3 & original 0.6B & development & 0.6, 0.8, 1, 1.2, 1.5 & 1.75 & 0.8 & $100\%$ \\
Qwen3 & forward KL & development & 0.6, 0.7, 0.8, 1, 1.2, 1.5 & 1.5 & 0.8 & $100\%$ \\
Qwen3 & total variation & development & 0.5, 0.6, 0.7, 0.8, 1, 1.2 & 1.1 & 0.6 & $100\%$ \\
Llama & original 1B & development & 0.6, 0.8, 1, 1.2, 1.5 & 1.1 & 0.8 & $100\%$ \\
Llama & forward KL & development & 0.8, 1, 1.2, 1.5 & 1.2 & 1 & $100\%$ \\
Llama & total variation & development & 0.6, 0.7, 0.8, 1, 1.2 & 1 & 0.8 & $100\%$ \\
Gemma & 1B & development & 0.4, 0.5, 0.6, 0.8, 1, 1.2, 1.5 & 1 & 0.5 & $100\%$ \\
Gemma & 270M & development & 0.4, 0.5, 0.6, 0.8, 1, 1.2, 1.5 & 1.35 & 0.6 & $100\%$ \\
Qwen3 & Qwen3-1.7B & new & 0.5 to 1 & 0.9 & 0.5 & $100\%$ \\
Qwen3 & Qwen3-4B & new & 0.5, 0.6, 0.7, 0.8, 1 & 0.8 & 0.6 & $100\%$ \\
Gemma & Gemma-3-4B & new & 0.5 to 1 & 0.9 & 0.5 & $100\%$ \\
Llama & reverse KL & new & 0.6 to 1 & 1 & 0.7 & $100\%$ \\
Llama & Llama-3.2-3B & new & 0.7 to 1 & 1 & 0.8 & $98.0\%$ \\
\bottomrule
\end{tabular}
\end{table}

In the resamples for Llama-3.2-3B the two optima are equal in the other $2.0\%$, and the order never reverses for any drafter. Its tree optimum is $0.8$ and $0.9$ with equal rounds.

\paragraph{Selection rules for the tree's sharpness.}
\label{app:rules}
Both rules use the drafter rows on calibration responses and no tree. With $C_\beta$ the mean draft cost $-\log q_\beta$ of the calibration text, $m_{2,\beta}$ its mean square and $\bar H_\beta$ the mean drafter entropy over the same positions, the cross-entropy rule takes the $\beta$ with the smallest $C_\beta$. The second-order rule takes the $\beta$ with the largest $[\log 256+\log\bar H_\beta+m_{2,\beta}/(2C_\beta)]/C_\beta$, the value of \eqref{eq:fpsecond} with $B=256$. Ties go to the $\beta$ closer to $1$ and then to the smaller one. The entropy is computed exactly from the logits. Table~\ref{tab:rules} compares the rules on the eight development drafters. We draw ten of the $100$ responses $10000$ times, choose $\beta$ on them, and measure the extra total tree rounds of the choice on the other $90$ responses against the best replayed $\beta$ there. The theory fixes the entropy term only for a constant row, and with the mean of $\log H$ in place of $\log\bar H$ the mean regret rises to $3.10\%$. A full replay on calibration responses costs a tree at every round. On the same draws with $70$ test responses, the second-order rule has mean regret $0.144\%$, $0.140\%$ and $0.137\%$ with $10$, $20$ and $30$ calibration responses, against $0.193\%$, $0.112\%$ and $0.081\%$ for a full replay. The rule beats a replay of ten responses and is overtaken by a replay of twenty.

\begin{table}[!htbp]
\centering
\caption{Regret of the tree's $\beta$ chosen from ten calibration responses: extra tree rounds on the other $90$ responses against the best replayed $\beta$, in percent, mean over $10000$ draws. The tree values of $\beta$ are those replayed before the test of Section~\ref{sec:exp-new}, three fewer for the distilled drafters than in Table~\ref{tab:temp-order}.}
\label{tab:rules}
\small
\begin{tabular}{llcccccc}
\toprule
family & drafter & $\beta=1$ & fixed $0.8$ & cross-entropy & second order & second order, mean $\log H$ & replay of ten \\
\midrule
Qwen3 & original & 1.26 & 0.00 & 0.11 & 0.00 & 7.75 & 0.29 \\
Qwen3 & forward KL & 0.19 & 0.00 & 0.19 & 0.08 & 0.00 & 0.15 \\
Qwen3 & total variation & 7.27 & 0.00 & 0.00 & 0.00 & 0.00 & 0.00 \\
Llama & original & 1.83 & 0.00 & 1.76 & 0.62 & 6.32 & 0.28 \\
Llama & forward KL & 0.00 & 0.71 & 0.00 & 0.00 & 0.71 & 0.24 \\
Llama & total variation & 2.75 & 0.00 & 0.13 & 0.01 & 0.00 & 0.13 \\
Gemma & 1B & 17.08 & 8.11 & 0.73 & 0.40 & 7.30 & 0.38 \\
Gemma & 270M & 13.31 & 4.47 & 0.72 & 0.02 & 2.74 & 0.07 \\
\midrule
 & mean & 5.46 & 1.66 & 0.46 & 0.14 & 3.10 & 0.19 \\
\bottomrule
\end{tabular}
\end{table}

\paragraph{Sharpness for new drafters.}
\label{app:blind}
The candidate pool has eight drafters with the tokenizer of their target: the reverse-KL and $J_5$ drafters of Qwen3 and of Llama, Qwen3-1.7B and Qwen3-4B for Qwen3-8B, Llama-3.2-3B-Instruct for Llama-3.1-8B-Instruct and Gemma-3-4B for Gemma-3-12B, the last four as released. The $300$ held-out prompts outside the development responses are split once with a fixed seed into $100$ test responses and a random order of the other $200$. The first ten responses of this order are the calibration set, and the first $30$ give a second set of predictions not used here. On the calibration responses we computed every rule's $\beta$ and wrote all choices into a file before any tempered tree was replayed on these drafters. Older stored statistics of the reverse-KL and $J_5$ drafters of Qwen3 at several values of $\beta$ were not opened before that point. The two tree rules choose the same $\beta$ for six of the eight drafters. Tree replays were planned for the two drafters with different choices, Llama reverse KL and Llama-3.2-3B, with a replay of the full grid on the calibration responses as a further reference. This reference chose a $\beta$ inside the replayed set for both. The cross comparison of Table~\ref{tab:cross} on the three larger Qwen3 and Gemma drafters was chosen after the chain results were seen, and the other three candidates were tested on chains only. On Gemma-3-4B the selected $0.6$ needs $2.1\%$ more target calls than $0.5$, and no lower value was replayed. On Llama-3.2-3B the tree saves $0.5\%$ against the chain choice, and the interval includes zero (Table~\ref{tab:cross}). On the two Llama drafters the two rules are not separated, with the second-order choice ahead by $0.14\%$ $[-0.56,0.84]$ and $0.00\%$ $[-0.59,0.55]$ of the tree rounds. Gemma-3-4B was replayed with eager attention. Before its replays the layered trees matched a node-by-node construction at $18$ contexts and passed the certificate without a cache at $28$ pairs of context and $\beta$. Its test contexts are at most $517$ tokens long, below its sliding window of $1024$.

\begin{table}[!htbp]
\centering
\caption{Chains on the $100$ test responses for the eight new drafters. Choice: $\beta$ chosen from ten calibration responses by the expected rounds of the chain. For every drafter it equals the choice by single-token acceptance and the best grid $\beta$ on the test responses. Saved: fewer rounds at the choice than at the fixed setting $\beta=1.2$ and than at $\beta=1$, with $95\%$ intervals from $20000$ resamples of prompts. Predicted: saving against $\beta=1$ on the calibration responses.}
\label{tab:blind-chain}
\small
\begin{tabular}{llccccc}
\toprule
family & drafter & choice & saved vs $1.2$ & saved vs $1$ & predicted vs $1$ \\
\midrule
Qwen3 & reverse KL & 1 & $0.37\%$ $[0.10,0.63]$ & -- & $0.00\%$ \\
Qwen3 & $J_5$ & 1.1 & $0.16\%$ $[0.04,0.28]$ & $0.03\%$ $[-0.10,0.16]$ & $0.22\%$ \\
Qwen3 & Qwen3-1.7B & 0.9 & $0.92\%$ $[0.50,1.34]$ & $0.17\%$ $[0.00,0.33]$ & $0.35\%$ \\
Qwen3 & Qwen3-4B & 0.8 & $2.34\%$ $[1.70,2.97]$ & $0.81\%$ $[0.47,1.16]$ & $1.24\%$ \\
Llama & reverse KL & 1 & $2.11\%$ $[1.58,2.68]$ & -- & $0.00\%$ \\
Llama & $J_5$ & 1 & $1.44\%$ $[0.88,2.06]$ & -- & $0.00\%$ \\
Llama & Llama-3.2-3B & 1 & $1.30\%$ $[0.82,1.88]$ & -- & $0.00\%$ \\
Gemma & Gemma-3-4B & 0.9 & $1.35\%$ $[1.04,1.68]$ & $0.31\%$ $[0.18,0.45]$ & $0.38\%$ \\
\bottomrule
\end{tabular}
\end{table}

\begin{table}[!htbp]
\centering
\caption{Cross comparison on the $100$ test responses. Fewer rounds at the first $\beta$ than at the second, in percent, with $95\%$ intervals from $20000$ resamples of prompts. For the two Llama drafters both tree rules are shown. A dash marks a comparison that is the same as another one in its row.}
\label{tab:cross}
\small
\setlength{\tabcolsep}{4pt}
\begin{tabular}{lcccccc}
\toprule
 & chain & tree & \multicolumn{3}{c}{tree at the tree $\beta$ against} & chain at the chain $\beta$ \\
\cmidrule(lr){4-6}
drafter & $\beta$ & $\beta$ & chain $\beta$ & $\beta=0.8$ & $\beta=1$ & against the tree $\beta$ \\
\midrule
Qwen3-1.7B & 0.9 & 0.6 & $9.41$ $[8.29,10.50]$ & $6.18$ $[5.06,7.31]$ & $12.34$ $[11.15,13.51]$ & $3.83$ $[2.98,4.72]$ \\
Qwen3-4B & 0.8 & 0.6 & $4.05$ $[2.59,5.48]$ & -- & $10.37$ $[8.56,12.08]$ & $3.33$ $[2.70,3.96]$ \\
Gemma-3-4B & 0.9 & 0.6 & $10.43$ $[9.01,11.92]$ & $7.23$ $[6.08,8.49]$ & $13.81$ $[12.31,15.41]$ & $3.94$ $[2.94,4.90]$ \\
Llama reverse KL & 1 & 0.7 & $3.67$ $[2.56,4.86]$ & $0.14$ $[-0.55,0.84]$ & -- & $9.06$ $[7.60,10.52]$ \\
 & 1 & 0.8 & $3.53$ $[2.59,4.59]$ & -- & -- & $2.62$ $[1.95,3.29]$ \\
Llama-3.2-3B & 1 & 0.8 & $0.51$ $[-0.26,1.27]$ & -- & -- & $5.86$ $[4.88,6.86]$ \\
 & 1 & 0.9 & $0.51$ $[-0.07,1.13]$ & $0.00$ $[-0.55,0.58]$ & -- & $1.41$ $[1.08,1.76]$ \\
\bottomrule
\end{tabular}
\end{table}

\begin{figure*}[!htbp]
\centering
\includegraphics[width=\textwidth]{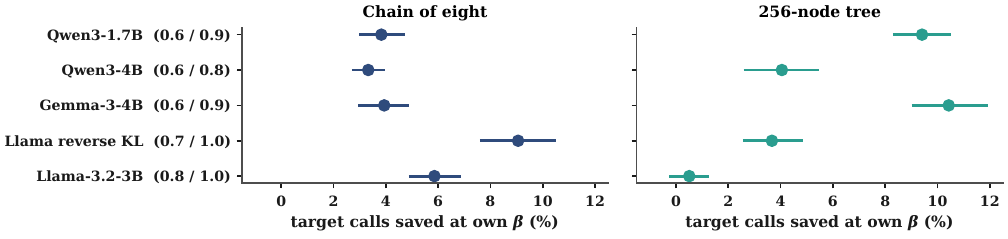}
\caption{\textbf{Sharpness chosen from ten responses, tested on $100$ held-out responses.} Target calls saved by each protocol's own $\beta$ over the other protocol's $\beta$, with $95\%$ intervals from $20000$ resamples of prompts. The labels give the tree and chain $\beta$. For the two Llama drafters the tree's $\beta$ is the choice of the second-order rule.}
\label{fig:blind}
\end{figure*}

\paragraph{Reusing a calibration.}
\label{app:reuse}
The test of Section~\ref{sec:exp-reuse} uses the original Qwen3-0.6B and Llama-3.2-1B drafters at $T=1$ and the grid $\{0.5,0.6,0.7,0.8,0.9,1,1.1,1.2,1.35,1.5,1.75\}$ for every protocol. It uses three disjoint sets of responses with the same prompts in both families: the $100$ development responses, $30$ calibration responses and the $100$ test responses of Section~\ref{sec:exp-new}. The eight-node tree uses the same construction and tie order as the $256$-node tree, and at eight nodes the layered construction matched the node-by-node construction at $8$ contexts and three values of $\beta$ per drafter. A development check on the development responses came first. There the tree value $0.8$ needs $0.00\%$ and $0.02\%$ more target calls on eight-node trees than the best $\beta$, and $12.6\%$ and $9.3\%$ more on chains than the chain's best $\beta$, for Qwen3 and Llama. On the calibration responses we replayed both trees and scored the chain over the full grid, and chose four values per family with ties going to the $\beta$ closer to $1$ and then to the smaller one (Table~\ref{tab:reuse-choice}). The choices and the criteria were written to a file at 17:03 UTC on 29 November 2026, before any test response was replayed, with md5 checksum \texttt{cbcec0ce3cf9b087d3c7952bd5b3434b}. Earlier $256$-node replays of the test responses existed for Qwen3 at $\beta=0.8$, $1$ and $1.5$ and for Llama at $\beta=1$, and their values were not read before that point.

\begin{figure}[!htbp]
\centering
\includegraphics[width=\textwidth]{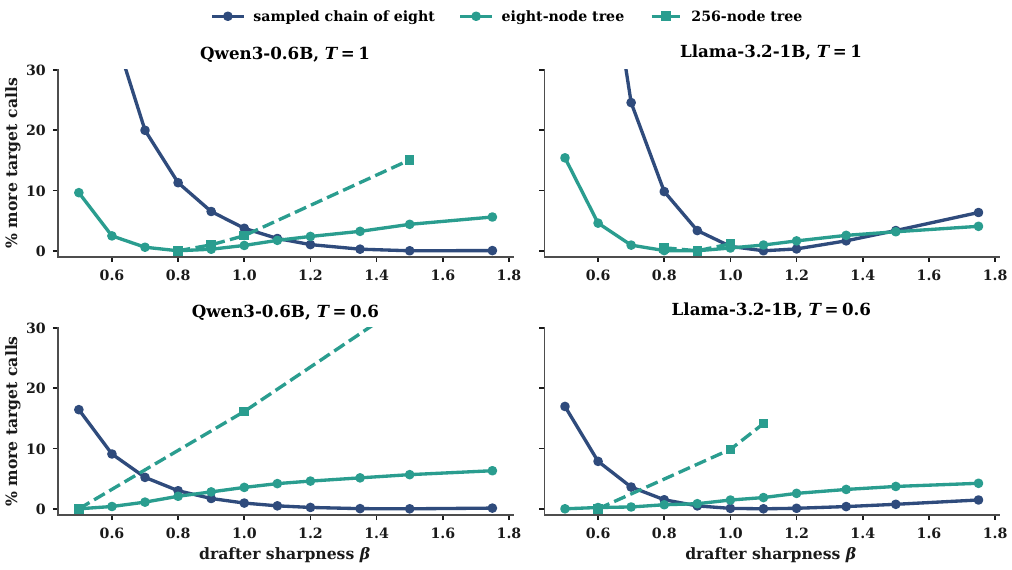}
\caption{Target calls on the $100$ test responses relative to the minimum of each curve, at $T=1$ (top) and $T=0.6$ (bottom). The $256$-node tree is shown at its replayed values of $\beta$. The axis is cut at $30\%$, and Tables~\ref{tab:reuse-t100} and~\ref{tab:t06-t100} give every value.}
\label{fig:reuse-curves}
\end{figure}

The chain uses the teacher-forced $\log q_\beta$ stored with the eight-node replays. On the development responses these values agree with the float32 rows of Section~\ref{sec:exp-tempered} within $1.1\times10^{-4}$, and the expected target calls agree within a relative $10^{-7}$. Intervals come from $20000$ resamples of prompts shared by both families, all values of $\beta$ and all three settings. For the eight-node tree the best grid point is chosen again in every resample, so the upper bound includes the selection of the best $\beta$. Table~\ref{tab:reuse-t100} and Figure~\ref{fig:reuse-curves} give the test curves. On eight-node trees the large tree's $\beta$ needs $0.26\%$ and $0.00\%$ more target calls than the best $\beta$, with one-sided $95\%$ upper bounds $0.68\%$ and $0.30\%$. On chains it needs $6.51\%$ $[5.49,7.57]$ and $3.36\%$ $[2.83,3.87]$ more than $\beta_{\mathrm{chain}}$, and $4.94\%$ $[4.30,5.58]$ on average. Against the shared $\beta_S$, separate values of $\beta$ for the two trees save $-0.31\%$ $[-0.52,-0.09]$ on Qwen3 and $0.16\%$ $[-0.07,0.39]$ on Llama, $-0.07\%$ $[-0.23,0.09]$ on average. Neither family has both $R_8(\beta_8)<R_8(\beta_{256})$ and $R_{256}(\beta_{256})<R_{256}(\beta_8)$ on the test responses. In every replayed response of this test the tokens of the rounds add up to the response length, and their draft costs add up to the teacher-forced cost within a relative $4\times10^{-5}$.

\begin{table}[!htbp]
\centering
\caption{Values of $\beta$ chosen on the $30$ calibration responses by the total target calls of the $256$-node tree ($\beta_{256}$), the sampled chain of eight ($\beta_{\mathrm{chain}}$), the eight-node tree ($\beta_8$) and the sum of both trees ($\beta_S$). For Qwen3 the $256$-node tree ties at $0.8$ and $0.9$, and the tie rule picks $0.9$.}
\label{tab:reuse-choice}
\small
\begin{tabular}{lcccc}
\toprule
drafter & $\beta_{256}$ & $\beta_{\mathrm{chain}}$ & $\beta_8$ & $\beta_S$ \\
\midrule
Qwen3-0.6B & 0.9 & 1.5 & 0.8 & 0.8 \\
Llama-3.2-1B & 0.9 & 1.1 & 0.8 & 0.8 \\
\bottomrule
\end{tabular}
\end{table}

\begin{table}[!htbp]
\centering
\caption{Total target calls on the $100$ test responses: eight-node trees ($R_8$), sampled chains of eight ($C_8$, expected calls) and $256$-node trees ($R_{256}$) at the replayed values of $\beta$. The $256$-node values at $1$ and $1.5$ for Qwen3 and at $1$ for Llama come from the earlier replays and were read after the choices were fixed.}
\label{tab:reuse-t100}
\small
\begin{tabular}{lcccccc}
\toprule
 & \multicolumn{3}{c}{Qwen3-0.6B} & \multicolumn{3}{c}{Llama-3.2-1B} \\
\cmidrule(lr){2-4}\cmidrule(lr){5-7}
$\beta$ & $R_8$ & $C_8$ & $R_{256}$ & $R_8$ & $C_8$ & $R_{256}$ \\
\midrule
0.5 & 5951 & 9944.9 & -- & 6769 & 11968.2 & -- \\
0.6 & 5562 & 7690.7 & -- & 6134 & 7717.2 & -- \\
0.7 & 5460 & 6718.6 & -- & 5920 & 6011.2 & -- \\
0.8 & 5428 & 6232.1 & 2435 & 5867 & 5299.3 & 2801 \\
0.9 & 5442 & 5964.6 & 2459 & 5865 & 4987.5 & 2787 \\
1 & 5476 & 5808.6 & 2496 & 5892 & 4860.8 & 2819 \\
1.1 & 5522 & 5714.0 & -- & 5921 & 4825.5 & -- \\
1.2 & 5557 & 5657.3 & -- & 5961 & 4840.4 & -- \\
1.35 & 5603 & 5614.8 & -- & 6015 & 4905.1 & -- \\
1.5 & 5666 & 5599.9 & 2802 & 6050 & 4987.5 & -- \\
1.75 & 5732 & 5601.8 & -- & 6103 & 5131.7 & -- \\
\bottomrule
\end{tabular}
\end{table}

\paragraph{One shared sharpness.}
\label{app:shared}
This post hoc comparison asks how much separate values of $\beta$ for the two protocols save over one $\beta$ shared by both. For each drafter with tree replays we take the chain at its best $\beta$, the tree at its best replayed $\beta$, and the shared $\beta$ that minimizes the sum of chain and tree target calls among the values of $\beta$ scored for both protocols. The development drafters use the development responses and the new drafters the test responses. Every choice is made on the scored responses, so the savings favor the separate choice. Table~\ref{tab:shared} lists the result. On the three larger Qwen3 and Gemma drafters the tree at its best $\beta$ saves $2.0\%$ to $5.4\%$ against the shared $\beta$ and $10.4\%$ to $15.6\%$ against the untempered drafter.

\begin{table}[!htbp]
\centering
\caption{Separate against shared $\beta$, post hoc. Chain and tree: best $\beta$ of each protocol. Shared: $\beta$ with the fewest chain plus tree target calls among the values scored for both. Saved: fewer target calls at the separate values than at the shared one, for the chain, the tree and their sum.}
\label{tab:shared}
\small
\begin{tabular}{llcccccc}
\toprule
family & drafter & chain & tree & shared & saved, chain & saved, tree & saved, sum \\
\midrule
Qwen3 & original & 1.75 & 0.8 & 1.2 & $1.42\%$ & $5.60\%$ & $2.76\%$ \\
Qwen3 & forward KL & 1.5 & 0.8 & 1.2 & $0.96\%$ & $3.65\%$ & $1.81\%$ \\
Qwen3 & total variation & 1.1 & 0.6 & 0.8 & $2.25\%$ & $2.24\%$ & $2.25\%$ \\
Llama & original & 1.1 & 0.8 & 1 & $0.61\%$ & $1.80\%$ & $1.05\%$ \\
Llama & forward KL & 1.2 & 1 & 1.2 & $0.00\%$ & $2.35\%$ & $0.87\%$ \\
Llama & total variation & 1 & 0.8 & 1 & $0.00\%$ & $2.67\%$ & $1.00\%$ \\
Gemma & 1B & 1 & 0.5 & 0.8 & $0.70\%$ & $7.50\%$ & $2.97\%$ \\
Gemma & 270M & 1.35 & 0.6 & 0.8 & $3.93\%$ & $4.28\%$ & $4.04\%$ \\
\midrule
Qwen3 & Qwen3-1.7B & 0.9 & 0.5 & 0.7 & $1.20\%$ & $3.58\%$ & $1.93\%$ \\
Qwen3 & Qwen3-4B & 0.8 & 0.6 & 0.7 & $0.72\%$ & $1.95\%$ & $1.08\%$ \\
Gemma & Gemma-3-4B & 0.9 & 0.5 & 0.7 & $1.07\%$ & $5.43\%$ & $2.46\%$ \\
Llama & Llama-3.2-3B & 1 & 0.9 & 1 & $0.00\%$ & $0.51\%$ & $0.19\%$ \\
Llama & reverse KL & 1 & 0.7 & 0.9 & $0.23\%$ & $1.71\%$ & $0.78\%$ \\
\bottomrule
\end{tabular}
\end{table}

\paragraph{Reuse at decoding temperature 0.6.}
\label{app:reuse-t06}
The test of Section~\ref{sec:exp-reuse} was repeated at $T=0.6$ with the same drafters, grid, prompts, criteria and statistics. The target row and the drafter row are both taken at $T=0.6$ and $q_\beta\propto q_T^\beta$, so $\beta=1$ is the untempered drafter at the target's temperature. The targets sampled new responses to the same $400$ held-out prompts with the script, chat template, length limit, precision and seed of the responses at $T=1$, and only the temperature changed. The mean response length is $258.5$ tokens for Qwen3 and $242.4$ for Llama, against $259.0$ and $248.8$ at $T=1$. These runs used a second machine with the same GPU type and the same PyTorch 2.8.0 and Transformers 5.23.0, with the four public models downloaded again. At $T=1$ the new targets reproduce the stored log-probabilities of three responses per family exactly, and replays of four stored tree configurations on two responses each reproduce the stored rounds and draft costs exactly. At $T=0.6$ the layered trees matched the node-by-node construction at $B=8$ and $B=256$ at four contexts and three values of $\beta$ per drafter.

The choices on the $30$ calibration responses (Table~\ref{tab:t06-k30}) were written to a file at 06:36 UTC on 30 November 2026, before any test response was replayed at $T=0.6$, with md5 checksum \texttt{f5400cf5cafc72288c6253cb8c278cb0}. On the test responses the $256$-node tree was replayed at the distinct values among $\beta_8$, $\beta_{256}$, $\beta_S$, $\beta_{\mathrm{chain}}$ and $1$. Table~\ref{tab:t06-t100} and Figure~\ref{fig:reuse-curves} give the test curves, Table~\ref{tab:t06-stats} the comparisons, and Table~\ref{tab:t06-vs-t1} sets them beside the results at $T=1$. For Qwen3 both trees choose $0.5$, the lowest value of the grid, on the calibration responses, and the eight-node tree is also best at $0.5$ on the test responses. The best tree sharpness of Qwen3 at $T=0.6$ may therefore lie below the grid. In every replayed response the tokens of the rounds add up to the response length, and their draft costs add up to the teacher-forced cost within a relative $10^{-4}$. Every acceptance probability rebuilt from a fresh drafter pass and the stored $\log p_T$ lies in $[0,1]$ and equals the one used by the chain computation.

\begin{table}[!htbp]
\centering
\caption{Total target calls on the $30$ calibration responses at $T=0.6$, with the chosen values. Qwen3: $\beta_{256}=\beta_8=\beta_S=0.5$ and $\beta_{\mathrm{chain}}=1.5$. Llama: $\beta_{256}=\beta_8=\beta_S=0.6$ and $\beta_{\mathrm{chain}}=1.1$.}
\label{tab:t06-k30}
\small
\begin{tabular}{lcccccc}
\toprule
 & \multicolumn{3}{c}{Qwen3-0.6B} & \multicolumn{3}{c}{Llama-3.2-1B} \\
\cmidrule(lr){2-4}\cmidrule(lr){5-7}
$\beta$ & $R_{256}$ & $R_8$ & $C_8$ & $R_{256}$ & $R_8$ & $C_8$ \\
\midrule
0.5 & 957 & 2052 & 2586.1 & 682 & 1608 & 1834.1 \\
0.6 & 961 & 2054 & 2409.9 & 662 & 1604 & 1677.6 \\
0.7 & 997 & 2074 & 2318.0 & 663 & 1605 & 1605.9 \\
0.8 & 1025 & 2110 & 2267.2 & 675 & 1612 & 1569.3 \\
0.9 & 1072 & 2141 & 2238.1 & 701 & 1626 & 1551.2 \\
1 & 1120 & 2161 & 2221.1 & 717 & 1639 & 1542.9 \\
1.1 & 1170 & 2181 & 2211.7 & 749 & 1644 & 1540.1 \\
1.2 & 1209 & 2195 & 2206.5 & 773 & 1645 & 1541.4 \\
1.35 & 1251 & 2210 & 2203.6 & 802 & 1652 & 1547.1 \\
1.5 & 1304 & 2226 & 2203.4 & 840 & 1663 & 1555.4 \\
1.75 & 1386 & 2244 & 2206.9 & 891 & 1669 & 1568.3 \\
\bottomrule
\end{tabular}
\end{table}

\begin{table}[!htbp]
\centering
\caption{Total target calls on the $100$ test responses at $T=0.6$. The $256$-node tree is replayed at the chosen values and at $\beta=1$.}
\label{tab:t06-t100}
\small
\begin{tabular}{lcccccc}
\toprule
 & \multicolumn{3}{c}{Qwen3-0.6B} & \multicolumn{3}{c}{Llama-3.2-1B} \\
\cmidrule(lr){2-4}\cmidrule(lr){5-7}
$\beta$ & $R_8$ & $C_8$ & $R_{256}$ & $R_8$ & $C_8$ & $R_{256}$ \\
\midrule
0.5 & 5243 & 6455.3 & 2274 & 4612 & 5209.3 & -- \\
0.6 & 5263 & 6047.8 & -- & 4622 & 4803.9 & 1806 \\
0.7 & 5301 & 5832.8 & -- & 4626 & 4614.1 & -- \\
0.8 & 5352 & 5710.1 & -- & 4643 & 4520.3 & -- \\
0.9 & 5390 & 5638.6 & -- & 4651 & 4474.9 & -- \\
1 & 5429 & 5596.6 & 2641 & 4679 & 4456.5 & 1984 \\
1.1 & 5462 & 5571.1 & -- & 4698 & 4453.4 & 2061 \\
1.2 & 5484 & 5556.3 & -- & 4730 & 4457.2 & -- \\
1.35 & 5512 & 5545.4 & -- & 4760 & 4469.8 & -- \\
1.5 & 5540 & 5543.8 & 3060 & 4783 & 4486.6 & -- \\
1.75 & 5574 & 5550.2 & -- & 4807 & 4518.5 & -- \\
\bottomrule
\end{tabular}
\end{table}

\begin{table}[!htbp]
\centering
\caption{Comparisons on the $100$ test responses at $T=0.6$, in percent of target calls, with $95\%$ intervals from $20000$ resamples of prompts shared by both families. The upper bound of the eight-node tree is one-sided and takes the best grid point again in every resample. Averaged over the two families, the chain needs $12.16\%$ $[11.18,13.07]$ more target calls at $\beta_{256}$ than at $\beta_{\mathrm{chain}}$.}
\label{tab:t06-stats}
\small
\begin{tabular}{lcc}
\toprule
 & Qwen3-0.6B & Llama-3.2-1B \\
\midrule
eight-node tree at $\beta_{256}$, extra calls over the best $\beta$ & $0.00$ & $0.22$ \\
\quad one-sided $95\%$ upper bound & $0.00$ & $0.70$ \\
chain at $\beta_{256}$, extra calls over $\beta_{\mathrm{chain}}$ & $16.44$ $[14.86,17.93]$ & $7.87$ $[7.08,8.65]$ \\
separate $\beta$ for the two trees, saving over $\beta_S$ & $0.00$ & $0.00$ \\
$256$-node tree at $\beta_{256}$, fewer calls than at $\beta_{\mathrm{chain}}$ & $25.69$ $[24.42,26.92]$ & $12.37$ $[11.01,13.69]$ \\
chain at $\beta_{\mathrm{chain}}$, fewer calls than at $\beta_{256}$ & $14.12$ $[12.94,15.20]$ & $7.30$ $[6.61,7.96]$ \\
$256$-node tree at $\beta_{256}$, fewer calls than at $\beta=1$ & $13.90$ $[12.80,14.96]$ & $8.97$ $[7.57,10.35]$ \\
chain at $\beta_{\mathrm{chain}}$, fewer calls than at $\beta=1$ & $0.94$ $[0.65,1.24]$ & $0.07$ $[-0.03,0.17]$ \\
\bottomrule
\end{tabular}
\end{table}

\begin{table}[!htbp]
\centering
\caption{The reuse test at the two decoding temperatures, on the $100$ test responses. Eight-node tree: extra target calls at $\beta_{256}$ over the best $\beta$, with the one-sided upper bound. Chain: extra target calls at $\beta_{256}$ over $\beta_{\mathrm{chain}}$. The last two columns give the fewer target calls of the $256$-node tree at $\beta_{256}$ and of the chain at $\beta_{\mathrm{chain}}$ than at $\beta=1$.}
\label{tab:t06-vs-t1}
\small
\begin{tabular}{lccccccccc}
\toprule
drafter & $T$ & $\beta_{256}$ & $\beta_{\mathrm{chain}}$ & $\beta_8$ & $T/\beta_{256}$ & eight-node tree & chain & tree vs $1$ & chain vs $1$ \\
\midrule
Qwen3-0.6B & 1 & 0.9 & 1.5 & 0.8 & 1.11 & $0.26$ ($0.68$) & $6.51$ & $1.48$ & $3.59$ \\
Qwen3-0.6B & 0.6 & 0.5 & 1.5 & 0.5 & 1.20 & $0.00$ ($0.00$) & $16.44$ & $13.90$ & $0.94$ \\
Llama-3.2-1B & 1 & 0.9 & 1.1 & 0.8 & 1.11 & $0.00$ ($0.30$) & $3.36$ & $1.14$ & $0.73$ \\
Llama-3.2-1B & 0.6 & 0.6 & 1.1 & 0.6 & 1.00 & $0.22$ ($0.70$) & $7.87$ & $8.97$ & $0.07$ \\
\bottomrule
\end{tabular}
\end{table}

\paragraph{Limitations.} The main replay experiments sample the target at $T=1$, and the reuse test of Section~\ref{sec:exp-reuse} was repeated at $T=0.6$. The sharpness of the thirteen drafters was measured at $T=1$ only. Trees are replayed with $256$ nodes except in the reuse test. That test adds eight-node trees and covers only the original Qwen3 and Llama drafters. Prompts come from GSM8K and Alpaca. Each distillation objective was trained once per family, so the intervals reflect the sampling of held-out responses and leave out training randomness. Replays count target calls and not wall-clock time.

\paragraph{SGLang trees.} These runs measure wall-clock speed and tree shape. They use SGLang 0.5.23 with EAGLE-3 heads trained for SGLang, because the heads used with vLLM have a different format. A tree shape is set by the number of drafting steps, the number of children expanded per step and the number of verified nodes, $(3,1,4)$, $(4,4,9)$, $(5,8,17)$, $(6,8,33)$ and $(7,10,65)$ counting the root. Each setting generates $256$ tokens per prompt with the end-of-sequence token ignored, on $30$ prompts at batch $1$ and $64$ prompts at batches $8$ and $32$. The Llama head is available only in float16, so all Llama runs, including autoregressive decoding, use float16. The $64$-node trees use a smaller memory pool to fit at batch $32$. Heads tempered with $\beta=0.8$ or $1.5$ change speed by at most $10\%$ with no consistent sign in $119$ of $120$ comparisons with the original head. In the remaining one, the $8$-node Qwen3 tree at batch $32$ and $T=0.6$, the original head's first batch took twice as long as its second. At batch $1$ trees of $8$ to $64$ nodes run within a few percent of each other.

\begin{table}[!htbp]
\centering
\footnotesize
\setlength{\tabcolsep}{4pt}
\caption{SGLang speed relative to autoregressive decoding at the same batch size, original EAGLE-3 heads, $T=0.6$. The fastest shape in each column is in bold.}
\label{tab:sglang}
\begin{tabular}{lrrrrrrr}
\toprule
 & & \multicolumn{3}{c}{Qwen3-8B} & \multicolumn{3}{c}{Llama-3.1-8B} \\
\cmidrule(lr){3-5}\cmidrule(lr){6-8}
shape & nodes & $b=1$ & $b=8$ & $b=32$ & $b=1$ & $b=8$ & $b=32$ \\
\midrule
chain & 3 & 2.29 & 1.66 & \textbf{1.85} & 2.27 & 1.73 & \textbf{1.64} \\
tree & 8 & 2.77 & \textbf{1.84} & 0.82 & 2.77 & \textbf{1.96} & 1.16 \\
tree & 16 & 2.54 & 1.76 & 0.96 & 2.73 & 1.73 & 0.89 \\
tree & 32 & 2.73 & 1.32 & 0.61 & 2.98 & 1.40 & 0.59 \\
tree & 64 & \textbf{2.87} & 0.95 & 0.37 & \textbf{3.01} & 0.96 & 0.35 \\
\bottomrule
\end{tabular}
\end{table}

\end{document}